\documentclass[letterpaper,journal]{IEEEtran}

\usepackage{amsmath,amsfonts}
\usepackage{algorithm}
\usepackage{algpseudocode}
\usepackage{array}
\usepackage[caption=false,font=normalsize,labelfont=sf,textfont=sf]{subfig}
\usepackage{textcomp}
\usepackage{stfloats}
\usepackage{url}
\usepackage{bibunits}
\usepackage{verbatim}
\usepackage{graphicx}
\usepackage{cite}
\usepackage{amssymb}
\usepackage{booktabs}
\usepackage[table,dvipsnames]{xcolor}
\usepackage{multirow}
\usepackage{makecell}
\usepackage{arydshln}
\usepackage{pifont}
\usepackage{enumitem}
\definecolor{commentgreen}{RGB}{0,128,0}
\algrenewcommand\algorithmiccomment[1]{\hfill{\color{commentgreen}// #1}}

\newcommand{\minisection}[1]{\noindent{\bf #1}}

\colorlet{cmarkcolor}{ForestGreen}  
\colorlet{xmarkcolor}{BrickRed}     
\newcommand{\cmark}{\textcolor{cmarkcolor}{\ding{51}}}
\newcommand{\xmark}{\textcolor{xmarkcolor}{\ding{55}}}

\begin{document}

\title{WaDi: Weight Direction-aware Distillation for Few-step Visual Generation}

\author{Lei Wang,
        Dong Xiang,
        Senmao Li,
        Yunlong Xi,
        Yudong Zhu,
        Ming-Ming Cheng,
        Yaxing Wang,
        Jian Yang
        
\thanks{\textit{Lei Wang and Dong Xiang contributed equally to this work.}}
\thanks{\textit{Corresponding authors: Yaxing Wang and Jian Yang.}}
\thanks{\textit{Project leader: Yudong Zhu and Yunlong Xi.}}
\thanks{Lei Wang, Dong Xiang, Mingming Cheng, and Jian Yang are with the PCA Lab, VCIP, College of Computer Science, Nankai University, Tianjin, China (e-mail: scitop1998@gmail.com; cndongx@gmail.com; cmm@nankai.edu.cn; csjyang@nankai.edu.cn). Senmao Li is with the Mohamed bin Zayed University of Artificial Intelligence (MBZUAI), Abu Dhabi, UAE (e-mail: senmaonk@foxmail.com). Yaxing Wang is with the School of Artificial Intelligence, Jilin University, Changchun, China (e-mail: yaxing@jlu.edu.cn).}
\thanks{Yunlong Xi and Yudong Zhu are with Baidu Inc., Beijing, China (e-mail: xyl18817575806@163.com; zhuyudong@pku.edu.cn).}
\thanks{Jian Yang is also with the PCA Lab, School of Intelligence Science and Technology, Nanjing University, Suzhou, China.}

}

\markboth{IEEE Transactions on Pattern Analysis and Machine Intelligence}%
{Wang \MakeLowercase{\textit{et al.}}: WaDi: Weight Direction-aware Distillation for Few-step Visual Generation}


\maketitle

\begin{abstract}
Despite the impressive performance of diffusion models in image and video generation, their slow inference limits practical deployment. Recent works accelerate inference by distilling multi-step diffusion into one- or few-step generators. To better understand the distillation mechanism, we analyze U-Net/DiT weight changes between one-step image generators and their multi-step teacher counterparts. Our analysis reveals that changes in weight direction far exceed those in weight norm and exhibit a low-rank structure, suggesting that direction is a key factor in distillation. We further observe similar direction-dominated weight changes in few-step video distillation. Motivated by this insight, we propose the \textbf{L}\textbf{o}w-rank \textbf{R}ot\textbf{a}tion of weight \textbf{D}irection (LoRaD), a parameter-efficient adapter tailored to diffusion distillation. LoRaD models these structured directional changes with learnable rotations whose angle matrix is factorized into two low-rank matrices. We further integrate LoRaD into Variational Score Distillation (VSD), resulting in \textbf{W}eight Direction-\textbf{a}ware \textbf{Di}stillation (WaDi)---a parameter-efficient diffusion distillation framework. For one-step image generation, WaDi achieves state-of-the-art (SOTA) FID scores on COCO 2014 and COCO 2017 while training only about 10\% of the U-Net/DiT parameters. Furthermore, the distilled model also plugs into downstream pipelines such as ControlNet. For four-step video generation, WaDi achieves SOTA VBench Total Scores in both bidirectional and causal settings on Wan2.1 while training only about 20\% of the DiT parameters. WaDi further scales to the 33B MiniMax-H3 audio-video model, achieving the highest Total Score on VideoGen-Eval.
Code is available at \url{https://github.com/gudaochangsheng/WaDi}.

\end{abstract}


\begin{bibunit}[IEEEtran]

\begin{figure*}[htbp]
  \centering
  \subfloat[]{\includegraphics[width=0.52\linewidth]{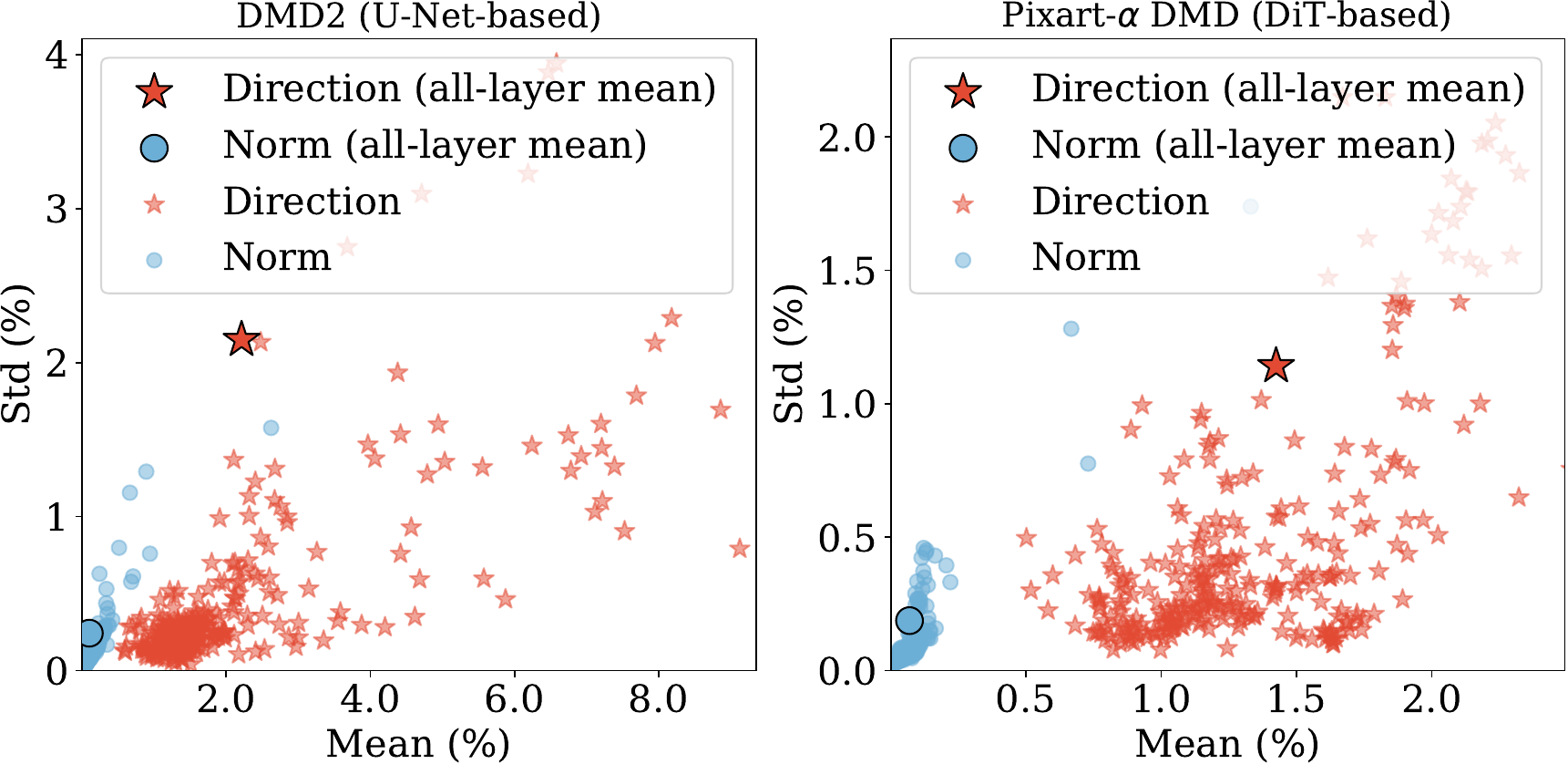}%
    \label{fig:mot-1}}
  \hspace{0.03\linewidth}
  \subfloat[]{\includegraphics[width=0.35\linewidth]{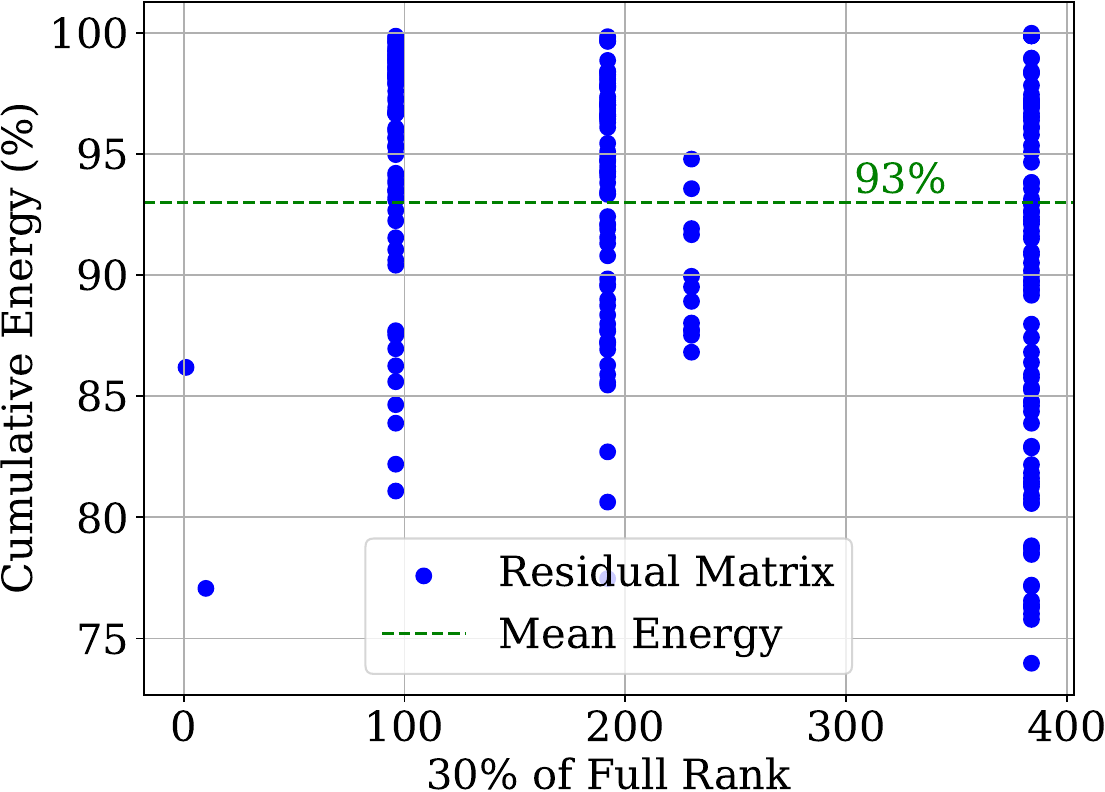}%
    \label{fig:mot-2}}
  \\
  \subfloat[]{\includegraphics[width=0.39\linewidth]{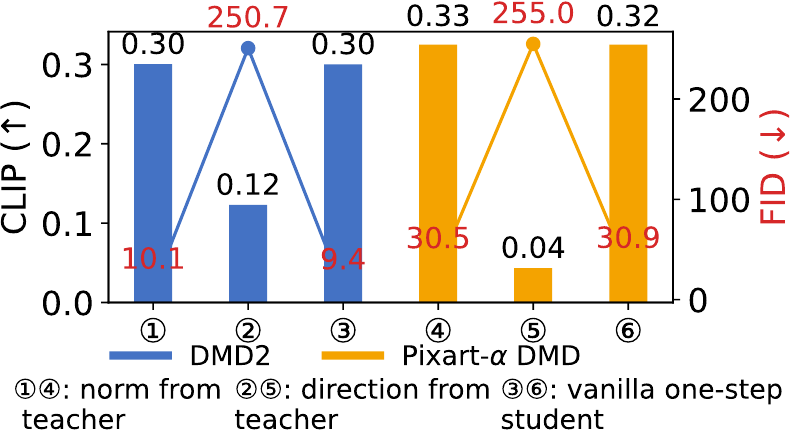}%
    \label{fig:mot-3}}
  \hfil
  \subfloat[]{\includegraphics[width=0.32\linewidth]{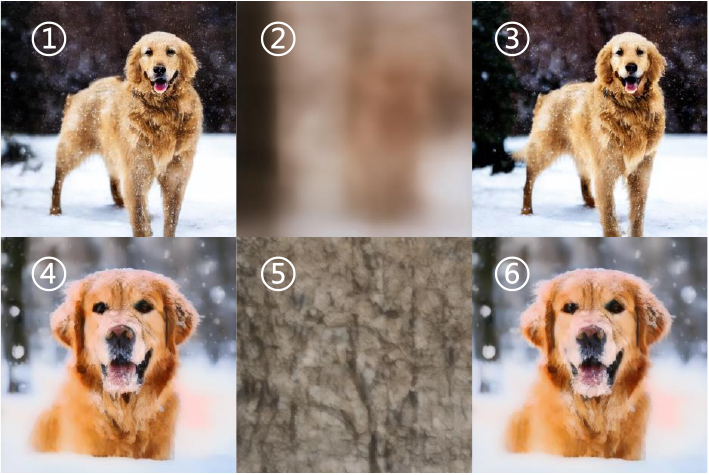}%
    \label{fig:mot-4}}
  \hfil
  \subfloat[]{\includegraphics[width=0.175\linewidth]{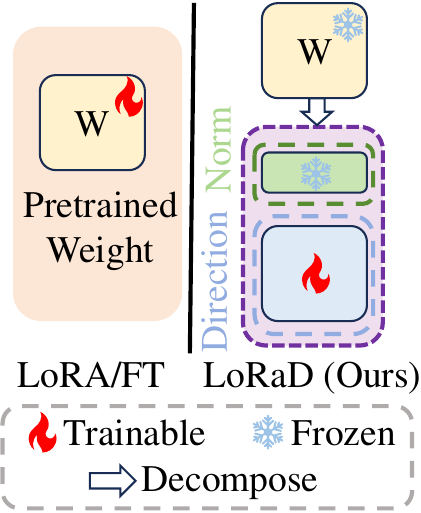}%
    \label{fig:mot-5}}
  \caption{Motivational analysis of our method. (a) Differences in weight norm and direction between the one-step student and the teacher model. See \textit{\textcolor{blue}{Suppl.~D}} for details and additional examples. (b) SVD analysis of the residual matrix for DMD2. (c) Replacing the one-step model's norm with that of the multi-step model has little effect (\textcircled{1}, \textcircled{4}); replacing the direction severely degrades generation quality (\textcircled{2}, \textcircled{5}). (d) Qualitative examples corresponding to \protect\subref{fig:mot-3}. (e) Illustration of LoRaD.} 
  \label{fig:motivation}
  
\end{figure*}

\section{Introduction}
\label{sec:intro}

\IEEEPARstart{D}{iffusion} models (DMs)~\cite{ho2020denoising,sohl2015deep,song2020score} have received considerable attention for their ability to generate high-quality and diverse content. They are widely applied to tasks such as text-to-image~\cite{rombach2022high,ruiz2023dreambooth} generation, text-to-video~\cite{zhou2024storydiffusion,kong2024hunyuanvideo} generation, and image-to-video~\cite{wang2025wan,ni2023conditional} generation.
However, the reliance of DMs on multiple sampling steps leads to high computational cost and slow inference. To address this, recent distillation methods reduce the number of steps to a few~\cite{luo2023lcm,chadebec2025flash} or even one~\cite{ren2024hyper,lin2024sdxl,dao2024swiftbrush}. 
Interestingly, by decomposing the weights of teacher and student generators into \textit{norm} and \textit{direction}, we observe substantially larger changes in direction than in norm during one-step image distillation.

\begin{figure}[!t]
  \centering
  \includegraphics[width=\linewidth]{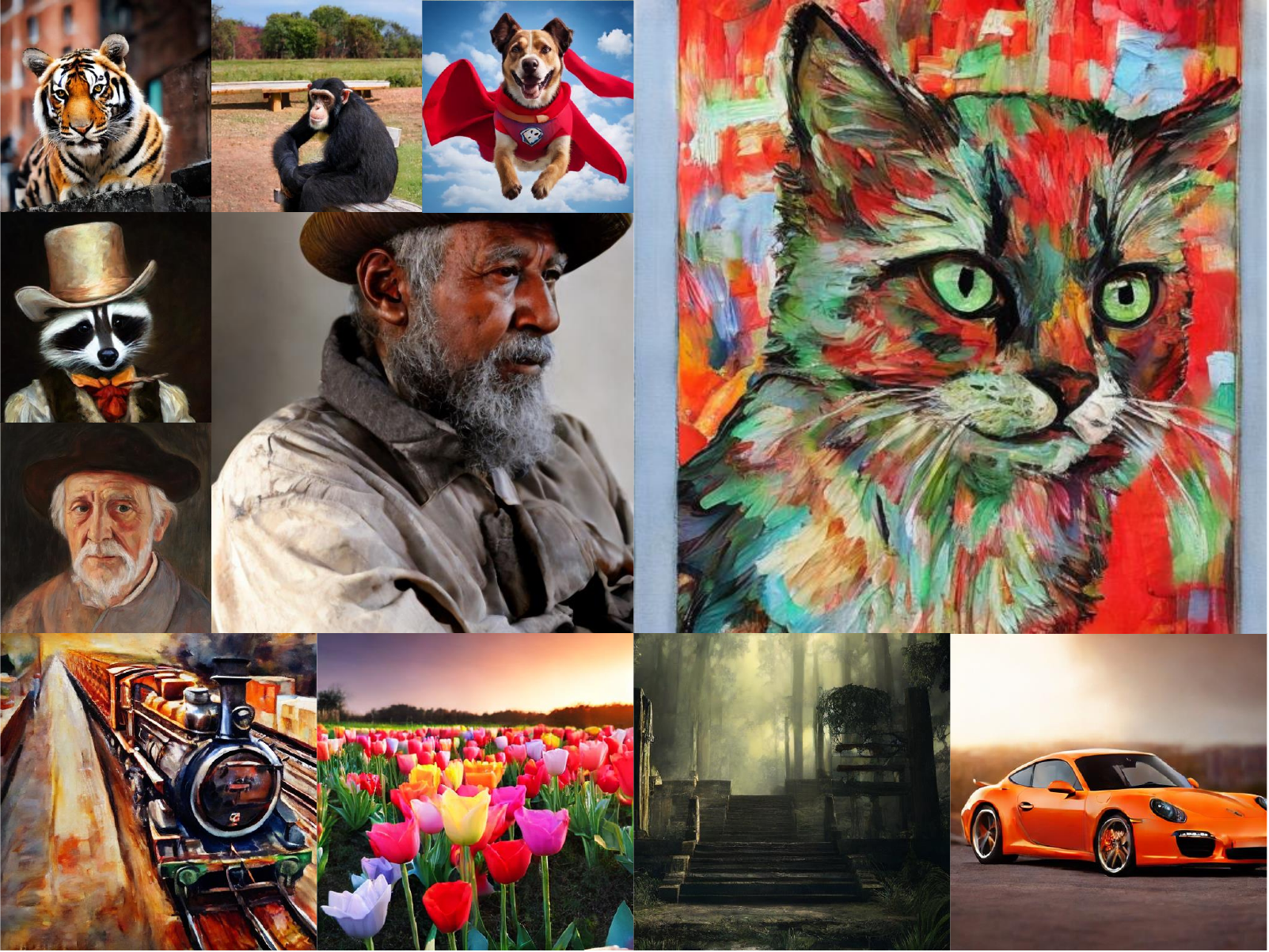}
  \caption{One-step images generated by WaDi (SD 2.1).}
  \label{fig:abstract-fig}
\end{figure}

\begin{figure}[!t]
  \centering
  \includegraphics[width=\linewidth]{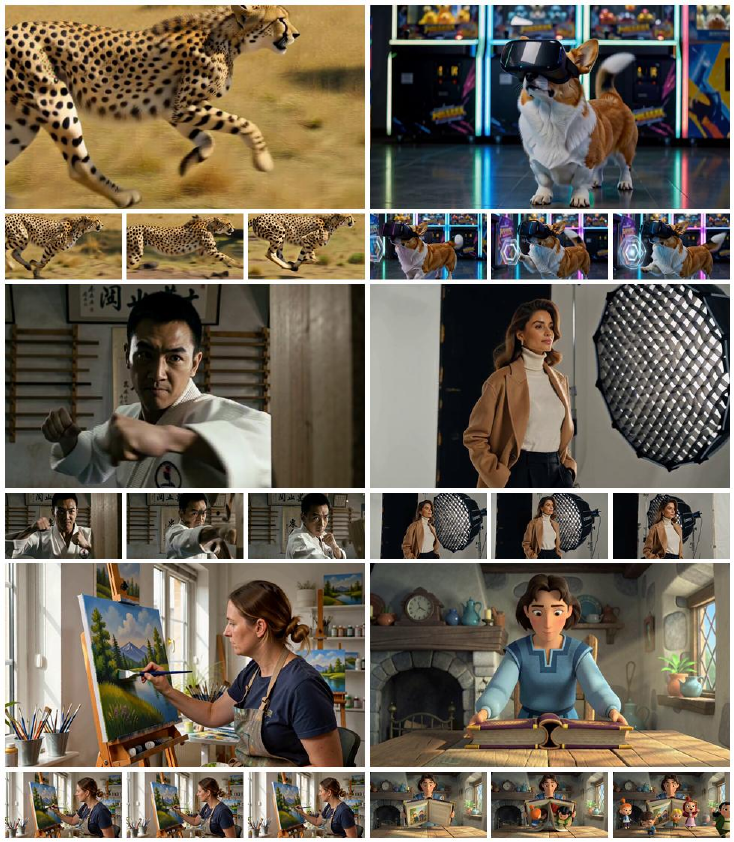}
  \caption{Four-step videos generated by WaDi (MiniMax-H3).}
  \label{fig:abstract-fig-video}
\end{figure}

\begin{figure}[t]
  \centering

    \includegraphics[width=\linewidth]{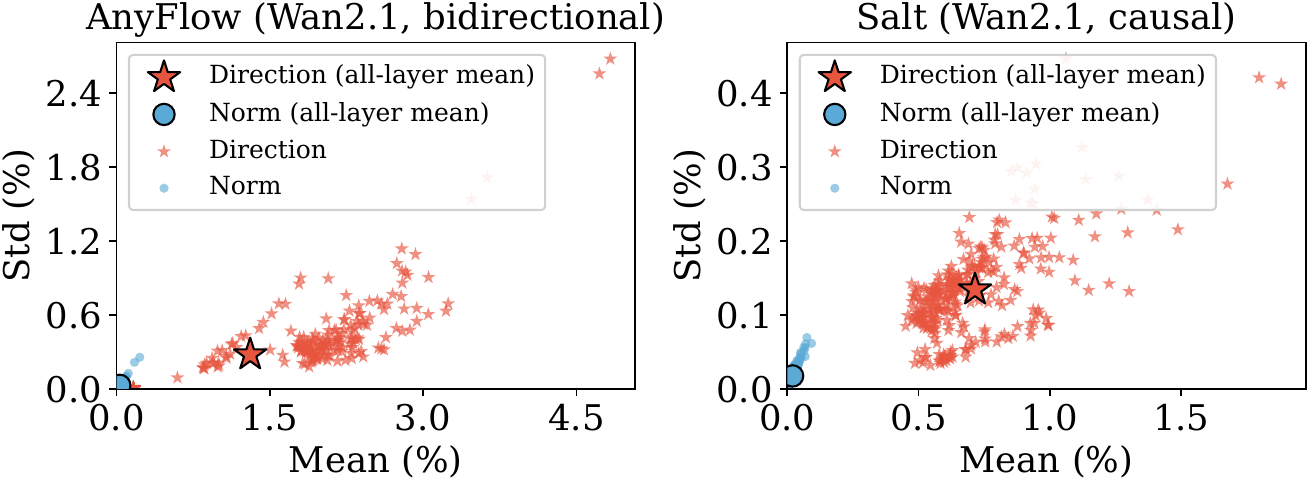}
  \caption{Changes in weight norm and direction between four-step video students (AnyFlow~\cite{gu2026anyflow} and Salt~\cite{ge2026salt}) and their Wan2.1 teacher.}
  \label{fig:video-vis-mov}
\end{figure}

\begin{figure*}[htbp]
  \centering

    \includegraphics[width=0.8\linewidth]{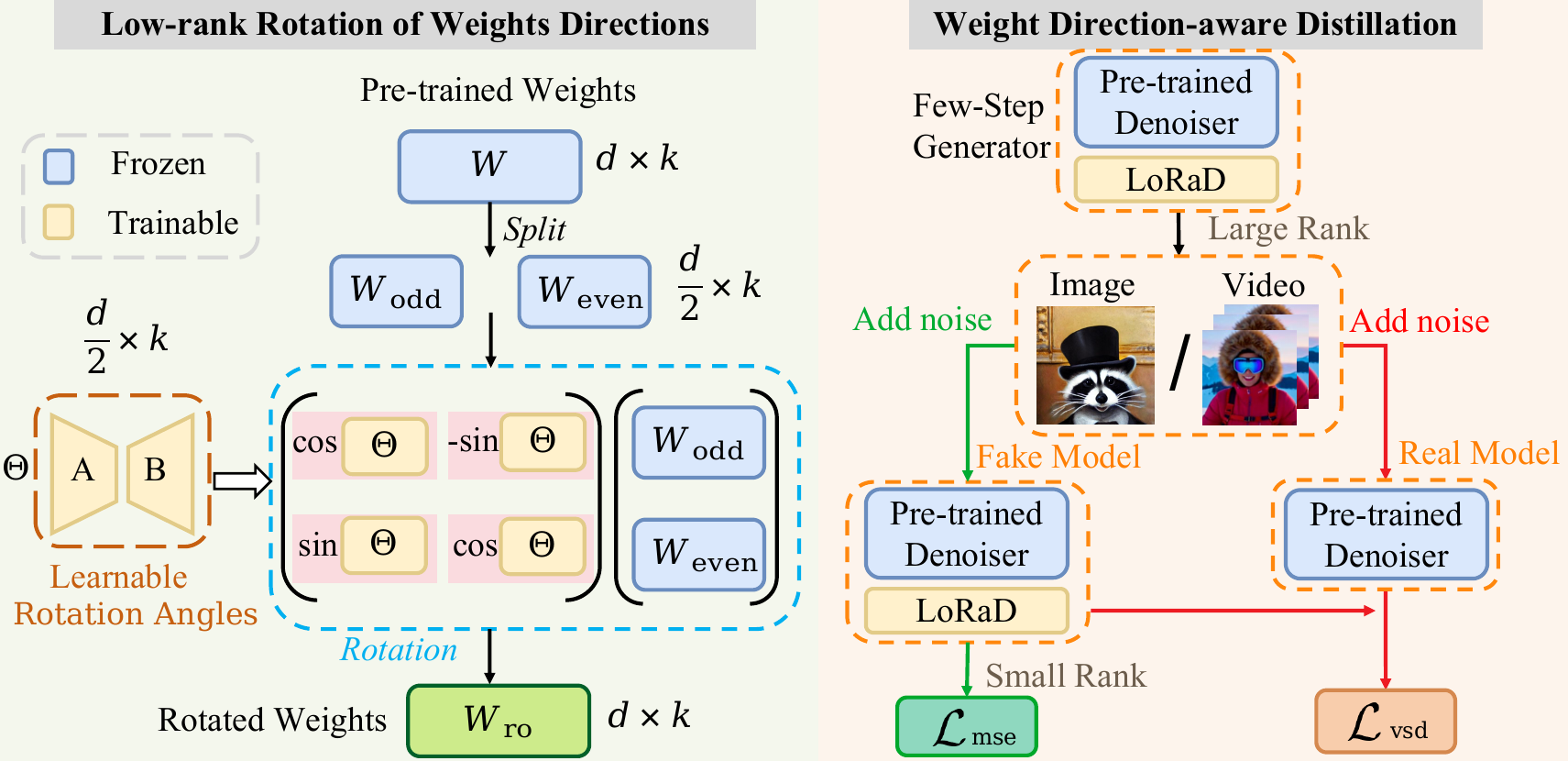}
  \caption{(Left) Detailed architecture of the Low-rank Rotation of weight Direction (LoRaD) module. The LoRaD rotates the pre-trained weight directions using learnable low-rank rotation angles. (Right) Overview of the Weight Direction-aware Distillation (WaDi) framework. }
  \label{fig:dkd}
\end{figure*}

Inspired by weight reparameterization~\cite{salimans2016weight,liu2024dora}, we adopt a similar decomposition to analyze weight changes in one-step diffusion distillation. Specifically, we examine weight changes between state-of-the-art (SOTA) one-step models (\textit{e.g.}, DMD2~\cite{yin2024improved} and PixArt-$\alpha$ DMD~\cite{yin2024one}) and their corresponding multi-step counterparts (\textit{e.g.}, SD 1.5~\cite{rombach2022high} and PixArt-$\alpha$~\cite{chen2023pixart}). As shown in Fig.~\ref{fig:motivation}\subref{fig:mot-1}~(left), in U--Net--based architectures, changes in weight norm have a mean and standard deviation (STD) of only 0.1\% and 0.2\%, respectively. In contrast, directional changes have a mean of 2.2\% and an STD of 2.1\%, approximately 22$\times$ and 10$\times$ those of norm changes, respectively. 
A similar trend is observed in DiT--based architectures (see Fig.~\ref{fig:motivation}\subref{fig:mot-1}~(right)). These observations suggest that the weight direction may carry richer and more sensitive information than the norm in distillation. To further investigate their structure, we perform SVD on the residual matrix—the difference between the one-step and multi-step direction matrices—and find that retaining the top 30\% of its singular values preserves 93\% of its energy, highlighting its low-rank nature (see Fig.~\ref{fig:motivation}\subref{fig:mot-2}). 

To quantify the impact of these two components, we conduct a controlled ablation study by selectively replacing either the norm or direction of the one-step model with that from the multi-step teacher (see Fig.~\ref{fig:motivation}\subref{fig:mot-4}). As shown in Fig.~\ref{fig:motivation}\subref{fig:mot-3}, substituting the norm leads to negligible performance change (\textit{e.g.}, DMD2: +0.7 FID, unchanged CLIP), whereas substituting the direction causes severe degradation (\textit{e.g.}, DMD2: +241.3 FID, $-$0.18 CLIP). One possible explanation is that initializing the student with teacher weights aligns the initial norm, while weight decay during training may further regularize the norm~\cite{loshchilov2017decoupled}. Distillation may thus rely primarily on directional adjustments to reduce representational discrepancy~\cite{salimans2016weight}. Taken together, these results indicate that \textbf{\textit{direction reconstruction is a key factor underlying performance improvement in one-step image distillation.}}

The distillation methods mentioned above typically rely on either full fine-tuning (FT) or Low-Rank Adaptation (LoRA)~\cite{hu2022lora}-based fine-tuning. However, both approaches update weight norms and directions in a coupled manner. Given their markedly different degrees of variation, such coupled updates may unnecessarily complicate optimization. Furthermore, FT and LoRA can suffer from slow convergence~\cite{huang2024lazy,dong2024fine}, instability~\cite{han2024parameter,hayou2024impact}, and overfitting~\cite{aghajanyan2020intrinsic,huang2025comlora}.

To address the above challenges, we propose Low-rank Rotation of weight Direction (LoRaD) (see Fig.~\ref{fig:motivation}\subref{fig:mot-5}), which adjusts the direction of pre-trained weights via learnable rotation matrices. Given the structured nature (\textit{i.e.}, low-rank property) of directional changes, the rotation angle matrix is parameterized as the product of two low-rank matrices to further reduce the number of learnable parameters. We integrate LoRaD into Variational Score Distillation (VSD)~\cite{wang2023prolificdreamer} and introduce Weight Direction-aware Distillation (WaDi), a novel parameter-efficient diffusion distillation framework. For one-step image generation, experiments on the COCO 2014~\cite{lin2014microsoft} and COCO 2017~\cite{lin2014microsoft} datasets show that WaDi achieves SOTA FID scores among the compared one-step methods. By optimizing only the weight direction, WaDi avoids coupled updates of norm and direction while using only about \textbf{10\%} of the U-Net/DiT parameters as trainable components, enhancing parameter efficiency.
Furthermore, the distilled model can replace the multi-step U-Net in controllable generation, relation inversion, and high-resolution synthesis, and LoRaD can be applied to image customization.

Beyond images, existing video distillation methods also rely on FT~\cite{yin2025slow,huang2025self} or LoRA~\cite{yang2025longlive,gu2026anyflow} for student optimization. We observe similar direction-dominated weight changes in few-step video distillation (see Fig.~\ref{fig:video-vis-mov}), motivating the extension of WaDi to video generation. For four-step video generation, WaDi achieves SOTA VBench Total Scores in both bidirectional and causal settings on Wan2.1-1.3B~\cite{wang2025wan} while training only about \textbf{20\%} of the DiT parameters (see Table~\ref{tab:abla-type}). WaDi further scales to the 33B MiniMax-H3 audio-video model~\cite{minimaxh3}, achieving the highest Total Score (see Table~\ref{tab:h3}).

A preliminary version of this work appeared at CVPR 2026~\cite{Wang_2026_CVPR}. This journal version extends it in three aspects: (i) the weight change analysis is extended to few-step video distillation on Wan2.1 and MiniMax-H3; (ii) WaDi is generalized from one-step to few-step generators, covering bidirectional and causal video distillation; and (iii) new comparisons on VBench and VideoGen-Eval and new adapter-type and rank ablations on video models are added. Our contributions are summarized as follows:
\begin{itemize}[leftmargin=*,topsep=0pt, itemsep=4pt, parsep=0pt]
    \item
    We conduct an in-depth analysis of weight changes in U-Net and DiT between multi-step and one-step image generation models, revealing the dominance and low-rank structure of directional changes. This provides a new perspective for efficient distillation.
    \item We propose WaDi, a novel parameter-efficient diffusion distillation framework that employs LoRaD to model weight directions via low-rank rotations, effectively guiding the student model to align with the teacher distribution.
    \item We extensively evaluate WaDi on COCO dataset. Qualitative and quantitative results demonstrate its effectiveness in improving image quality. 
    \item We extend WaDi to few-step video generation, encompassing bidirectional, causal, and joint audio-video generation. Extensive qualitative and quantitative experiments on Wan2.1 and MiniMax-H3 demonstrate WaDi's effectiveness, parameter efficiency, and scalability in video distillation.
\end{itemize}
\section{Related Work}
\label{sec:related}

\minisection{Diffusion models.}
Diffusion models~\cite{ho2020denoising,sohl2015deep,song2020score} 
excel in image generation, but pixel-space computation imposes 
a heavy computational burden. To improve efficiency, Rombach 
\textit{et al.}~\cite{rombach2022high} introduced Latent Diffusion 
Models (LDM), shifting denoising to latent space. While early 
latent diffusion models primarily adopt U-Net backbones, 
Diffusion Transformer (DiT)~\cite{peebles2023scalable} employs 
a Transformer architecture for better scalability, advancing 
both text-to-image~\cite{chen2023pixart,esser2024scaling} and 
video generation~\cite{kong2024hunyuanvideo,wang2025wan}. 
Despite these advances, iterative denoising remains computationally 
expensive, particularly for video generation. Recently, many 
acceleration methods have emerged.

\minisection{Diffusion model acceleration.}
Existing acceleration methods can be divided into training-free and training-based approaches. \textit{Training-free acceleration methods} improve inference efficiency without retraining diffusion models. Caching-based methods reduce redundant computation across denoising steps in image~\cite{ma2024deepcache,wimbauer2024cache,selvaraju2024fora,li2024faster} and video~\cite{zhao2025pab,liu2025teacache,lv2025fastercache} generation. Efficient sampling methods~\cite{song2020denoising,liu2022pseudo,zhang2022fast,lu2022dpm,lu2022dpm++} reduce the number of sampling steps, while sparse attention~\cite{xi2025sparse,zhang2025sta} reduces computational costs in video generation. However, achieving high-quality generation with few denoising steps remains challenging, motivating training-based approaches.

\textit{Training-based acceleration methods} mainly include trajectory distillation (TD), progressive distillation (PD), adversarial distillation (AD), and variational score distillation (VSD). TD enables few-step image~\cite{song2023consistency,wang2024phased,ren2024hyper,kim2023consistency,luo2023latent,luo2023lcm} and video~\cite{zhang2026simplifying,zheng2025large} generation by learning consistency along diffusion trajectories. Related methods accelerate sampling by learning transitions~\cite{nie2026transition}, flow maps~\cite{gu2026anyflow}, or trajectory dynamics~\cite{feng2026ptd,shaul2026pdd}. PD~\cite{salimans2022progressive,ren2024hyper} reduces sampling steps in stages, introducing significant training overhead. AD leverages adversarial learning to enhance generation fidelity in both image~\cite{luo2024you,lin2024sdxl,xu2024ufogen} and video~\cite{lin2025apt,yu2026dmad} generation. VSD~\cite{wang2023prolificdreamer} employs two score networks for distribution alignment~\cite{dao2024swiftbrush,nguyen2024swiftbrush,zhou2024long,yin2024improved,yin2024one}. SwiftBrush~\cite{nguyen2024swiftbrush} achieves one-step, image-free generation. SwiftBrushv2~\cite{dao2024swiftbrush} leverages model ensembling, while DMD~\cite{yin2024one} employs a regression loss to further improve performance. DMD2~\cite{yin2024improved} improves distribution matching and enables few-step generation. Owing to their effectiveness, DMD2 and its variants have been widely adopted in video diffusion distillation~\cite{fan2025phased,wang2026pdmd} and interactive video generation~\cite{yin2025slow,huang2025self,yang2025longlive,zhu2026causal,ge2026salt,yu2026videomirai}. Recent efforts~\cite{fastvideo2026fasth3,nvidia2026longliveplug} further extend distillation to large-scale audio-video models such as the 33B MiniMax-H3~\cite{minimaxh3}.

However, existing training-based methods commonly use FT or LoRA, which update weight norms and directions in a coupled manner and may unnecessarily complicate optimization. Video distillation follows the same practice: some methods fine-tune all weights~\cite{yin2025slow,huang2025self,zheng2025large,zhu2026causal}, while others train LoRA adapters~\cite{yang2025longlive,gu2026anyflow,zhang2026simplifying,feng2026ptd}. We find that directional changes dominate weight updates in both image and video distillation. Therefore, we propose WaDi with LoRaD to model directional changes via low-rank rotations.

\section{Method}
\label{headings}

\begin{table*}[t]
\centering
\caption{Quantitative comparison of WaDi and other methods on zero-shot COCO 2014 results. $^\ast$ indicates our reproduced results, and $^\wr$ indicates results using the official pre-trained models. ‘-’ denotes unknown. Best and second-best scores are in \textbf{bold} and \underline{underline}, respectively. ``Image-free" refers to training without supervision from real images.}
\setlength{\tabcolsep}{1.8pt}{
\begin{tabular}{ccccccccccc}
\toprule
\textbf{Method} & \textbf{\#Params} & \textbf{NFE} & \textbf{Type} & \textbf{Trainable params} & \textbf{FID} $\downarrow$ & \textbf{CLIP} $\uparrow$ & \textbf{Precision} $\uparrow$ & \textbf{Recall} $\uparrow$ & \textbf{Image-free?} & \textbf{Training Data} \\
\midrule
\multicolumn{11}{>{\columncolor{gray!20}}c}{Stable Diffusion 1.5-based backbone} \\

\rowcolor{gray!20}
SD 1.5 ($\textit{cfg}=3.0$)~\cite{rombach2022high} & 860M & 25$\times$2 & U-Net & 860M & 8.78 & 0.30 & 0.59 & 0.53 & \xmark & 5B \\
\cdashline{1-11}
LCM-LoRA$^\wr$~\cite{luo2023lcm} & 860M & 1 & LoRA & 67.50M & 77.73 & 0.24 & 0.22 & 0.15 & \xmark & 12M \\
InstaFlow~\cite{liu2023instaflow} & 860M & 1 & U-Net & 860M & 13.10 & 0.28 & 0.53 & 0.45 & \xmark & 3.2M \\
UFOGen~\cite{xu2024ufogen} & 860M & 1 & U-Net & 860M & 12.78 & - & - & - & \xmark & 12M \\
DMD~\cite{yin2024one} & 860M & 1 & U-Net & 860M & \underline{11.49} & \textbf{0.32} & - & - & \xmark & 3M \\
DMD2$^\ast$~\cite{yin2024improved} & 860M & 1 & U-Net & 860M & 12.96 & 0.30& \underline{0.60} & \underline{0.47} & \cmark & 1.4M \\
SiD-LSG$^\ast$~\cite{zhou2024long} & 860M & 1 & U-Net & 860M & 14.27 & 0.30& 0.56 & \textbf{0.48} & \cmark & 1.4M \\
PCM~\cite{wang2024phased} & 860M & 1 & U-Net & 860M & 17.91 & 0.29& - & - & \xmark & 3M \\
Hyper-SD$^\wr$~\cite{ren2024hyper} & 860M & 1 & LoRA & 67.25M & 22.90 & \underline{0.31}& \textbf{0.62} & 0.25 & \xmark & - \\
YOSO$^\wr$~\cite{luo2024you} & 860M & 1 & LoRA & 67.25M & 23.68 & 0.29 & 0.56 & 0.36 & \xmark & 4M \\
\rowcolor{blue!10} WaDi & 860M & 1 & LoRaD & 83.80M & \textbf{10.79} & \underline{0.31} & \textbf{0.62} & \textbf{0.48} & \cmark & 1.4M \\
\midrule
\multicolumn{11}{>{\columncolor{gray!20}}c}{Stable Diffusion 2.1-based backbone} \\
\rowcolor{gray!20}
SD 2.1 ($\textit{cfg}=3.0$)~\cite{rombach2022high} & 865M & 25$\times$2 & U-Net & 865M & 9.60 & 0.32 & 0.59 & 0.50 & \xmark & 5B \\
\cdashline{1-11}
SD-Turbo$^\wr$~\cite{sauer2024adversarial} & 865M & 1 & U-Net & 865M & 16.14 & \textbf{0.33} & \textbf{0.65} & 0.35 & \xmark & - \\
SwiftBrush~\cite{nguyen2024swiftbrush} & 865M & 1 & U-Net & 865M & 16.67 & 0.29 & 0.47 & 0.46 & \cmark & 1.4M \\
SwiftBrushv2$^\ast$~\cite{dao2024swiftbrush} & 865M & 1 & U-Net+LoRA & 884.14M & 15.98 & \textbf{0.33} & 0.58 & \underline{0.47} & \cmark & 1.4M \\
SiD-LSG$^\ast$~\cite{zhou2024long} & 865M & 1 & U-Net & 865M & 15.17 & 0.30 & 0.56 & 0.46 & \cmark & 1.4M \\
TiUE$^\wr$~\cite{li2025one} & 865M & 1 & U-Net & 865M & \underline{13.49} & \underline{0.31} & 0.59 & \textbf{0.48} & \cmark & 1.4M \\
\rowcolor{blue!10} WaDi & 865M & 1 & LoRaD & 94.43M & \textbf{12.34} & \underline{0.31} & \underline{0.60} & \textbf{0.48} & \cmark & 1.4M \\
\midrule 
\multicolumn{11}{>{\columncolor{gray!20}}c}{PixArt-$\alpha$-based backbone} \\
\rowcolor{gray!20}
PixArt-$\alpha$ ($\textit{cfg}=4.5$)$^\wr$~\cite{chen2023pixart} & 610.86M & 20$\times$2 & DiT & 610.86M & 8.75 & 0.32 & 0.75 & 0.45 & \xmark & 25M \\
\cdashline{1-11}
SwiftBrush$^\ast$~\cite{nguyen2024swiftbrush} & 610.86M & 1 & DiT & 610.86M & 29.89 & \underline{0.28} & 0.50 & 0.26 & \cmark & 1.4M \\
PG-SB$^\ast$~\cite{nguyen2024snoopi} & 610.86M & 1 & DiT & 610.86M & \underline{25.58} & \underline{0.28} & \underline{0.53} & \underline{0.27} & \cmark & 1.4M \\
\rowcolor{blue!10} WaDi & 610.86M & 1 & LoRaD & 81.22M & \textbf{18.99} & \textbf{0.30} & \textbf{0.64} & \textbf{0.29} & \cmark & 1.4M \\
\bottomrule
\end{tabular}}
\label{tab:main_score}
\end{table*}

We first provide a brief overview of Variational Score Distillation (VSD) in Section~\ref{sec:background}, which serves as the foundation of our work. Motivated by the observation that weight direction changes play a key role in distillation, we introduce a \textit{Low-rank Rotation of weight Direction} (LoRaD) module in Section~\ref{sec:lorad} (See \textit{\textcolor{blue}{Suppl.~C}} for further discussion.). Finally, we integrate LoRaD into VSD to form our distillation framework, WaDi, in Section~\ref{sec:dkd}.

\subsection{Preliminary}
\label{sec:background}
\textbf{Latent Diffusion Models} (LDM)~\cite{rombach2022high} perform the diffusion process in a low-dimensional latent space, which improves computational efficiency. The training objective of LDM can be formulated as:
\begin{equation}
    \mathcal{L}_{\text{mse}}=\min_{\varphi} \mathbb{E}_{\boldsymbol{z}_0,t, \epsilon,\boldsymbol{c}}\left\|\epsilon_\varphi\left(\boldsymbol{z}_t,\boldsymbol{c} ,t\right)-\epsilon\right\|_2^2,
    \label{equ:ldm}
\end{equation}

where $\epsilon \sim \mathcal{N}(0, I)$ is Gaussian noise, $\boldsymbol{z}_t$ is the latent variable at timestep $t$, and $\boldsymbol{c}$ denotes the condition (\textit{e.g.}, prompt) used to guide generation. $\epsilon_\varphi\left(\boldsymbol{z}_t, \boldsymbol{c},t\right)$ is the noise predicted by the model parameterized by $\varphi$.

\textbf{Variational Score Distillation} (VSD)~\cite{wang2023prolificdreamer} was initially proposed for text-to-3D generation to address issues such as oversaturation and reduced diversity. It was subsequently extended to 2D text-to-image generation in methods such as SwiftBrush~\cite{nguyen2024swiftbrush}, SwiftBrushv2~\cite{dao2024swiftbrush}, DMD~\cite{yin2024one}, DMD2~\cite{yin2024improved} and SiD~\cite{zhou2024long}, enabling one-step and few-step generation. The training objective of VSD is formulated as:
\begin{equation}
\begin{aligned}
\nabla_\lambda \mathcal{L}_{{\text{vsd}}} &=
\mathbb{E}_{t,\epsilon,\boldsymbol{c}} \Bigl[
\omega(t)\left(
\epsilon_\psi(\boldsymbol{z}_t,\boldsymbol{c},t)
\right.
\\ &\qquad
\left.-\,\epsilon_\phi(\boldsymbol{z}_t,\boldsymbol{c},t)
\right)
\frac{\partial G_\lambda(\boldsymbol{z}_{\mathrm{init}},\boldsymbol{c})}{\partial \lambda}
\Bigr],
\label{equ:vsd}
\end{aligned}
\end{equation}
where $\omega(t)$ is a time-dependent weighting term, $\epsilon_\psi$ is the real model parameterized by $\psi$, $\epsilon_\phi$ is the fake model parameterized by $\phi$, and $G_\lambda$ is the few-step generator parameterized by $\lambda$, which generates a sample from the input noise $\boldsymbol{z}_{\text{init}} \sim \mathcal{N}(0, I)$ in $K$ denoising steps ($K=1$ for one-step generation). Additionally, $\epsilon_\phi$ is trained with Eq.~(\ref{equ:ldm}) on samples generated by $G_\lambda$. The VSD optimization procedure alternates between updating $\epsilon_\phi$ and $G_\lambda$ until convergence.

\subsection{Low-rank Rotation of Weight Direction}
\label{sec:lorad}
Analyzing the weight changes between multi-step U-Net/DiT models and their one-step counterparts suggests notable directional shifts with relatively small changes in norm. Motivated by this, we propose Low-rank Rotation of weight Direction (LoRaD) (see Fig.~\ref{fig:dkd}~(left)), which updates weights by learning rotations that alter only their directions. Furthermore, we observe that the changes in weight direction exhibit a low-rank structure (see Fig.~\ref{fig:motivation}\subref{fig:mot-2}). To exploit this property and reduce the overhead of full-rank modeling, which introduces additional parameters equivalent to 50\% of the original weights, we adopt the low-rank decomposition strategy of LoRA~\cite{hu2022lora}.
Starting from the 2D case ($d=2$), given a weight vector $\alpha \in \mathbb{R}^{d}$, we apply a 2D rotation matrix as follows:
\begin{equation}
    \alpha_{\text{ro}}=\left(\begin{array}{cc}
\cos \theta & -\sin \theta \\
\sin \theta & \cos \theta
\end{array}\right)\binom{\alpha^{(1)}}{\alpha^{(2)}},
\end{equation}
where $\alpha_{\text{ro}}$ is the rotated weight vector.
Inspired by the Rotary Position Embedding (RoPE)~\cite{su2024roformer}, which generalizes the 2D case to any even dimension $d$, we apply a different rotation matrix\footnote{We do not need to explicitly separate the norm matrix, as rotations do not affect norm.} to each column of the pre-trained weight matrix $W \in \mathbb{R}^{d \times k}$, where we assume that $d$ is even:
\begin{equation}
    W_{\text{ro}}=\left[R_{\Theta,1}^d W_{\cdot,1}, R_{\Theta,2}^d W_{\cdot,2}, \cdots, R_{\Theta,k}^d W_{\cdot,k}\right],
\end{equation}
where the rotation matrices $R_{\Theta}=\{R_{\Theta,i}^d\}_{i=1}^k$ are defined as:
\begingroup
\setlength{\arraycolsep}{2pt}   
\renewcommand{\arraystretch}{0.95}
\begin{equation}
\resizebox{\columnwidth}{!}{$
R_{\Theta,i}^d=
\left(\begin{array}{@{}ccccccc@{}}
\cos\theta_{1,i}&-\sin\theta_{1,i}&0&0&\cdots&0&0\\
\sin\theta_{1,i}& \cos\theta_{1,i}&0&0&\cdots&0&0\\
0&0&\cos\theta_{2,i}&-\sin\theta_{2,i}&\cdots&0&0\\
0&0&\sin\theta_{2,i}& \cos\theta_{2,i}&\cdots&0&0\\
\vdots&\vdots&\vdots&\vdots&\ddots&\vdots&\vdots\\
0&0&0&0&\cdots&\cos\theta_{\frac d2,i}&-\sin\theta_{\frac d2,i}\\
0&0&0&0&\cdots&\sin\theta_{\frac d2,i}& \cos\theta_{\frac d2,i}
\end{array}\right),
$}
\label{equ:roma}
\end{equation}
\endgroup
where $\Theta=[\theta_{j,i}]\in\mathbb{R}^{\frac d2\times k}$.

Given the sparsity of $R_{\Theta, i}^d$ in Eq.~(\ref{equ:roma}), the matrix-vector multiplication $R_{\Theta, i}^d W_{\cdot,i} \in \mathbb{R}^d$ can be computed efficiently as:
\begingroup
\setlength{\arraycolsep}{2pt}      
\renewcommand{\arraystretch}{0.95} 
\begin{equation}
\resizebox{\columnwidth}{!}{$
R_{\Theta,i}^{d}\, W_{\cdot,i} =
\left(\begin{array}{@{}c@{}}
W_{\cdot,i}^{(1)}\\
W_{\cdot,i}^{(2)}\\
W_{\cdot,i}^{(3)}\\
W_{\cdot,i}^{(4)}\\
\vdots\\
W_{\cdot,i}^{(d-1)}\\
W_{\cdot,i}^{(d)}
\end{array}\right)
\odot
\left(\begin{array}{@{}c@{}}
\cos\theta_{1,i}\\
\cos\theta_{1,i}\\
\cos\theta_{2,i}\\
\cos\theta_{2,i}\\
\vdots\\
\cos\theta_{\frac d2,i}\\
\cos\theta_{\frac d2,i}
\end{array}\right)
+
\left(\begin{array}{@{}c@{}}
-W_{\cdot,i}^{(2)}\\
W_{\cdot,i}^{(1)}\\
-W_{\cdot,i}^{(4)}\\
W_{\cdot,i}^{(3)}\\
\vdots\\
-W_{\cdot,i}^{(d)}\\
W_{\cdot,i}^{(d-1)}
\end{array}\right)
\odot
\left(\begin{array}{@{}c@{}}
\sin\theta_{1,i}\\
\sin\theta_{1,i}\\
\sin\theta_{2,i}\\
\sin\theta_{2,i}\\
\vdots\\
\sin\theta_{\frac d2,i}\\
\ \sin\theta_{\frac d2,i}
\end{array}\right),
$}
\label{equ:equ_6}
\end{equation}
\endgroup
where $\odot$ denotes element-wise multiplication. This implementation leverages the sparsity of the rotation matrix, allowing the computation to be performed using only element-wise operations, thus significantly reducing the computational cost.

Furthermore, since the rotation matrices in Eqs.~(\ref{equ:roma}) and~(\ref{equ:equ_6}) are block-diagonal with independent $2 \times 2$ submatrices, the computation can be efficiently implemented as a parallel application of multiple $2\times2$ rotations across odd-even index pairs. As shown in Fig.~\ref{fig:dkd} (left), we split the $d$-dimensional space of the pre-trained weight matrix $W \in \mathbb{R}^{d \times k}$ into $\frac{d}{2}$ subspaces and rotate each independently. By separating the odd and even rows of $W$, where 
$W^{(j)}$ denotes the $j$-th row of $W$, we define:
\begin{equation}
    \begin{gathered}
W_{ \text{odd }}=\left(W^{(1)}, W^{(3)}, \ldots, W^{(d-1)}\right)^T, \\
W_{ \text{even }}=\left(W^{(2)}, W^{(4)}, \ldots, W^{(d)}\right)^T,
\end{gathered}
\end{equation}
resulting in two matrices $W_{ \text{odd }} \in \mathbb{R}^{\frac{d}{2} \times k}$ and $W_{ \text{even }} \in \mathbb{R}^{\frac{d}{2} \times k}$.

The resulting parallel $2 \times 2$ rotations over each 
odd-even row pair can be expressed compactly as:
\begin{equation}
\begin{aligned}
W_{\text{ro}}^{\text{odd}} &=
\cos(\Theta)\odot W_{\text{odd}}
-\sin(\Theta)\odot W_{\text{even}},\\
W_{\text{ro}}^{\text{even}} &=
\sin(\Theta)\odot W_{\text{odd}}
+\cos(\Theta)\odot W_{\text{even}},
\end{aligned}
\label{equ:rotary}
\end{equation}
where $\odot$ denotes element-wise multiplication,
$\cos(\cdot)$ and $\sin(\cdot)$ are applied element-wise,
and $\Theta \in \mathbb{R}^{\frac{d}{2} \times k}$
is the learnable rotation angle parameter matrix.
The rotated weight matrix
$W_{\text{ro}} \in \mathbb{R}^{d \times k}$
is obtained by interleaving the rows of
$W_{\text{ro}}^{\text{odd}}$ and
$W_{\text{ro}}^{\text{even}}$.

To further reduce the number of trainable parameters, we apply low-rank decomposition to $\Theta$, inspired by LoRA~\cite{hu2022lora}, as follows:
\begin{equation}
    \Theta = A B,
\end{equation}
where $A \in \mathbb{R}^{\frac{d}{2} \times r}$ and $B \in \mathbb{R}^{r \times k}$ are low-rank parameter matrices with rank $r$. Finally, Eq.~(\ref{equ:rotary}) can be rewritten as:
\begin{equation}
\begin{aligned}
W_{\text{ro}}^{\text{odd}} &=
\cos(AB)\odot W_{\text{odd}}
-\sin(AB)\odot W_{\text{even}},\\
W_{\text{ro}}^{\text{even}} &=
\sin(AB)\odot W_{\text{odd}}
+\cos(AB)\odot W_{\text{even}}.
\end{aligned}
\end{equation}

\subsection{Weight Direction-aware Distillation}
\label{sec:dkd}
To fully leverage the directional characteristics observed in distillation, we integrate LoRaD into VSD. This yields a direction-aware distillation framework, which we term Weight Direction-aware Distillation (WaDi). 
As illustrated in Fig.~\ref{fig:dkd} (right), WaDi employs a pre-trained diffusion model $\epsilon_\psi$ as the teacher (real model) and introduces a trainable fake model $\epsilon_\phi$ (initialized from $\epsilon_\psi$) to approximate the student's distribution. The final student model (few-step generator) $G_{\lambda}$, also initialized from $\epsilon_\psi$, is trained to synthesize high-quality images or videos in a few steps. The training procedures are summarized in Algorithms~1 and~2 of the \textit{\textcolor{blue}{Suppl.~G}}.

To enhance alignment with the real distribution, we apply LoRaD to both the student and fake models. Specifically, the few-step generator $G_{\lambda_{\Theta^l}}$ uses a large rank angle matrix $\Theta^l$ to better align with the teacher distribution, while the fake model $\epsilon_{\phi_{\Theta^s}}$ uses a small rank angle matrix $\Theta^s$ to track the student distribution. Finally, we alternate the optimization of $\lambda_{\Theta^l}$ and $\phi_{\Theta^s}$ to jointly improve the quality of the generation. Accordingly, the WaDi training objective can be rewritten from Eq.~(\ref{equ:vsd}) as:
\begin{equation}
\begin{aligned}
\nabla_{\lambda_{\Theta^l}} \mathcal{L}_{\mathrm{wadi}}
&= \mathbb{E}_{t,\epsilon,\boldsymbol{c}}\Bigl[
\omega(t)\bigl(
\epsilon_\psi(\boldsymbol{z}_t,\boldsymbol{c},t)
\\ &\qquad
-\,\epsilon_{\phi_{\Theta^s}}(\boldsymbol{z}_t,\boldsymbol{c},t)
\bigr)\,
\frac{\partial G_{\lambda_{\Theta^l}}(\boldsymbol{z}_{\mathrm{init}},\boldsymbol{c})}{\partial \lambda_{\Theta^l}}
\Bigr].
\end{aligned}
\end{equation}
The training objective for $\epsilon_{\phi_{\Theta^s}}$ can also be rewritten from Eq.~(\ref{equ:ldm}) as:
\begin{equation}
    \min_{\phi_{\Theta^s}} \mathbb{E}_{\boldsymbol{z}_0,t, \epsilon,\boldsymbol{c}}\left\|\epsilon_{\phi_{\Theta^s}}\left(\boldsymbol{z}_t,\boldsymbol{c} ,t\right)-\epsilon\right\|_2^2.
\end{equation}

\begin{table*}[t]
\centering
\caption{Quantitative comparison of WaDi and other methods on VBench. All notations follow Table~\ref{tab:main_score}, and ``Data-free'' refers to training without supervision from real or offline-generated videos.
}
\label{tab:wan_vbench}
\setlength{\tabcolsep}{4.5pt}
\footnotesize
\begin{tabular}{@{}lcccccccccc@{}}
\toprule
Method & Venue & NFE & Type & \makecell{Trainable\\params} & Total $\uparrow$ & Quality $\uparrow$ & Semantic $\uparrow$
  & Data-free & \makecell{Training\\data} & A100 days \\
\midrule

\rowcolor{gray!20}
Wan2.1-T2V-1.3B$^{\wr}$~\cite{wang2025wan} & arXiv'25 & 50$\times$2 & DiT & 1.3B & 83.63 & 84.53 & 79.99 & \xmark & ---
  & --- \\

\rowcolor{gray!20}
Wan2.1-T2V-1.3B$^{\wr}$~\cite{wang2025wan} & arXiv'25 & 4$\times$2 & DiT & 1.3B & 66.63 & 72.15 & 44.55 & \xmark & ---
  & --- \\

\midrule
\multicolumn{11}{@{}l}{\textit{\textbf{Bidirectional Video Diffusion Models}}} \\
\midrule

DMD2$^{\ast}$~\cite{yin2024improved} & NeurIPS'24 & 4 & DiT & 1.3B & 84.26 & \underline{85.67} & 78.61 & \xmark & 16K
  & 4.3 \\

rCM$^{\wr}$~\cite{zheng2025large} & ICLR'26 & 4 & DiT & 1.3B & 82.79 & 84.02 & 77.91 & \xmark & 248K & 470.0 \\

ADV$^{\wr}$~\cite{you2026adv} & CVPR'26 & 4 & DiT & 1.3B & 81.78 & 82.64 & 78.35 & \xmark & 150K+ & 13.5 \\

AnyFlow$^{\wr}$~\cite{gu2026anyflow} & ECCV'26 & 4 & LoRA & 258.1M & \underline{84.46} & 85.27 & \textbf{81.20} & \xmark
  & 256K & 14.7 \\

SMD$^{\wr}$~\cite{zhang2026simplifying} & arXiv'26 & 4 & LoRA & 350.4M & 84.24 & 85.56 & 78.98 & \cmark & 248K & 1.3 \\

DMAD$^{\wr}$~\cite{yu2026dmad} & arXiv'26 & 4 & DiT & 1.3B & 83.66 & 85.10 & 77.89 & \xmark & 42K & 53.0 \\

\rowcolor{blue!10}
WaDi & --- & 4 & LoRaD & 262.5M & \textbf{84.62} & \textbf{85.80} & \underline{79.87} & \cmark & 16K & 2.7 \\

\midrule
\multicolumn{11}{@{}l}{\textit{\textbf{Causal Video Diffusion Models}}} \\
\midrule

CausVid$^{\wr}$~\cite{yin2025slow} & CVPR'25 & 4 & DiT & 1.3B & 83.10 & 84.32 & 78.24 & \xmark & 64K & 18.0 \\

Self Forcing$^{\wr}$~\cite{huang2025self} & NeurIPS'25 & 4 & DiT & 1.3B & 83.80 & 84.58 & 80.70 & \cmark & 38K & 7.8 \\

LongLive$^{\wr}$~\cite{yang2025longlive} & ICLR'26 & 4 & LoRA & 351.0M & 83.00 & 83.56 & 80.75 & \cmark & 248K & 76.6 \\

Causal Forcing$^{\wr}$~\cite{zhu2026causal} & ICML'26 & 4 & DiT & 1.3B & 84.40 & 85.25 & \underline{81.00} & \cmark
  & 64K & 15.5 \\

AnyFlow$^{\wr}$~\cite{gu2026anyflow} & ECCV'26 & 4 & LoRA & 258.1M & 84.23 & 85.15 & 80.53 & \xmark & 256K & 15.3 \\

Salt$^{\wr}$~\cite{ge2026salt} & ECCV'26 & 4 & DiT & 1.3B & \underline{84.49} & 85.38 & 80.91 & \cmark & 64K & 15.0 \\

Video-Mirai$^{\wr}$~\cite{yu2026videomirai} & NeurIPS'26 & 4 & DiT & 1.3B & 84.14 & 84.88 & \textbf{81.17} & \cmark
  & 6.4K & 2.4 \\

Causal-rCM$^{\wr}$~\cite{zheng2026causalrcm} & arXiv'26 & 4 & DiT & 1.3B & 84.46 & \underline{85.41} & 80.68 & \cmark
  & 250K & 65.1 \\

SMD$^{\wr}$~\cite{zhang2026simplifying} & arXiv'26 & 4 & LoRA & 350.4M & 83.59 & 84.69 & 79.18 & \cmark & 248K & 2.2 \\

\rowcolor{blue!10}
WaDi (1.3B teacher) & --- & 4 & LoRaD & 262.5M & 84.12 & 85.33 & 79.29 & \cmark & 16K & 3.8 \\

\rowcolor{blue!10}
WaDi (14B teacher) & --- & 4 & LoRaD & 262.5M & \textbf{84.64} & \textbf{85.62} & 80.70 & \cmark & 24K & 6.3 \\

\bottomrule
\end{tabular}%
\end{table*}

\begin{table*}[t]
\centering
\caption{Quantitative comparison of WaDi and other methods distilled from MiniMax-H3-33B on VideoGen-Eval~\cite{yang2025videogeneval}, following the evaluation protocol of PDMD~\cite{wang2026pdmd}. All notations follow Table~\ref{tab:wan_vbench}, and $\dagger$ denotes results reproduced by PDMD.}
\label{tab:h3}
\setlength{\tabcolsep}{2.5pt}
\footnotesize
\begin{tabular}{@{}lcccccccccccccc@{}}
\toprule
Method & NFE & \makecell{Trainable\\params} & Total $\uparrow$ & Quality $\uparrow$ & Dyn. $\uparrow$
  & Semantic $\uparrow$ & PQ $\uparrow$ & CE $\uparrow$ & CU $\uparrow$ & IS $\uparrow$ & IB $\uparrow$
  & DeSync $\downarrow$ & Data-free & A100 days \\
\midrule
\rowcolor{gray!20}
MiniMax-H3$^{\wr}$~\cite{minimaxh3} & 50$\times$2 & 33.1B & 82.56 & 82.75 & 69.77 & 81.81 & 6.543 & 4.244 & 6.204 & 5.68
  & 0.227 & 0.823 & \xmark & --- \\
\rowcolor{gray!20}
MiniMax-H3$^{\wr}$ ~\cite{minimaxh3} & 4$\times$2 & 33.1B & 80.28 & 80.06 & 48.06 & 81.17 & 5.948 & 3.225 & 5.474 & 3.48
  & 0.122 & 0.877 & \xmark & --- \\
\midrule
DMAD$^{\wr}$ ~\cite{yu2026dmad} & 8 & 691.8M & 82.72 & 82.65 & 62.79 & 83.00 & 6.739 & \underline{4.576}
  & \underline{6.457} & 5.57 & \textbf{0.251} & 0.807 & \xmark & 19.4 \\
PDD Acc$^{\wr}$~\cite{shaul2026pdd} & 8 & 686.2M & 82.89 & 82.80 & 70.80 & \textbf{83.25} & 6.544 & 4.246 & 6.183 & 5.58
  & \textbf{0.251} & 0.817 & \cmark & 199.0 \\
FastH3$^{\wr}$~\cite{fastvideo2026fasth3} & 8 & 35.0B & 82.47 & 82.55 & \textbf{79.84} & 82.16 & \textbf{6.886} & 4.549
  & \textbf{6.468} & 5.34 & 0.211 & \textbf{0.722} & \cmark & 137.1 \\
\midrule

PTD$^{\wr}$~\cite{feng2026ptd} & 4 & 2.79B & 82.21 & 82.45 & 66.93 & 81.22 & 6.073 & 3.447 & 5.631 & 3.91 & 0.142
  & 0.865 & \cmark & 99.6 \\
LongLive-Plug$^{\wr}$~\cite{nvidia2026longliveplug} & 4 & 691.8M & 82.32 & 82.47 & 63.05 & 81.73 & 6.317 & 3.925 & 5.944
  & 5.16 & 0.203 & 0.919 & \xmark & 31.9 \\
LightX2V-Turbo$^{\wr}$~\cite{modeltc2026lightx2v} & 4 & 691.8 M & 82.48 & 82.68 & 68.73 & 81.68 & 6.377 & 3.884 & 6.011
  & 4.76 & 0.149 & 0.841 & --- & 8.6 \\

H3-Turbo$^{\dagger}$~\cite{h3turbolora} & 4 & 389.9M & 81.57 & 81.29 & 54.78 & 82.69 & 6.406 & 3.917 & 6.015 & 4.52
  & 0.183 & 0.839 & --- & 8.0 \\
rCM$^{\dagger}$~\cite{zheng2025large} & 4 & --- & 81.18 & 80.98 & 58.40 & 81.95 & 6.063 & 3.711 & 5.446 & 3.69 & 0.194
  & 0.916 & \xmark & 26.4 \\
AnyFlow$^{\dagger}$~\cite{gu2026anyflow} & 4 & --- & 81.97 & 81.82 & 64.60 & 82.60 & 6.092 & 3.544 & 5.591 & 4.35
  & 0.161 & 0.905 & \xmark & 36.4 \\
DMD$^{\dagger}$~\cite{yin2024one} & 4 & --- & 82.76 & 82.68 & 61.76 & \underline{83.05} & 6.381 & 3.801 & 5.931 & 4.79
  & 0.176 & 0.905 & \cmark & 73.2 \\
DMD2$^{\dagger}$~\cite{yin2024improved} & 4 & --- & 82.27 & 82.51 & 59.95 & 81.34 & 6.305 & 3.434 & 5.871 & 4.06 & 0.153
  & 0.921 & \xmark & 6.7 \\
DMAD$^{\wr}$ ~\cite{yu2026dmad} & 4 & 691.8M & 82.57 & 82.73 & 60.98 & 81.93 & \underline{6.848} & \textbf{4.710}
  & 6.441 & 4.39 & \underline{0.232} & \underline{0.769} & \xmark & 38.8 \\
SMD$^{\wr}$~\cite{zhang2026simplifying} & 4 & 691.8M & 83.00 & 83.19 & 68.48 & 82.21 & 6.485 & 4.165 & 6.184
  & \underline{5.60} & 0.219 & 0.881 & \cmark & 24.3 \\
PDMD $^{\wr}$~\cite{wang2026pdmd} & 4 & 691.8M & 83.06 & 83.45 & 69.25 & 81.50 & 6.575 & 4.177 & 6.244 & 5.56 & 0.188
  & 0.794 & \cmark & 46.6 \\
FastH3$^{\wr}$~\cite{fastvideo2026fasth3} & 4 & 33.1B & \underline{83.13} & \textbf{83.66} & \underline{77.00} & 81.00
  & 6.464 & 3.882 & 6.093 & 5.07 & 0.181 & 0.795 & \cmark & 105.5 \\
\midrule
\rowcolor{blue!10}
WaDi & 4 & 1.10B & \textbf{ 83.25} & \underline{83.56} & 66.67 & 82.02 & 6.612 & 4.211 & 6.250 & \textbf{5.64} & 0.198
  & 0.785 & \cmark & 26.6 \\

\bottomrule
\end{tabular}%
\end{table*}

\section{Experiment}
\label{others}

\subsection{Experimental Setup}
\label{sec:imple}

\minisection{Baselines.}
We compare WaDi with state-of-the-art one-step image generation 
methods across SD 1.5, SD 2.1, and PixArt-$\alpha$, and few-step 
video generation methods across Wan2.1 and MiniMax-H3.
The comparisons cover bidirectional, causal, and joint audio-video 
generation, as detailed in Tables.~\ref{tab:main_score}, 
\ref{tab:wan_vbench}, and \ref{tab:h3}.
For image generation, we reproduce DMD2~\cite{yin2024improved}, 
SiD-LSG~\cite{zhou2024long}, SwiftBrush~\cite{nguyen2024swiftbrush}, 
and PG-SB~\cite{nguyen2024snoopi}, following their default settings, 
except for using JourneyDB~\cite{sun2023journeydb} as the training dataset. 
Specifically, our reproduction of DMD2 adopts the image-free variant 
without the second-stage GAN loss. 
For video generation, we reproduce DMD2 following 
FastGen~\cite{fastgen2026}, using VidProM as the training dataset 
while retaining the original GAN loss.

\minisection{Evaluation Datasets and Metrics.}
For image generation, we evaluate WaDi on the COCO 
2014 and COCO 2017~\cite{lin2014microsoft} datasets, 
using 30k and 5k randomly sampled images, respectively. 
We adopt FID~\cite{heusel2017gans}, CLIP score~\cite{radford2021learning}, 
precision, and recall~\cite{kynkaanniemi2019improved} as evaluation metrics. 
Additional evaluations on HPSv2~\cite{wu2023human} are provided in 
\textit{\textcolor{blue}{Suppl.~J}}.
For video generation, we follow the evaluation protocols of 
Self Forcing~\cite{huang2025self} and PDMD~\cite{wang2026pdmd} 
for Wan2.1 and MiniMax-H3, respectively. 
For Wan2.1, we use 946 expanded VBench~\cite{huang2024vbench} prompts, 
generating five videos per prompt, and report the Total, Quality, 
and Semantic scores. For MiniMax-H3, we use 387 VideoGen-Eval prompts 
to evaluate visual quality, semantic alignment, audio quality and 
diversity, and audio-video alignment.

\minisection{Implementation Details.}
WaDi is implemented in PyTorch and optimized using AdamW~\cite{loshchilov2017decoupled} ($\beta_1=0.9$, $\beta_2=0.999$). LoRaD is applied to all linear layers in the U-Net/DiT architecture.
For image generation, following prior methods~\cite{nguyen2024swiftbrush,dao2024swiftbrush,yin2024improved,yin2024one}, the student shares the teacher's architecture and is initialized with its weights. WaDi uses 1.4M prompts from JourneyDB, with student and fake-model learning rates (LRs) of 1$e$-4 and 1$e$-2, respectively. Training runs for 2 epochs with a batch size of 128 and a classifier-free guidance (CFG) scale of 1.5. Student LoRaD ranks are 256 for SD 1.5 and SD 2.1, and 128 for PixArt-$\alpha$, while the fake-model rank is 32.
For video generation, the bidirectional student shares the teacher's architecture, whereas causal distillation uses a bidirectional teacher and a causal student. We use 32K prompts from VidProM, with student and fake-model LRs of 1$e$-4 and 2$e$-5, respectively. Wan2.1 bidirectional and causal students are trained for 2,000 and 3,000 iterations, respectively, with a batch size of 8; MiniMax-H3 is trained for 2,000 iterations with a batch size of 16. Wan2.1 uses a CFG scale of 5.0. Student and fake-model LoRaD ranks are 256 and 128, respectively.

\subsection{Comparison with State-of-the-Art Methods}
\minisection{Quantitative results.}
\textit{For image generation}, we comprehensively evaluate WaDi on 
the COCO 2014 dataset against SOTA zero-shot one-step generation 
methods across three backbones: SD 1.5, SD 2.1, and PixArt-$\alpha$. 
To ensure fair comparison and considering computational constraints, 
we follow the setup of TiUE~\cite{li2025one} and uniformly reproduce 
WaDi, DMD2, SiD-LSG, and SwiftBrushv2 using 1.4M prompts. 
As shown in Table~\ref{tab:main_score}, WaDi achieves the best FID 
and Recall scores on all backbones, demonstrating superior fidelity 
and diversity. It also ranks first or second in CLIP and Precision, 
indicating strong text-image alignment and perceptual quality. 
Notably, only 9.74\%, 10.92\%, and 13.30\% of the model parameters 
are trainable for SD 1.5, SD 2.1, and PixArt-$\alpha$, respectively, 
highlighting WaDi's parameter efficiency. These improvements stem 
from our proposed LoRaD, which reparameterizes weight updates via 
low-rank rotations to enable stable and efficient distillation. Training costs and HPSv2/COCO 2017 results are reported in \textit{\textcolor{blue}{Suppl.~H, J, and L}}, respectively.

\textit{For video generation}, we evaluate WaDi on Wan2.1 and MiniMax-H3. As shown in Table~\ref{tab:wan_vbench}, WaDi achieves the highest Total and Quality scores in both bidirectional and causal Wan2.1 distillation, while training only about 20\% of the DiT parameters and requiring fewer prompts and A100 days than most baselines. Notably, WaDi remains competitive in causal distillation even with a 1.3B teacher instead of a 14B teacher. WaDi further scales to the 33B MiniMax-H3 audio-video model, achieving the highest Total Score of 83.25 in just 26.6 A100 days (Table~\ref{tab:h3}), although it does not lead on individual dimensions such as dynamic degree.

\begin{figure*}[t]
  \centering

    \includegraphics[width=0.78\linewidth]{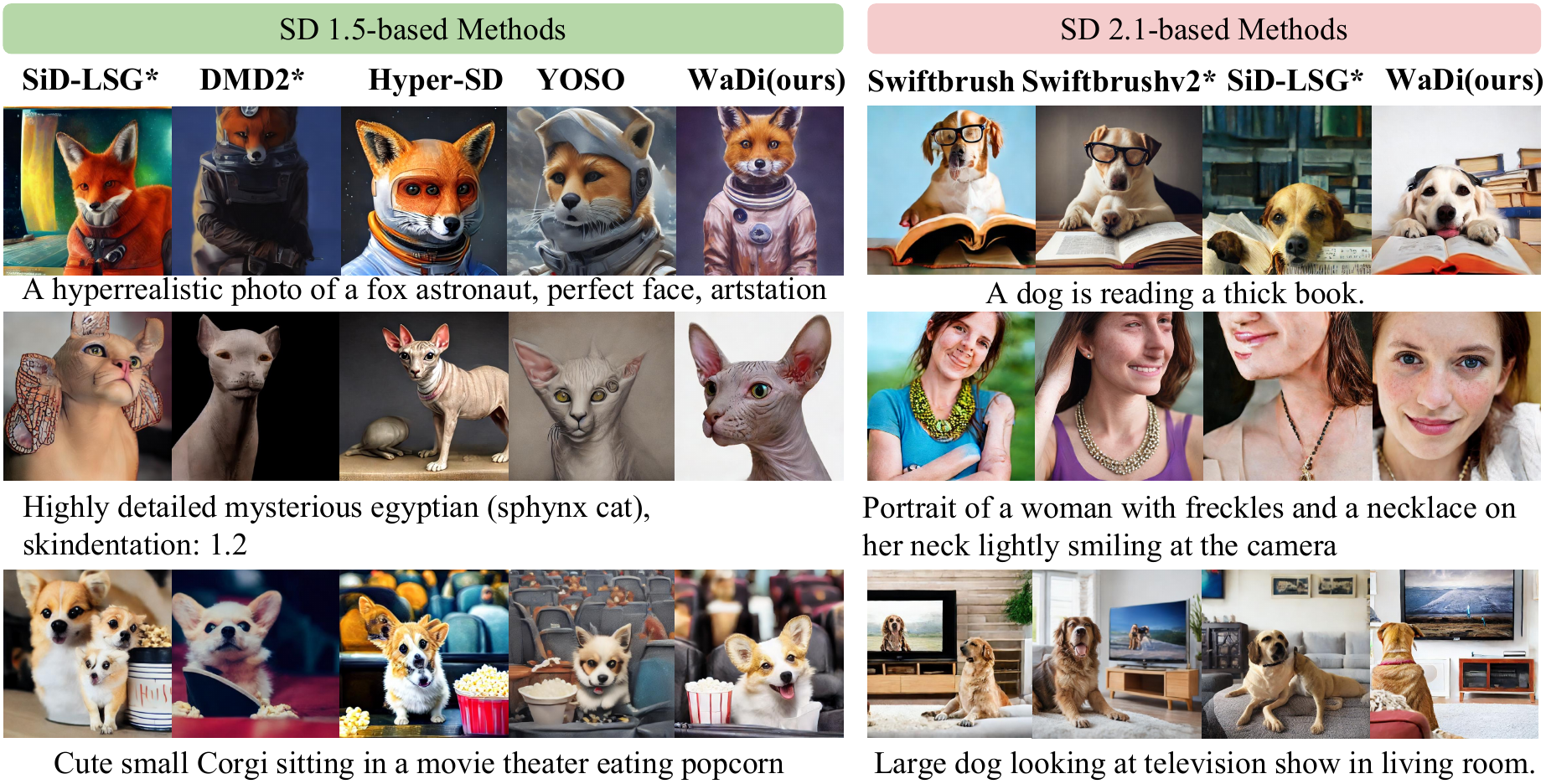}
  \caption{Qualitative comparison with other methods, where $^\ast$ indicates our reproduced results.}
  \label{fig:compared_methods}
\end{figure*}

\begin{figure*}[t]
  \centering

    \includegraphics[width=0.88\linewidth]{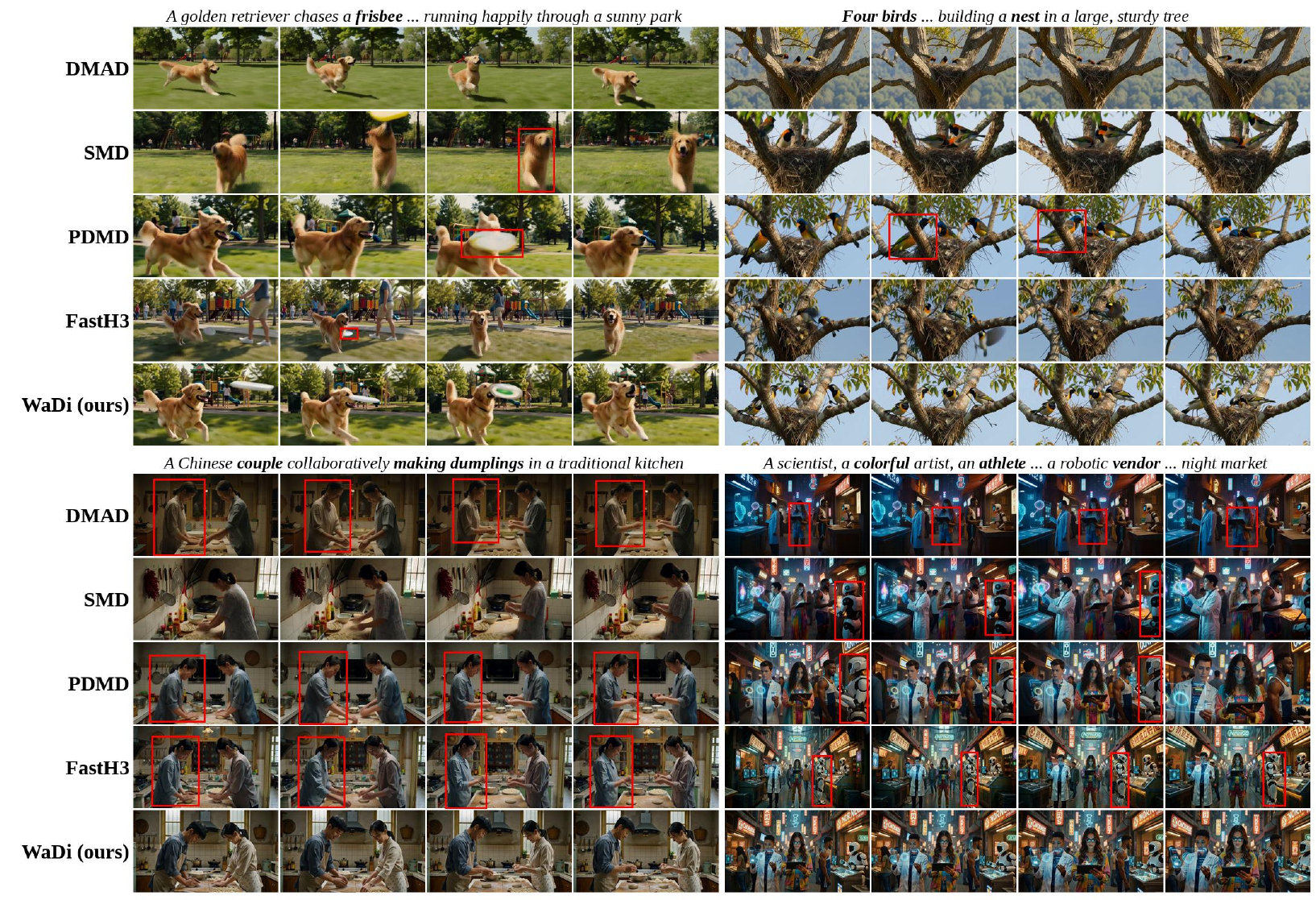}
  \caption{Qualitative comparison with other methods (MiniMax-H3).}
  \label{fig:compared_methods-video}
\end{figure*}

\minisection{Qualitative results.}
Fig.~\ref{fig:compared_methods} compares WaDi with SOTA one-step generation methods based on SD 1.5 and SD 2.1 backbones. Across diverse prompts, WaDi consistently produces visually coherent and semantically aligned results. For example, WaDi better preserves structure and stylistic fidelity in generating the fox astronaut and sphynx cat, capturing sharp features and fine-grained details. It also accurately follows prompts involving specific subjects and contexts (\textit{e.g.}, corgi in a movie theater and dog looking at TV), while alternative methods often miss key attributes or yield unrealistic shapes. More comparisons are provided in the \textit{\textcolor{blue}{Suppl.~M}}. Fig.~\ref{fig:compared_methods-video} presents a qualitative comparison of WaDi with SOTA four-step video generation methods based on MiniMax-H3. WaDi better preserves subject consistency and motion coherence across frames, while accurately capturing object interactions (\textit{e.g.}, a dog chasing a frisbee) and complex multi-subject scenes (\textit{e.g.}, a couple making dumplings and a night market).

\begin{figure}[t]
  \centering

    \includegraphics[width=\linewidth]{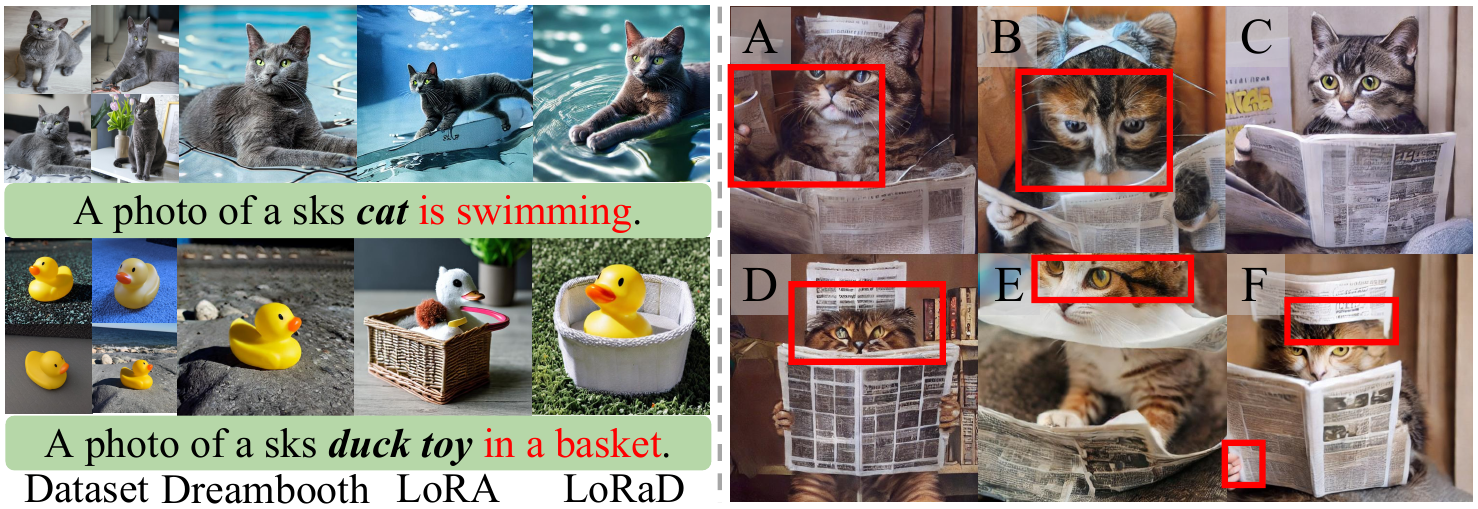}
  \caption{(left) Quality results by DreamBooth with or without LoRaD. (right) One-step image generation with different LoRaD rank configurations.}
  \label{fig:dreambooth}
\end{figure}

The distilled one-step model directly replaces the multi-step U-Net in ControlNet~\cite{zhang2023adding}, Reversion~\cite{huang2024reversion}, and ScaleCrafter~\cite{he2023scalecrafter}, reducing inference time by 86.26\% and 88.89\% for the first two, respectively (see \textit{\textcolor{blue}{Suppl.~F}}). LoRaD also serves as an adapter for \textbf{image customization} with DreamBooth~\cite{ruiz2023dreambooth}. As shown in Fig.~\ref{fig:dreambooth} (left), vanilla DreamBooth overfits, whereas LoRA~\cite{hu2022lora} mitigates overfitting at the cost of subject identity and image fidelity. In contrast, LoRaD preserves subject fidelity while following prompts, achieving a better balance.

\begin{table}[t]
\centering
\caption{Impact of adapter type in WaDi with \textbf{VSD loss}.
DoRA-F denotes DoRA with frozen norms.
NM and DM denote the norm and direction means across all layers.}
\label{tab:abla-type}
\setlength{\tabcolsep}{2.0pt}
\begin{tabular}{@{}lccccc@{}}
\toprule
Metric & LoRA & DoRA & DoRA-F & FT & LoRaD \\
\midrule
\multicolumn{6}{c}{\textit{SD 1.5 on COCO 2017}} \\
\midrule
\#Params & 120.9M & 121.2M & 120.9M & 860.0M & \textbf{83.8M} \\
FID & 25.27 & 26.56 & 24.52 & 23.30 & \textbf{20.86} \\
CLIP & 0.29 & 0.30 & 0.30 & 0.30 & \textbf{0.31} \\
\midrule
\multicolumn{6}{c}{\textit{Wan2.1-1.3B on VBench}} \\
\midrule
\#Params & 350.0M & 350.6M & 350.0M & 1.3B & \textbf{262.5M} \\
Total & 84.06 & 83.78 & 84.42 & 84.26 & \textbf{84.62} \\
Quality & 85.51 & 85.48 & 85.67 & 85.67 & \textbf{85.80} \\
Semantic & 78.25 & 76.99 & 79.43 & 78.61 & \textbf{79.87} \\
\midrule
\multicolumn{6}{c}{\textit{Weight changes (Image/Video)}} \\
\midrule
NM & 0.06/0.01 & 0.03/0.02 & -- & 0.10/0.01 & -- \\
DM & 0.83/0.22 & 0.55/0.21 & 0.92/0.21 & 2.21/0.24 & 2.89/0.26 \\
\bottomrule
\end{tabular}
\end{table}

\begin{figure}[t]
  \centering
  \includegraphics[width=\linewidth]{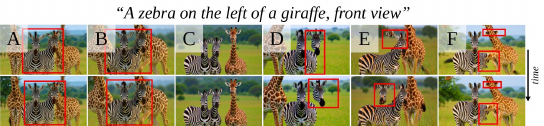}
  \caption{Few-step video generation with different LoRaD rank configurations.}
  \label{fig:rank-abla-video-top}
\end{figure}

\subsection{Ablation Studies}

\minisection{Impact of adapter type.} Table~\ref{tab:abla-type} compares five adaptation methods on COCO 2017 and VBench under VSD loss. For image generation, LoRaD achieves the lowest FID (20.86) and highest CLIP score (0.31) with only 83.8M trainable parameters (\verb|~|31\% fewer than LoRA/DoRA and \verb|~|90\% fewer than FT). Similar benefits are observed in video generation, where LoRaD achieves the highest Total, Quality, and Semantic scores with approximately 25\% fewer trainable parameters than LoRA/DoRA. LoRaD yields the largest direction changes in both image and video distillation (2.89\% and 0.26\%, respectively) while leaving norms unchanged, consistent with our observation that distillation mainly alters weight directions. Unlike DoRA and DoRA-F, which optimize directions via LoRA-style additive updates to normalized weights followed by \textbf{dynamic re-normalization}, LoRaD directly parameterizes \textbf{orthogonal rotations} of pre-trained weights with low-rank angle matrices, preserving norms and operating purely in direction space. LoRaD shows a favorable trade-off between generation quality and parameter efficiency.

\begin{table}[t]
\centering
\caption{Impact of rank configuration in WaDi with \textbf{VSD loss}
on COCO 2014 (SD 1.5) and VBench (Wan2.1-1.3B).}
\label{tab:ablation}
\setlength{\tabcolsep}{1.5pt}
\begin{tabular}{cccccccc}
\toprule
\multirow{2}{*}{Setting}
& \multirow{2}{*}{\makecell{Student\\rank}}
& \multirow{2}{*}{\makecell{Fake rank\\(Img./Vid.)}}
& \multicolumn{2}{c}{Image}
& \multicolumn{3}{c}{Video} \\
\cmidrule(lr){4-5}
\cmidrule(lr){6-8}
& & & FID & CLIP & Total & Quality & Semantic \\
\midrule
A & 64  & 32/128
& 13.64 & \underline{0.30}
& 84.06 & 85.45 & 78.50 \\
B & 128 & 32/128
& 13.16 & 0.29
& \underline{84.42} & \textbf{85.89} & 78.58 \\
C & 256 & 32/128
& \textbf{10.79} & \textbf{0.31}
& \textbf{84.62} & \underline{85.80} & 79.87 \\
D & 512 & 32/128
& \underline{12.75} & \underline{0.30}
& 83.91 & 85.14 & 78.96 \\
E & 256 & 16/64
& 17.53 & 0.29
& 84.30 & 85.34 & \textbf{80.16} \\
F & 256 & 64/256
& 16.98 & \textbf{0.31}
& 84.08 & 85.11 & \underline{79.94} \\
\bottomrule
\end{tabular}
\end{table}

\minisection{Impact of rank configuration.} We conduct ablation studies on COCO 2014 and VBench to assess the impact of rank configuration in WaDi. As shown in Table~\ref{tab:ablation}, we make three key observations: 1) \textbf{\textit{Increasing student rank improves performance up to a threshold.}} Raising the rank from setting A to C reduces FID from 13.64 to 10.79 and improves the Total Score from 84.06 to 84.62, indicating that higher rank enables the student to better capture the teacher's distribution. 2) \textbf{\textit{Increasing the rank beyond a threshold degrades performance.}} Comparing settings C and D, further increasing the rank degrades both image and video generation quality, suggesting that overly large ranks may cause overfitting. 3) \textbf{\textit{Fake model rank affects generation quality.}}Varying the fake model rank (settings C, E, F) substantially worsens FID and lowers the Total and Quality scores in video generation, although the Semantic score slightly increases. In summary, setting C offers a favorable trade-off between model capacity and performance, with fewer structural artifacts and better visual consistency, as illustrated by the image-rank ablation in Fig.~\ref{fig:dreambooth} (right) and the video-rank ablation in Fig.~\ref{fig:rank-abla-video-top}. See \textit{\textcolor{blue}{Suppl.~K}} for details.

\subsection{Training Efficiency}
\label{appendix-ana-slx}
\begin{figure}[t]
  \centering

    \includegraphics[width=0.78\linewidth]{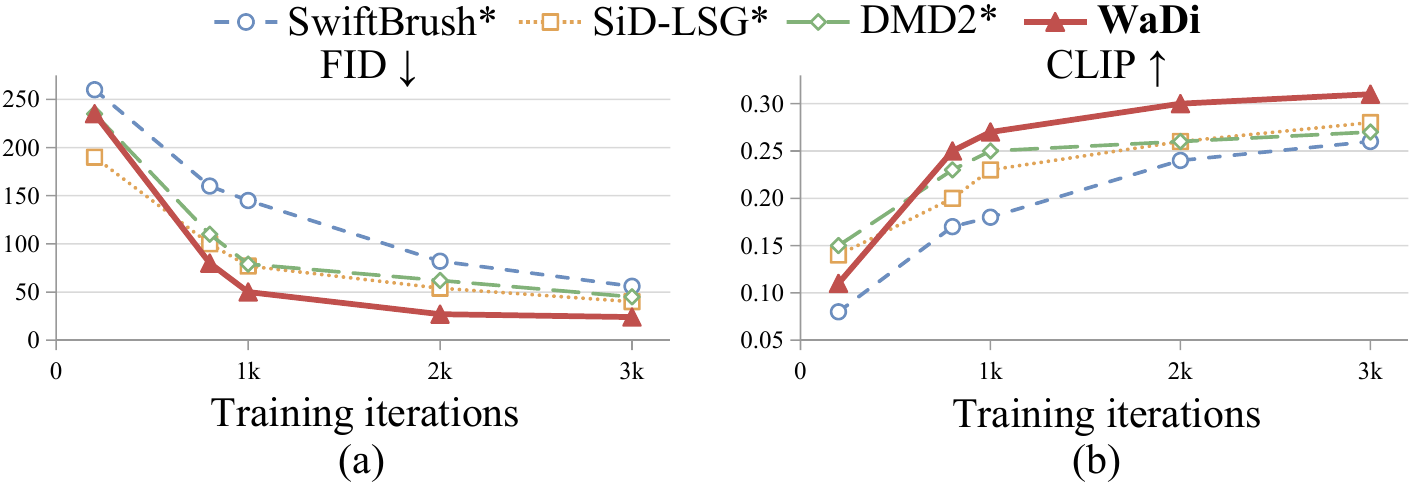}
  \caption{Convergence analysis of WaDi and other methods. $^\ast$ indicates our reproduced results.}
  \label{fig:slx}
\end{figure}

Fig.~\ref{fig:slx} compares the convergence of WaDi with SOTA one-step distillation methods, including SwiftBrush, SiD-LSG, and DMD2. WaDi converges faster and achieves the lowest FID and highest CLIP score at 3,000 iterations, demonstrating improved generation quality and text-image alignment. Qualitative results in \textit{\textcolor{blue}{Suppl.~C}} support these observations.

\begin{figure}[t]
  \centering

    \includegraphics[width=\linewidth]{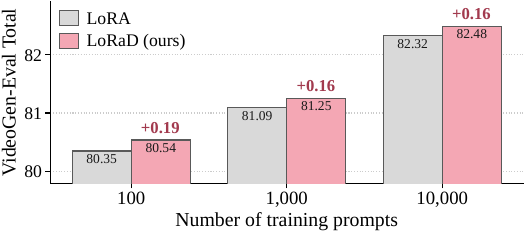}
  \caption{LoRaD vs. LoRA on MiniMax-H3 with different numbers of training prompts (2 epochs each).}
  \label{fig:slx-data}
\end{figure}

We further evaluate data efficiency in MiniMax-H3 video distillation by comparing LoRaD and LoRA with 100, 1,000, and 10,000 training prompts (Fig.~\ref{fig:slx-data}). LoRaD consistently outperforms LoRA across all data scales, demonstrating superior data efficiency.

\section{Limitations and Future Work}
\label{appen:lim}
Given a weight matrix $W \in \mathbb{R}^{d \times k}$, the storage costs of trainable parameters and their gradients for full fine-tuning (FT) and LoRA are $2 \times d \times k$ and $2\times \left(d \times r+r\times k\right)$, respectively. In comparison, LoRaD requires $d \times k + 2 \times \left(\frac{d}{2}\times r + r \times k\right)=d \times k + d \times r + 2 \times r \times k$ when accounting for the reconstruction of the rotated weight matrix during the forward pass. This introduces higher memory overhead than LoRA, although the pre-trained weights remain frozen. As shown in Table~\ref{tab:comparison-memory}, LoRA and LoRaD consume approximately 7\% and 12\% of DMD2's memory, respectively, while maintaining the same inference latency. Future work may explore memory-efficient rotation strategies that avoid explicitly constructing the full rotated matrix, extend LoRaD to broader fine-tuning tasks based on its effectiveness in image customization, and improve the Semantic score on Wan2.1 and dynamic degree on MiniMax-H3 (Tables~\ref{tab:wan_vbench} and~\ref{tab:h3}).

\begin{table}[t]
\centering
\caption{Comparison of different methods in terms of memory, number of trainable parameters, FID, CLIP score, and latency.}
\setlength{\tabcolsep}{1.2pt}{
\begin{tabular}{lccccc}
\toprule
Type & Memory (MB) & \#Train Param. & FID & CLIP & Latency \\
\midrule
LoRA     & 1259  & \underline{120.9M} & 25.27 & 0.29 & 0.11s \\
LoRaD    & 2021  & \textbf{83.8M} & \textbf{20.86} & \textbf{0.31} & 0.11s \\
FT (DMD2) & 17397 & 860M   & \underline{23.30} & \underline{0.30} & 0.11s \\
\bottomrule
\end{tabular}
}

\label{tab:comparison-memory}
\end{table}

\section{Conclusion}
This paper presents Weight Direction-aware Distillation (WaDi), an efficient diffusion distillation framework for few-step visual generation. Through an in-depth analysis of weight changes during diffusion distillation, we find that changes in weight direction serve as a key mechanism in distillation, while changes in norm play a comparatively smaller role. Based on this insight, we introduce the Low-rank Rotation of weight Direction (LoRaD) module to model directional adjustments in a parameter-efficient manner. Extensive experiments demonstrate that WaDi achieves lower FID than existing one-step methods such as DMD, SiD-LSG, and SwiftBrush, while the distilled image model remains compatible with downstream pipelines such as ControlNet. For four-step video generation, WaDi achieves the highest VBench Total Scores in both bidirectional and causal distillation of Wan2.1 and further scales to the 33B MiniMax-H3 audio-video model. Our work offers a novel empirical perspective and practical solution for efficient diffusion model distillation.

\section*{Acknowledgment}

This work was supported by NSFC Grants 62676167 and U24A20330, and Jiangsu Basic Research Program Grant BK20263020. ChatGPT and Claude were used solely for language polishing.
\putbib[main]
\end{bibunit}

\clearpage
\begin{bibunit}[IEEEtran]
\appendix

\section{Statements}
\subsection{Statement}

\textbf{LLM Usage Statement.} We only employed large language models (ChatGPT and Claude) for polishing the language and improving the clarity of expression. These models were not involved in the conception or design of the research, the development or execution of methods or experiments, data processing or statistical analysis, nor in the interpretation of results or the derivation of conclusions; therefore, they had no substantive impact on the core scientific contributions of this work.

\textbf{Ethics Statement.}
We fully recognize the potential ethical risks associated with deploying generative models, including privacy breaches, data misuse, and the amplification of biases. At the same time, we acknowledge the potential misuse of personalization and customization techniques in generating false content and disinformation. To address these concerns, we advocate for and support responsible research and application practices, strictly adhering to relevant laws, regulations, and industry guidelines, while implementing necessary technical and governance measures to minimize the risks of misuse.

\textbf{Reproducibility Statement.} To promote reproducibility, the source code and scripts of our conference version are publicly available. We will release the additional code and scripts for the journal extension to facilitate the reproduction of the new experiments. All experiments in this work were conducted using publicly available datasets.

\subsection{Broader Impacts}
\label{sec:appendix-broader}
WaDi enables one-step image generation and few-step video generation through knowledge distillation, significantly reducing computational resource consumption. At the same time, it promotes creativity among content creators and lowers the barrier to multimedia content creation. However, the technology may also be misused to generate false or harmful images, videos, and audio-visual content, thereby spreading misinformation and raising concerns related to privacy, copyright, and intellectual property.

\section{Further Analysis}
\subsection{Discussion from an Optimization Perspective}
\label{thero-appendix}

Although our empirical results show that distillation primarily alters weight directions while leaving norms nearly unchanged, we further provide an optimization perspective to support this observation. When optimizing only the directional component of weights, each weight column is constrained to lie on a hypersphere of fixed radius, with the norm of each rotated coordinate pair preserved~\cite{absil2008optimization,boumal2023introduction}. Prior work on manifold optimization~\cite{liu2018riemannian,han2021riemannian} suggests that such geometric constraints can contribute to training stability.

In addition, constraining optimization to the hypersphere reduces the degrees of freedom in parameter space, serving as an implicit regularizer. This aligns with modern generalization theory in overparameterized settings, which suggests that limiting parameter complexity improves robustness~\cite{beik2023reactive,barp2022riemann}. LoRaD explicitly models directional changes through learnable 2D rotations, analogous to reparameterizations used in weight normalization~\cite{salimans2016weight}, which have been shown to accelerate convergence and enhance generalization~\cite{salimans2016weight,liu2024dora}.

\begin{figure}[t]
  \centering

    \includegraphics[width=\linewidth]{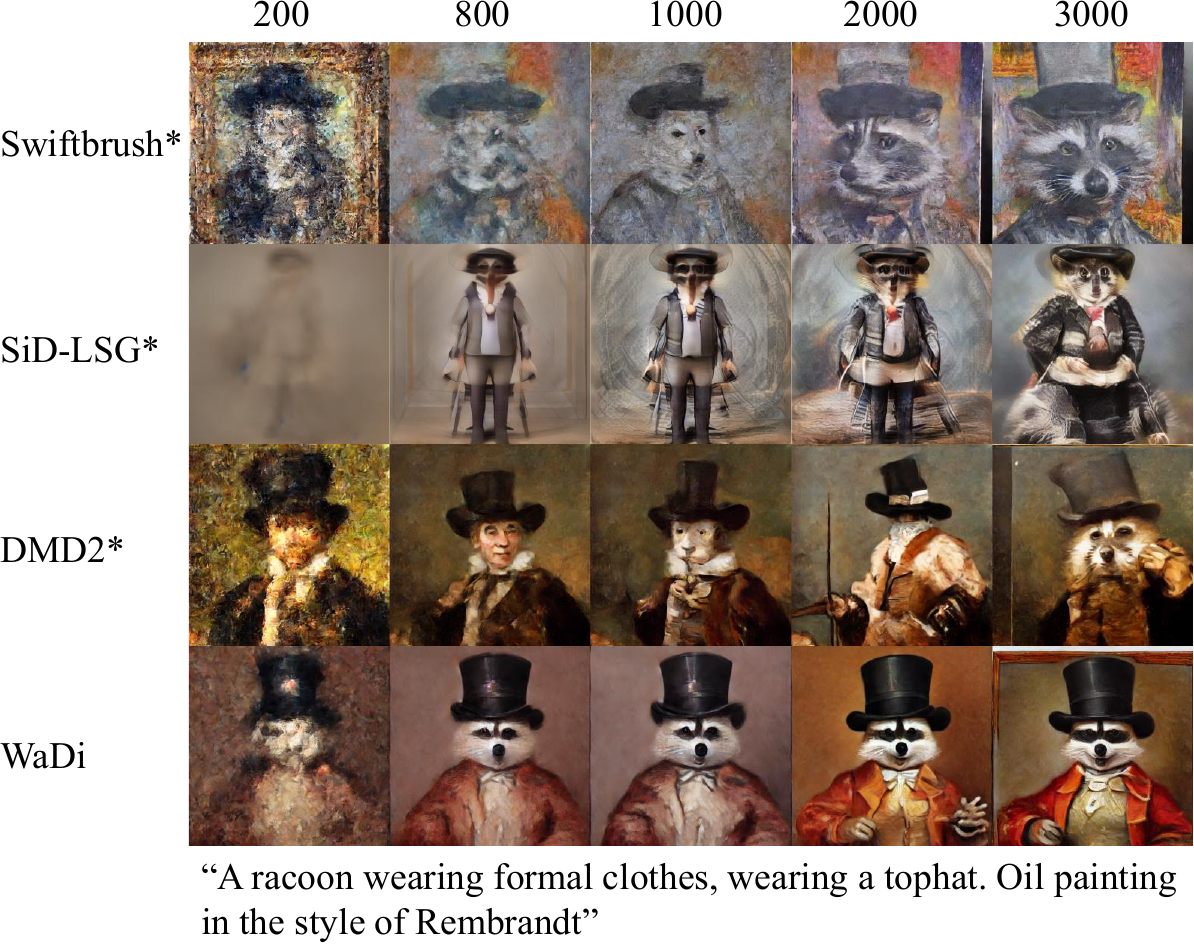}
  \caption{Qualitative results at different training iterations. "*" indicates our reproduced results.}
  \label{fig:slx-vis}
\end{figure}

Optimizing directions alone substantially reduces sensitivity to weight norm and tends to produce smoother loss landscapes~\cite{lyu2022understanding}, favoring flatter minima—empirically associated with better generalization~\cite{kaddour2022flat,arora2018stronger}. These effects are particularly important for robustness under distribution shifts~\cite{fei2025survey}. This intuition is consistent with our empirical findings, including the results in Table~\ref{tab:main_score} and its convergence behavior in Fig.~\ref{fig:slx} and Fig.~\ref{fig:slx-vis}.

\subsection{More Details on Weight Analysis}
\label{appendix:diff-norm-direc}
In our weight analysis, we decompose the weight matrix $W \in \mathbb{R}^{d \times k}$ into a norm vector and direction matrix as follows:
\begin{equation}
W=\mathcal{V}\,\mathrm{diag}(\eta)
\end{equation}
where $\eta \in \mathbb{R}^{1 \times k}$ represents the column-wise norm, and $\mathcal{V} \in \mathbb{R}^{d \times k}$ denotes the normalized direction matrix.

To quantify the difference between the teacher and student U-Net/DiT weights, we compute the mean and standard deviation (STD) of the changes in their norm and direction:
\begin{itemize}
    \item Mean of norm changes: \begin{equation}
    \Delta \eta_{\text{mean}} = \frac{1}{k} \sum_{i=1}^{k} 
\frac{\left| \eta^{i}_{\text{student}} - \eta^{i}_{\text{teacher}} \right|}
     {\eta^{i}_{\text{teacher}}}
    \end{equation}
    
    \item Mean of direction changes: \begin{equation}
    \Delta \mathcal{V}_{\text{mean}}
= \frac{1}{k} \sum_{i=1}^k \sqrt{\sum_{j=1}^d \left(\mathcal{V}_{\text{student}}^{j,i} - \mathcal{V}_{\text{teacher}}^{j,i}\right)^2}.
\end{equation}
    \item STD of norm changes: \begin{equation}
    \Delta\eta_{\text{std}}
= \sqrt{\frac{1}{k} \sum_{i=1}^k 
\left( \frac{\left|\eta^{i}_{\text{student}} - \eta^{i}_{\text{teacher}}\right|}
{\eta^{i}_{\text{teacher}}}
- \Delta\eta_{\text{mean}} \right)^2 }
\end{equation}
    \item STD of direction changes: 
\begin{equation}
\scalebox{0.85}{$
    \Delta \mathcal{V}_{\text{std}}
= \sqrt{\frac{1}{k} \sum_{i=1}^k \left(\sqrt{\sum_{j=1}^d \left(\mathcal{V}_{\text{student}}^{j,i} - \mathcal{V}_{\text{teacher}}^{j,i}\right)^2}-
    \Delta \mathcal{V}_{\text{mean}}
\right)^{2}}
$}
\end{equation}

\end{itemize}

\begin{figure}[t]
  \centering

    \includegraphics[width=0.88\linewidth]{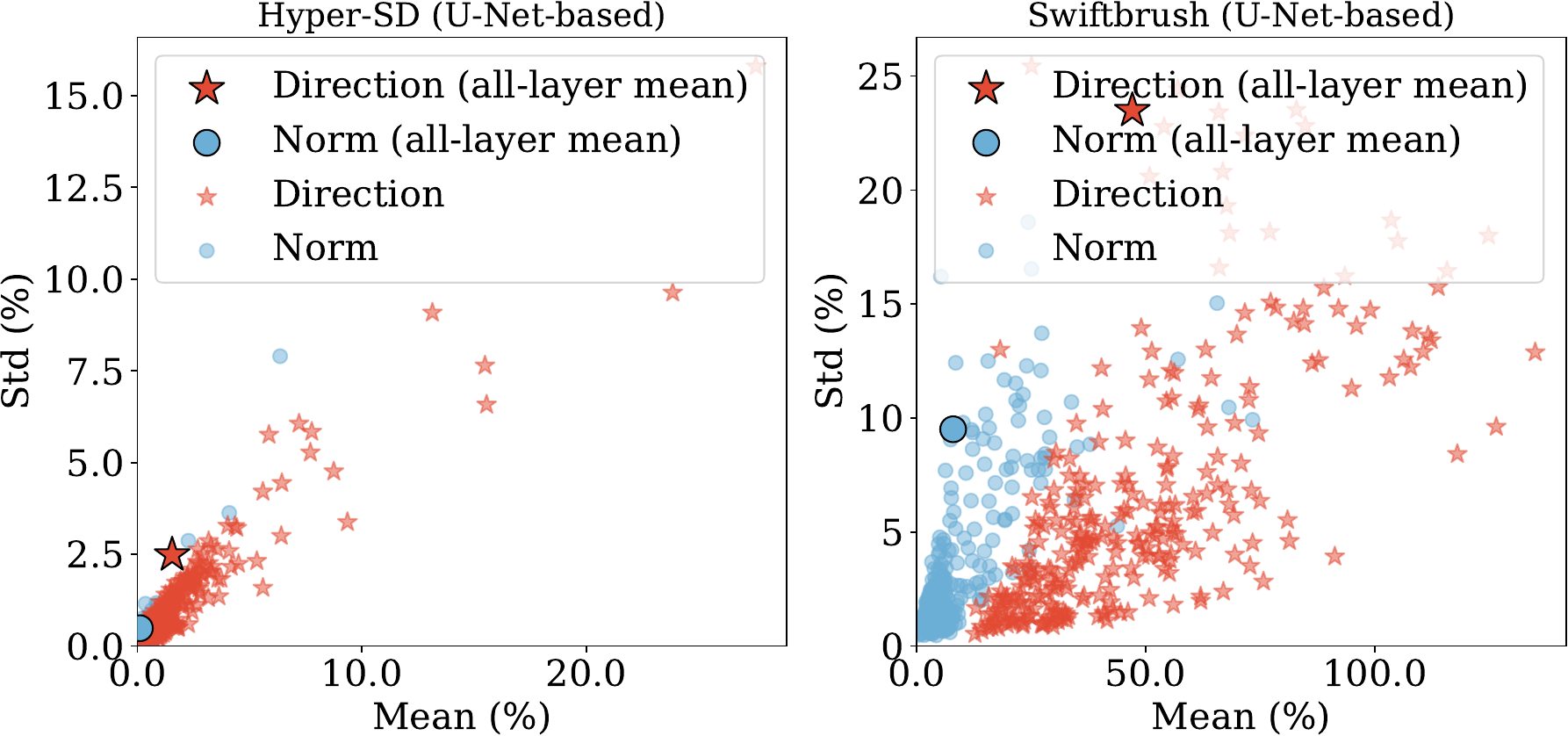}
  \caption{Visualization of changes in weight norm and direction (Hyper-SD~\cite{ren2024hyper} and SwiftBrush~\cite{nguyen2024swiftbrush}). }
  \label{fig:motivation-hyper}
\end{figure}

\begin{figure}[t]
  \centering

    \includegraphics[width=0.88\linewidth]{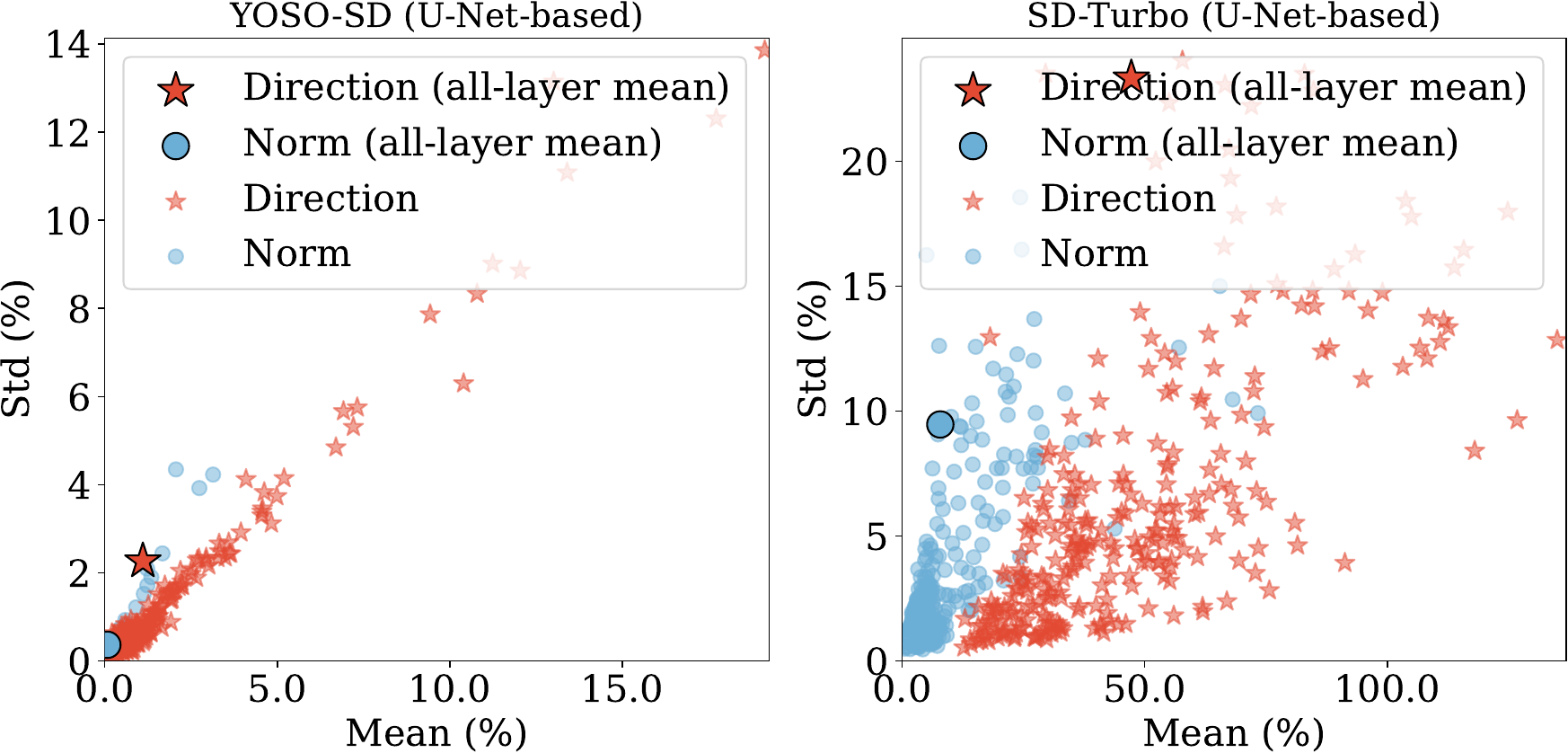}
  \caption{Visualization of changes in weight norm and direction (YOSO~\cite{luo2024you} and SD-Turbo~\cite{sauer2024adversarial}). }
  \label{fig:motivation-yoso}
\end{figure}

\begin{figure}[t]
  \centering

    \includegraphics[width=0.88\linewidth]{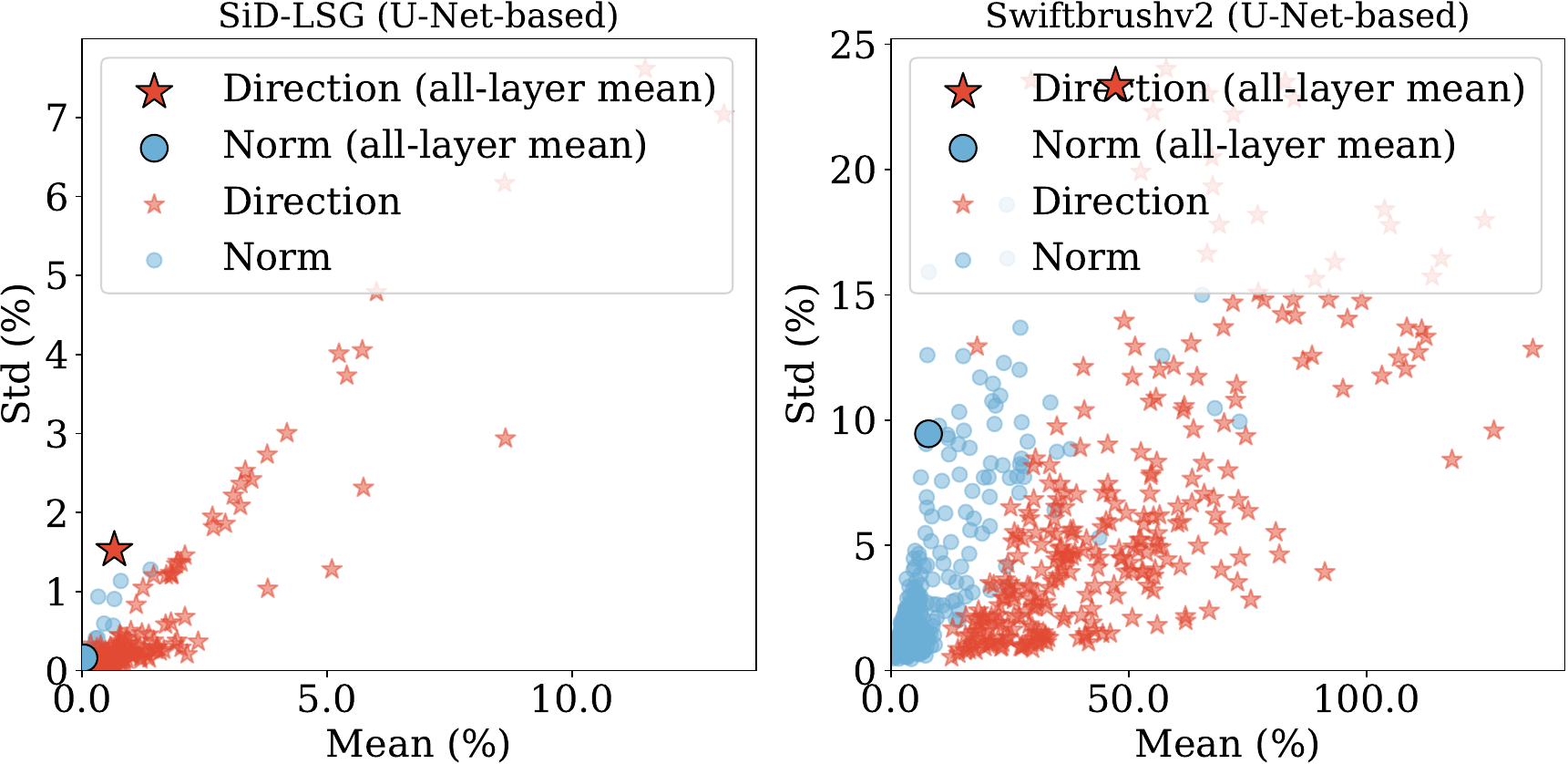}
  \caption{Visualization of changes in weight norm and direction (SiD-LSG~\cite{zhou2024long} and SwiftBrushv2~\cite{dao2024swiftbrush}). }
  \label{fig:motivation-sid}
\end{figure}

\begin{figure}[t]
  \centering

    \includegraphics[width=0.88\linewidth]{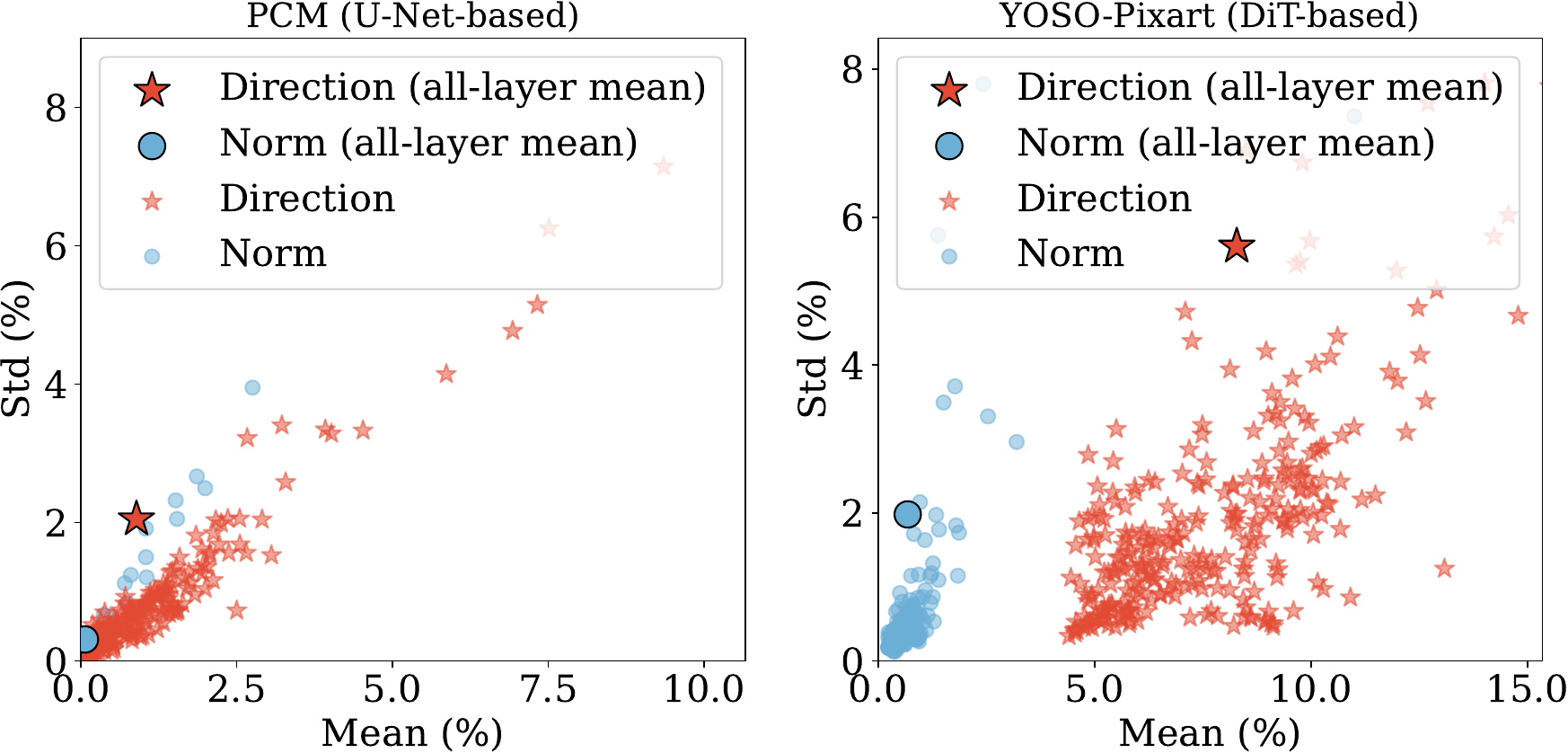}
  \caption{Visualization of changes in weight norm and direction (PCM~\cite{wang2024phased} and YOSO-PixArt~\cite{luo2024you}). }
  \label{fig:motivation-pcm}
\end{figure}

\begin{figure}[t]
  \centering
  \includegraphics[width=\linewidth]{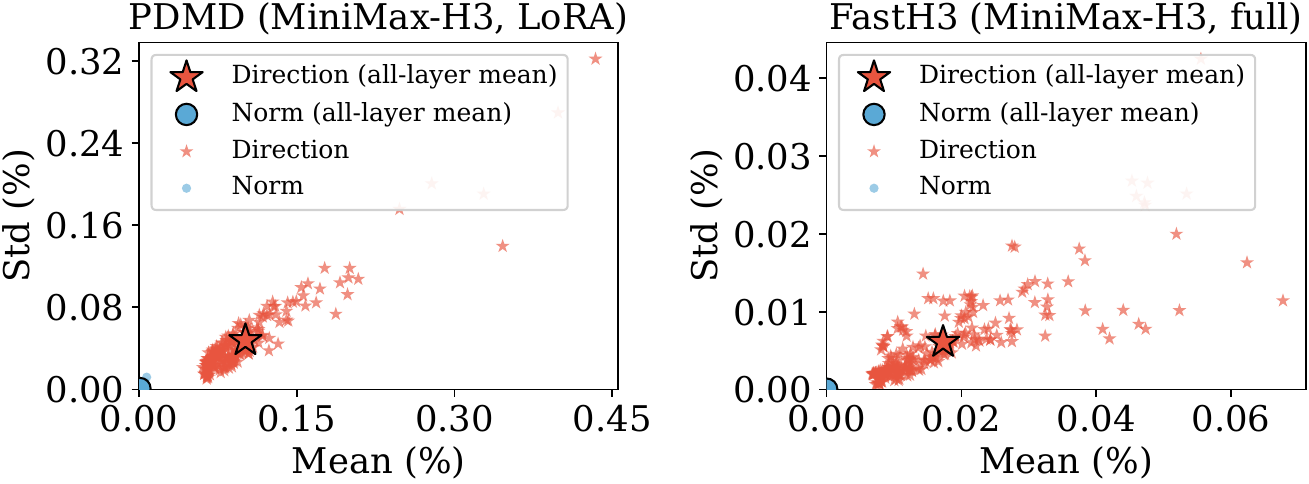}
  \caption{Visualization of changes in weight norm and direction (PDMD~\cite{wang2026pdmd} and FastH3~\cite{fastvideo2026fasth3}).}
  \label{fig:norm-dir-video-bottom}
\end{figure}

As shown in Fig.~\ref{fig:motivation-hyper}, Fig.~\ref{fig:motivation-yoso}, Fig.~\ref{fig:motivation-sid}, and Fig.~\ref{fig:motivation-pcm}, we also provide more visualization results including SwiftBrush~\cite{nguyen2024swiftbrush}, Hyper-SD~\cite{ren2024hyper}, SD-Turbo~\cite{sauer2024adversarial}, YOSO~\cite{luo2024you}, SiD-LSG~\cite{zhou2024long},  SwiftBrushv2~\cite{dao2024swiftbrush}, and PCM~\cite{wang2024phased}, etc. with SD 1.5, SD 2.1 or PixArt-$\alpha$ as the backbone. Similar conclusions can be drawn as in Sec.~\ref{sec:intro}. For video distillation, Fig.~\ref{fig:norm-dir-video-bottom} further presents weight changes in MiniMax-H3 for PDMD~\cite{wang2026pdmd} with LoRA and FastH3~\cite{fastvideo2026fasth3} with full fine-tuning. Similar to the observations in image distillation and Wan2.1 (Fig.~\ref{fig:video-vis-mov}), directional changes consistently dominate norm changes.

\section{Experimental Details}
\subsection{Additional Experimental Details}

\minisection{Evaluation Datasets and Metrics.}
For image generation, we use the Fréchet Inception Distance 
(FID)~\cite{heusel2017gans} to measure image fidelity and 
the CLIP score~\cite{radford2021learning} to evaluate 
text-image semantic alignment. The FID is calculated using 
Inception V3~\cite{szegedy2016rethinking} as the feature 
extractor, while the CLIP score is based on the 
ViT-G/14~\cite{cherti2023reproducible} model. 
We further adopt precision and recall~\cite{kynkaanniemi2019improved} 
to evaluate fidelity and diversity.
For video generation, the VBench prompts for Wan2.1 
are expanded by Qwen2.5-7B-Instruct. 
We adopt the Quality Score and Semantic Score to assess 
visual quality, temporal coherence, and text-video alignment 
across 16 dimensions, with the Total Score computed as their 
weighted average (0.8 and 0.2, respectively).
For MiniMax-H3, the VideoGen-Eval prompts are rewritten 
by Qwen3.8-27B. Visual quality is assessed using seven 
VBench dimensions, while semantic alignment is evaluated 
across nine dimensions using Qwen3.8-27B as the 
vision-language judge. We further adopt Production Quality 
(PQ), Content Enjoyment (CE), Content Usefulness (CU), 
and Inception Score (IS) to evaluate audio quality and 
diversity, and ImageBind Score (IB) and DeSync to assess 
audio-video alignment and temporal synchronization, respectively.

\minisection{Implementation Details.}
LoRaD is applied to all linear layers in the U-Net/DiT 
architecture, including the feedforward layers, 
time\_emb\_proj layers, projection layers, and 
$Q,K,V,\text{out}$ layers. 
Although we observe similar directional changes in 
convolutional layers, applying LoRaD to them introduces 
additional parameter overhead and limits its applicability, 
as architectures such as DiT~\cite{chen2023pixart} 
primarily consist of linear layers. 
Applying LoRaD to linear layers alone already gives the results reported in the main paper (see Table~\ref{tab:linear-conv}).
For image generation, we distill student models based on 
three different backbones, namely SD 1.5~\cite{rombach2022high}, 
SD 2.1~\cite{rombach2022high}, and 
PixArt-$\alpha$ ($256 \times 256$)~\cite{chen2023pixart}. For SiD-LSG~\cite{zhou2024long}, the guidance scales 
$k_1,k_2,k_3,k_4$ are set to 1.5. 

\subsection{More Descriptions of Downstream Tasks}
\label{sec:appendix-scaler}
Controllable generation introduces structured control signals (e.g., edge maps, human pose, or depth maps) into text-to-image models to guide the generation process toward producing images that not only match the textual description but also conform to specific spatial or semantic constraints. By incorporating external structural priors, controllable generation enables fine-grained manipulation of object layout, shape, and orientation—capabilities that are difficult to achieve with pure text prompts alone. Controllable generation plays an important role in tasks such as conditional image synthesis and creative visual design, where strict adherence to user-provided structure is crucial for usability and reliability.

Relation inversion aims to learn specific relational patterns (e.g., handshake, back-to-back, hugging) from a few input images and encode them into relation prompts, which can then be generalized to novel subjects, poses, and styles. Instead of focusing on individual object identity or appearance, relation inversion captures the spatial and semantic relationships between multiple entities, allowing the model to reproduce similar interactions under new contexts. Relation inversion enables controllable multi-subject generation and relational transfer.

High-resolution synthesis aims to generate images beyond the model's training resolution (e.g., $1024 \times 1024$ or higher) with both strong global coherence and rich local detail. Compared to low-resolution generation, this task presents greater challenges in terms of spatial consistency, object fidelity, and fine-grained texture reconstruction. High-resolution synthesis requires the model to capture long-range dependencies across the image while preserving subtle local variations such as edges, patterns, and shading. Despite these challenges, it plays a crucial role in applications such as photo-realistic content creation and artistic image generation.

Image customization aims to learn the visual concept of a specific subject from a few example images and generalize it to new images. Specifically, it involves fine-tuning a pre-trained model to capture and retain the subject’s distinctive visual features, enabling the model to generate personalized images that preserve the subject identity when given new text prompts. This capability is particularly valuable in applications such as creative design, personalized content generation, and artistic image synthesis.

\begin{figure}[t]
  \centering
    \includegraphics[width=0.88\linewidth]{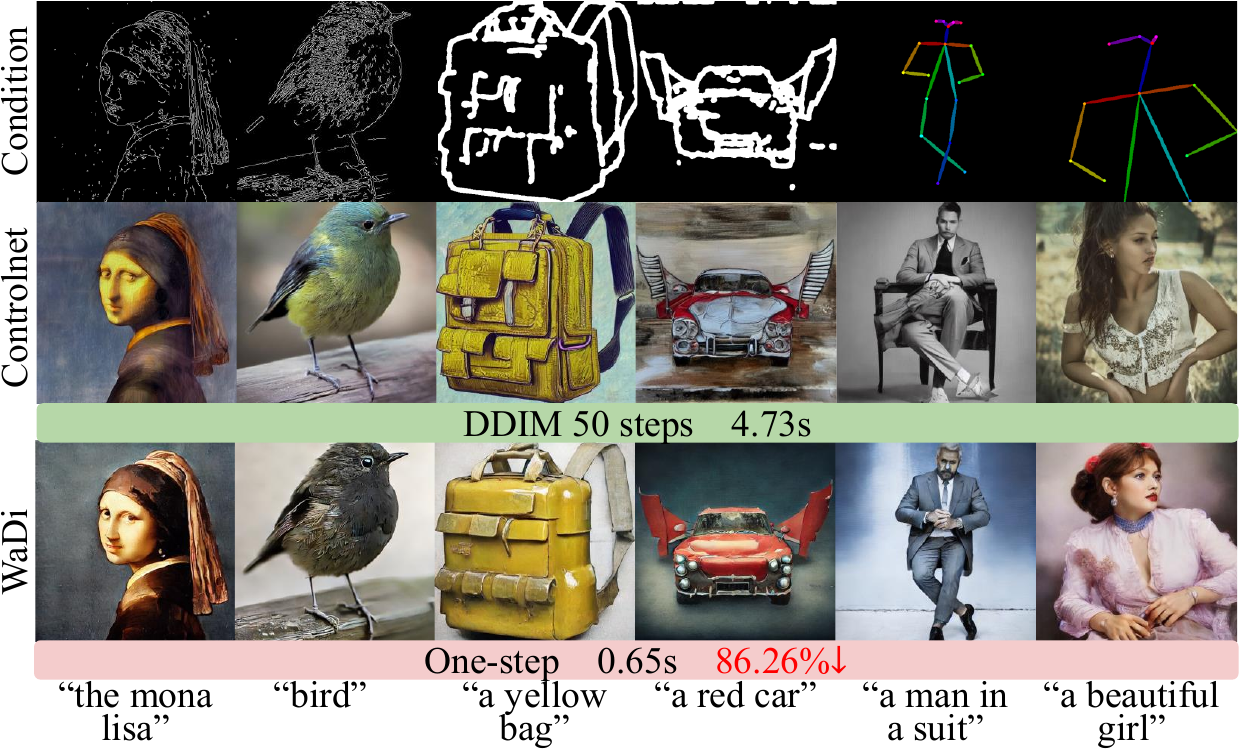}
  \caption{Quality results by ControlNet~\cite{zhang2023adding} with or without WaDi.}
  \label{fig:controlnet}
\end{figure}

\minisection{Controllable generation.}
ControlNet~\cite{zhang2023adding} is a widely used controllable generation model that incorporates spatial conditions into SD~\cite{rombach2022high} for fine-grained control. As shown in Fig.~\ref{fig:controlnet}, applying WaDi to ControlNet significantly improves inference efficiency, reducing inference time by \textbf{86.26\%} while preserving image quality, faithfully following spatial conditions, and maintaining prompt adherence comparable to ControlNet.

\begin{figure}[t]
  \centering

    \includegraphics[width=0.68\linewidth]{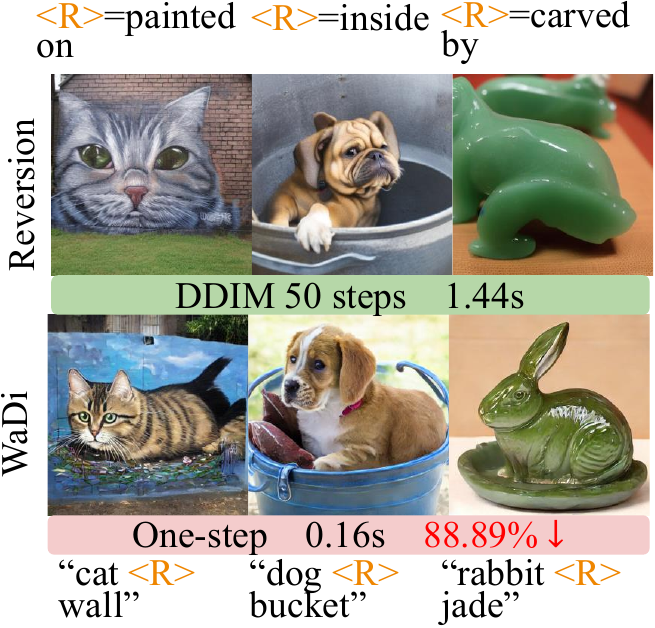}
  \caption{Quality results by Reversion~\cite{huang2024reversion} with or without WaDi.}
  \label{fig:reversion}
\end{figure}

\minisection{Relation inversion.}
Reversion~\cite{huang2024reversion} is the first method to guide specific object relationship synthesis in SD via relational prompts. Integrating WaDi into Reversion significantly accelerates inference. As shown in Fig.~\ref{fig:reversion}, WaDi reduces inference time by \textbf{88.89\%} while producing high-fidelity images that align with the relational prompts, with quality close to that of the original multi-step Reversion.

\begin{figure}[t]
  \centering

    \includegraphics[width=0.88\linewidth]{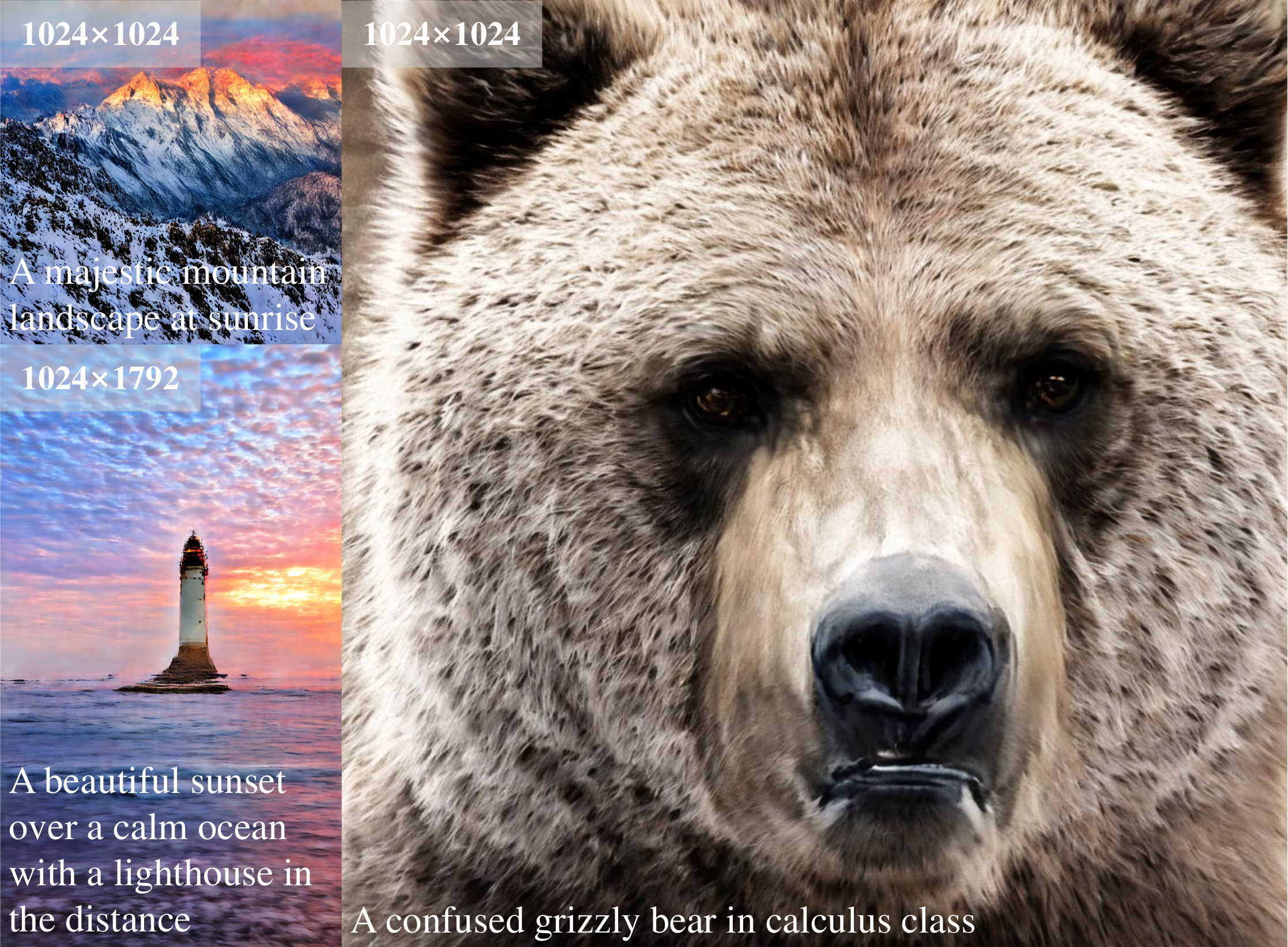}
  \caption{Quality results by ScaleCrafter~\cite{he2023scalecrafter} with WaDi. }
  \label{fig:scalecrafter}
\end{figure}

\minisection{High-resolution synthesis.}
ScaleCrafter~\cite{he2023scalecrafter} enables variable-resolution image generation in SD without retraining, which is accomplished by adjusting receptive fields within the pre-trained U-Net. To address the fixed-resolution limitation inherited from SD 1.5/2.1, we integrate WaDi with ScaleCrafter. As illustrated in Fig.~\ref{fig:scalecrafter}, this combination allows WaDi to generate high-fidelity images at varying resolutions, demonstrating strong scalability.

\minisection{Downstream task settings.} For all tasks except image customization, we replace the original multi-step U-Net with our distilled one-step WaDi model to accelerate inference. For image customization, we apply LoRaD during fine-tuning. 
1) The multi-step baselines (ControlNet~\cite{zhang2023adding}, Reversion~\cite{huang2024reversion}, ScaleCrafter~\cite{he2023scalecrafter}, and DreamBooth~\cite{ruiz2023dreambooth}) use the DDIM~\cite{song2020denoising} scheduler with 50 inference steps. 2) In implementing DreamBooth, LoRA, and LoRaD, we adopt the prior-preservation loss with a weight factor of 1.0, and use the Adam~\cite{kingma2014adam} optimizer. The number of class-conditioned images is set to 200. For DreamBooth, the learning rate (LR) is set to 5e-6 with 800 training steps. For both LoRA and LoRaD, the LR is set to 1e-4, the number of training steps is 1500, and the rank is set to 64.

\subsection{Pseudo Training Code}
Algorithms~\ref{algorithm:1} and~\ref{algorithm:2} present the training procedures of WaDi for one-step image and few-step bidirectional video distillation, and few-step causal video distillation, respectively.

\begin{algorithm}[t]
\caption{WaDi: Image and Bidirectional Video Distillation}
\begin{algorithmic}[1]
\State \textbf{Require:} Pretrained real model $\epsilon_\psi$, fake model $\epsilon_{\phi_{\Theta^s}}$, few-step generator $G_{\lambda_{\Theta^l}}$ with $K$ denoising steps, learning rates $\gamma_1$ and $\gamma_2$, initial timestep $t_{\text{init}}$, time-dependent weight function $\omega \left(t\right)$, prompts dataset $\mathcal{D}$, maximum number of timesteps $T_{\text{max}}$ and noise schedule $\{(\alpha_t,\sigma_t)\}_{t=1}^{T_{\text{max}}}$
\State \textbf{Initialize:} $\phi_{\Theta^s} \gets \psi$, $\lambda_{\Theta^l} \gets \psi$, $t_{\text{init}}=999$
\Repeat
    \State Sample $\boldsymbol{z}_{\text{init}} \sim \mathcal{N}(0, I)$, $\boldsymbol{c} \sim \mathcal{D}$ and $k \sim \mathcal{U}\{1,\dots,K\}$ \Comment{$k$: step whose output is trained}
    \State Set $\boldsymbol{z}_{t_1} \gets \boldsymbol{z}_{\text{init}}$ \Comment{$t_1{=}t_{\text{init}}{>}\dots{>}t_K$: timesteps of the $K$ steps}
    \For{$j=1$ \textbf{to} $k-1$} \Comment{skipped when $K=1$}
        \State $\boldsymbol{z}_{t_{j+1}}=\alpha_{t_{j+1}}\operatorname{sg}\left[G_{\lambda_{\Theta^l}}\left(\boldsymbol{z}_{t_j},\boldsymbol{c}\right)\right]+\sigma_{t_{j+1}}\epsilon$, $\epsilon \sim \mathcal{N}(0, I)$ \Comment{$\operatorname{sg}[\cdot]$: stop-gradient}
    \EndFor
    \State Generate $\boldsymbol{z}_0=G_{\lambda_{\Theta^l}}\left(\boldsymbol{z}_{t_k},\boldsymbol{c}\right)$ \Comment{$K=1$: $\boldsymbol{z}_0=G_{\lambda_{\Theta^l}}(\boldsymbol{z}_{\text{init}},\boldsymbol{c})$}
    \State Sample timestep $t \sim \mathcal{U}(0.02 T_{\text{max}}, 0.98 T_{\text{max}})$ and noise $\epsilon \sim \mathcal{N}(0, I)$
    \State Compute noisy latent $\boldsymbol{z}_t=\alpha_t\boldsymbol{z}_0+\sigma_t\epsilon$
    \State Update $G_{\lambda_{\Theta^l}}$ with
$\Theta^l \gets \Theta^l-\gamma_1
\left[\omega(t)\left(
\epsilon_\psi(\boldsymbol{z}_t,\boldsymbol{c},t)
-\epsilon_{\phi_{\Theta^s}}(\boldsymbol{z}_t,\boldsymbol{c},t)
\right)
\frac{\partial \boldsymbol{z}_0}{\partial \Theta^l}\right]$
    \State Sample another timestep $\tilde{t} \sim \mathcal{U}(0.02 T_{\text{max}}, 0.98 T_{\text{max}})$ and noise $\tilde{\epsilon} \sim \mathcal{N}(0, I)$
    \State Compute noisy latent $\boldsymbol{z}_{\tilde{t}} = \alpha_{\tilde{t}}\boldsymbol{z}_0+\sigma_{\tilde{t}}\tilde{\epsilon}$
    \State Update $\epsilon_{\phi_{\Theta^s}}$ with
$\Theta^s \gets \Theta^s-\gamma_2
\nabla_{\Theta^s}
\left\|\epsilon_{\phi_{\Theta^s}}
(\boldsymbol{z}_{\tilde{t}},\boldsymbol{c},\tilde{t})
-\tilde{\epsilon}\right\|_2^2$
\Until processing all prompts or training budget is exhausted
\State \Return Trained few-step generator $G_{\lambda_{\Theta^l}}$
\end{algorithmic}
\label{algorithm:1}
\end{algorithm}

\begin{algorithm}[t]
\caption{WaDi: Causal Video Distillation}
\begin{algorithmic}[1]
\State \textbf{Require:} Pretrained real model $\epsilon_\psi$, 1.3B teacher model $\epsilon_{\psi_{1.3\mathrm{B}}}$ for fake-model initialization, fake model $\epsilon_{\phi_{\Theta^s}}$, causal few-step generator $G_{\lambda_{\Theta^l}}$ initialized from the Causal Forcing checkpoint~\cite{zhu2026causal}, with $K$ denoising steps, learning rates $\gamma_1$ and $\gamma_2$, initial timestep $t_{\text{init}}$, time-dependent weight function $\omega \left(t\right)$, prompts dataset $\mathcal{D}$, maximum number of timesteps $T_{\text{max}}$ and noise schedule $\left\{(\alpha_t,\sigma_t)\right\}_{t=1}^{t=T_{\text{max}}}$
\State \textbf{Initialize:} $\phi_{\Theta^s} \leftarrow \psi_{1.3\mathrm{B}}$, $\lambda_{\Theta^l} \gets$ causal ODE-initialized generator, $t_{\text{init}}=999$
\Repeat
    \State Sample $\boldsymbol{c} \sim \mathcal{D}$ and $k \sim \mathcal{U}\{1,\dots,K\}$ \Comment{$k$: step whose output is trained}
    \For{$\ell=1$ \textbf{to} $L$} \Comment{$\ell$: chunk index; $L$: number of chunks}
        \State Sample $\boldsymbol{z}_{\text{init}}^{\ell} \sim \mathcal{N}(0, I)$ and set $\boldsymbol{z}_{t_1}^{\ell} \gets \boldsymbol{z}_{\text{init}}^{\ell}$ \Comment{superscript $\ell$: the $\ell$-th chunk}
        \For{$j=1$ \textbf{to} $k-1$} \Comment{$t_1{=}t_{\text{init}}{>}\dots{>}t_K$: timesteps of the $K$ steps}
            \State $\boldsymbol{z}_{t_{j+1}}^{\ell}=\alpha_{t_{j+1}}\operatorname{sg}\left[G_{\lambda_{\Theta^l}}\left(\boldsymbol{z}_{t_j}^{\ell},\boldsymbol{c},\boldsymbol{z}_0^{<\ell}\right)\right]+\sigma_{t_{j+1}}\epsilon$, $\epsilon \sim \mathcal{N}(0, I)$ \Comment{$\operatorname{sg}[\cdot]$: stop-gradient}
        \EndFor
        \State Generate $\boldsymbol{z}_0^{\ell}=G_{\lambda_{\Theta^l}}\left(\boldsymbol{z}_{t_k}^{\ell},\boldsymbol{c},\boldsymbol{z}_0^{<\ell}\right)$ \Comment{$\boldsymbol{z}_0^{<\ell}$: earlier chunks, via KV cache, no gradient}
    \EndFor
    \State Set $\boldsymbol{z}_0=\left[\boldsymbol{z}_0^{1},\dots,\boldsymbol{z}_0^{L}\right]$ \Comment{concatenate chunks into the video}
    \State Sample timestep $t \sim \mathcal{U}(0.02 T_{\text{max}}, 0.98 T_{\text{max}})$ and noise $\epsilon \sim \mathcal{N}(0, I)$
    \State Compute noisy latent $\boldsymbol{z}_t=\alpha_t\boldsymbol{z}_0+\sigma_t\epsilon$
    \State Update $G_{\lambda_{\Theta^l}}$ with
$\Theta^l \gets \Theta^l-\gamma_1
\left[\omega(t)\left(
\epsilon_\psi(\boldsymbol{z}_t,\boldsymbol{c},t)
-\epsilon_{\phi_{\Theta^s}}(\boldsymbol{z}_t,\boldsymbol{c},t)
\right)
\frac{\partial \boldsymbol{z}_0}{\partial \Theta^l}\right]$
    \State Sample another timestep $\tilde{t} \sim \mathcal{U}(0.02 T_{\text{max}}, 0.98 T_{\text{max}})$ and noise $\tilde{\epsilon} \sim \mathcal{N}(0, I)$
    \State Compute noisy latent $\boldsymbol{z}_{\tilde{t}} = \alpha_{\tilde{t}}\boldsymbol{z}_0+\sigma_{\tilde{t}}\tilde{\epsilon}$
    \State Update $\epsilon_{\phi_{\Theta^s}}$ with
$\Theta^s \gets \Theta^s-\gamma_2
\nabla_{\Theta^s}
\left\|\epsilon_{\phi_{\Theta^s}}
(\boldsymbol{z}_{\tilde{t}},\boldsymbol{c},\tilde{t})
-\tilde{\epsilon}\right\|_2^2$
\Until processing all prompts or training budget is exhausted
\State \Return Trained causal few-step generator $G_{\lambda_{\Theta^l}}$
\end{algorithmic}
\label{algorithm:2}
\end{algorithm}

\subsection{Comparison of Training and Inference Time}
\label{appendix-more-compar}
\begin{table*}[htbp]
  \centering
  \caption{Comparison of inference and training times of our method vs. other methods on the zero-shot benchmark of COCO 2014. $^\ast$ indicates our reproduced results, and $^\wr$ indicates results using the official pre-trained models. ‘-’ denotes unknown. Best and second-best scores are in \textbf{bold} and \underline{underline}, respectively.}
  \resizebox{\textwidth}{!}{
    \begin{tabular}{ccccccccc}
    \toprule
    \textbf{Method} & \textbf{NFE}  & \textbf{Type}  & \textbf{Trainable params} & \textbf{FID} $\downarrow$ & \textbf{CLIP} $\uparrow$  & \textbf{Image-free?} & \textbf{Inference} & \textbf{A100 Days} \\
    \midrule
    \rowcolor{gray!20}\multicolumn{9}{c}{Stable Diffusion 1.5-based backbone} \\
    SD 1.5 ($\textit{cfg}=3.0$)~\cite{rombach2022high} & 25$\times$2    & U-Net  & 860M  & 8.78  & 0.30   & \xmark     & 1.11s & 4783 \\
    LCM-LoRA~\cite{luo2023lcm}$^\wr$ & 1     & LoRA  &  67.50M     & 77.73 & 0.24  & \xmark     & 0.11s & 1.3 \\
    InstaFlow~\cite{liu2023instaflow} & 1     & U-Net  & 860M  & 13.10  & 0.28  &    \xmark   & 0.11s & 183.2 \\
    UFOGen~\cite{xu2024ufogen} & 1     &    U-Net   &    860M   & 12.78 & -     &   \xmark    & -     & - \\
    DMD~\cite{yin2024one}   & 1     & U-Net  & 860M  & \underline{11.49} & \textbf{0.32}  & \xmark     & 0.11s & 108 \\
    DMD2~\cite{yin2024improved}$^\ast$ & 1     & U-Net  & 860M  & 12.96 & 0.30 & \cmark     & 0.11s & 5.1 \\
    SiD-LSG~\cite{zhou2024long}$^\ast$ & 1     & U-Net  & 860M  & 14.27 & 0.30 & \cmark     & 0.11s & 6.4 \\
    PCM~\cite{wang2024phased}   & 1     & U-Net  & 860M  & 17.91 & 0.29  &    \xmark   & -     & - \\
    Hyper-SD~\cite{ren2024hyper}$^\wr$ & 1     & LoRA  &   67.25M    & 22.90  & \underline{0.31}  &   \xmark    & 0.11s & 33.3 \\
    YOSO~\cite{luo2024you}$^\wr$  & 1     & LoRA  & 67.25M  &    23.68   &   0.29    &   \xmark    & 0.11s & 20 \\
    \rowcolor{blue!10} WaDi & 1     & LoRaD & 83.80M & \textbf{10.79} & \underline{0.31} & \cmark     & 0.11s & 2.1 \\
    \midrule
    \rowcolor{gray!20}\multicolumn{9}{c}{Stable Diffusion 2.1-based backbone} \\
    \midrule
    SD 2.1 ($\textit{cfg}=3.0$)~\cite{rombach2022high} & 25$\times$2    & U-Net  & 865M  & 9.60  & 0.32  & \xmark     & 1.04s & 8332 \\
    SD-Turbo~\cite{sauer2024adversarial}$^\wr$ & 1     & U-Net  & 865M  & 16.14 & \textbf{0.33} &    \xmark   & 0.11s & - \\
    SwiftBrush~\cite{nguyen2024swiftbrush} & 1     & U-Net  & 865M  & 16.67 & 0.29  &   \cmark    & 0.11s & 4.1 \\
    SwiftBrushv2~\cite{dao2024swiftbrush}$^\ast$ & 1     & U-Net+LoRA & 884.14M & 15.98 & \textbf{0.33}  &   \cmark    & 0.11s & 24.1 \\
    SiD-LSG~\cite{zhou2024long}$^\ast$ & 1     & U-Net  & 865M  & 15.17 & 0.30 &    \cmark   & 0.11s & 6.4 \\
    TiUE~\cite{li2025one}$^\wr$ & 1     & U-Net  & 865M  & \underline{13.49} & \underline{0.31} &    \cmark   & 0.16s & 3.9 \\
    \rowcolor{blue!10} WaDi & 1     & LoRaD & 94.43M & \textbf{12.34} & \underline{0.31} &    \cmark   & 0.11s & 2.1 \\
    \midrule
    \rowcolor{gray!20}\multicolumn{9}{c}{PixArt-$\alpha$-based backbone $256 \times 256$} \\
    PixArt-$\alpha$ ($\textit{cfg}=4.5$)~\cite{chen2023pixart}$^\wr$ & 20$\times$2    & DiT   & 0.6B  & 8.75 & 0.32  &   \xmark    & 0.59s & 753 \\
    SwiftBrush~\cite{nguyen2024swiftbrush}$^\ast$ & 1     & DiT   & 0.6B  & 29.89 & \underline{0.28} &    \cmark   & 0.05s & 2.6 \\
    PG-SB~\cite{nguyen2024snoopi}$^\ast$ & 1     & DiT   & 0.6B  & \underline{25.58} & \underline{0.28} &     \cmark  & 0.05s & 2.6 \\
    \rowcolor{blue!10}WaDi   & 1     & LoRaD & 81.22M & \textbf{18.99} & \textbf{0.30} &    \cmark   & 0.05s & 1.6 \\
    \bottomrule
    \end{tabular}
    }
  \label{tab:time-compare}
\end{table*}

We compared the performance of WaDi with other state-of-the-art (SOTA) methods on the zero-shot benchmark of COCO 2014. As shown in Table~\ref{tab:time-compare}, WaDi has the same inference time as other one-step methods (0.11 s on SD 1.5 and SD 2.1). In terms of training, WaDi completes distillation in only 2.1 A100 GPU days, significantly outperforming methods like InstaFlow~\cite{liu2023instaflow} and DMD~\cite{yin2024one}, which require much longer training times. WaDi achieves SOTA FID (10.79) and competitive CLIP score (0.31), striking a strong balance between speed and performance, particularly in image-free settings. This makes WaDi an efficient distillation solution, especially in environments with limited computational resources.

We measured the inference time of the models on a server equipped with an NVIDIA A40 GPU, using a batch size of 1. The experiments were conducted with PyTorch 2.4.0 and Hugging Face Diffusers 0.25.0, with the inference time including the computation of the text encoder and latent decoder.

\subsection{User Study Details}
\label{sec:appendix-user-detal}
\begin{figure}
    \centering
    \includegraphics[width=\linewidth]{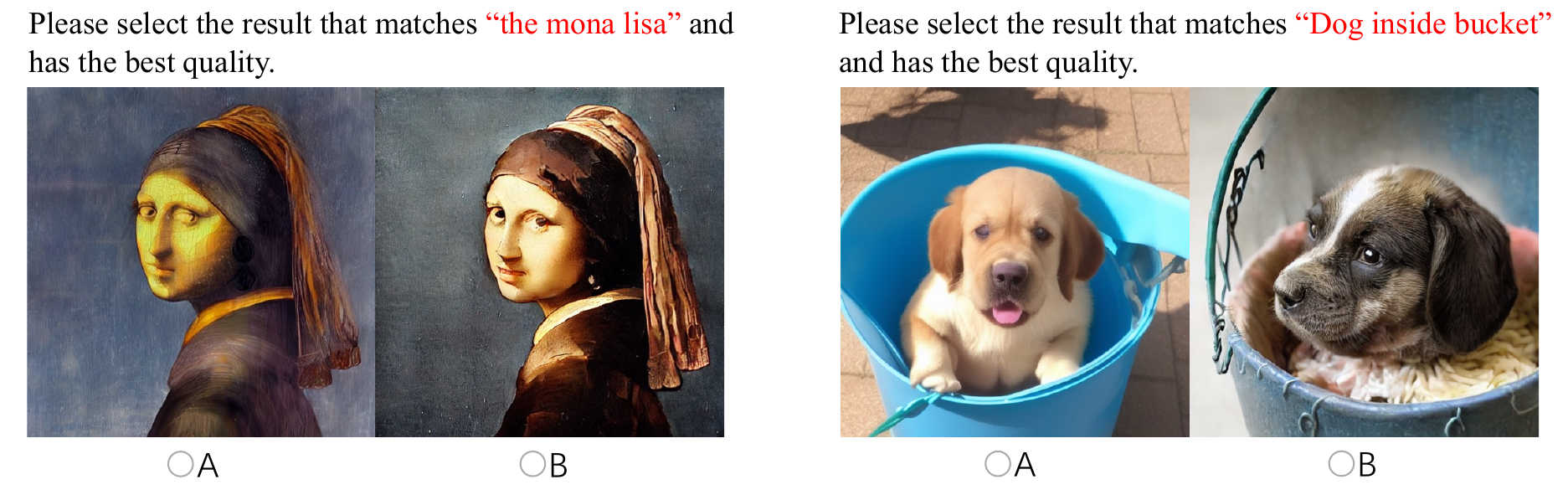}
    \caption{User study examples.}\label{fig:user_study_detail}
\end{figure}
\begin{figure}[t]
  \centering

    \includegraphics[width=\linewidth]{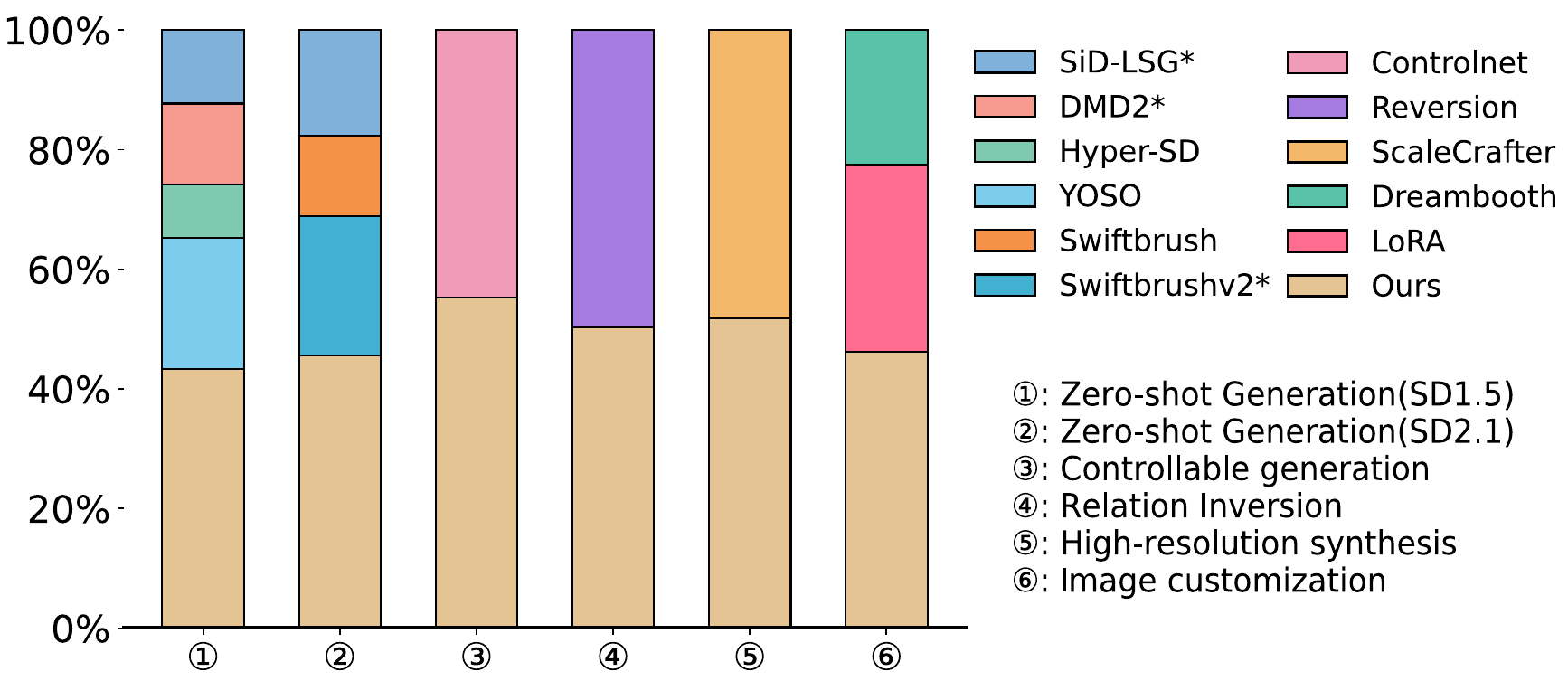}
  \caption{User study results compared to other methods.}
  \label{fig:user_study}
\end{figure}

To evaluate image quality and text-image alignment, we conducted a user study with 57 volunteers from our university, covering zero-shot generation and downstream tasks. The questionnaire consisted of 44 questions, each presenting several images, one generated by WaDi and the others by alternative approaches, including SiD-LSG~\cite{zhou2024long}, DMD2~\cite{yin2024improved}, Hyper-SD~\cite{ren2024hyper}, YOSO~\cite{luo2024you}, SwiftBrush~\cite{nguyen2024swiftbrush}, SwiftBrushv2~\cite{dao2024swiftbrush}, ControlNet~\cite{zhang2023adding}, Reversion~\cite{huang2024reversion}, DreamBooth~\cite{ruiz2023dreambooth}, LoRA~\cite{hu2022lora}, and ScaleCrafter~\cite{he2023scalecrafter}. An example of the questionnaire is shown in Fig.~\ref{fig:user_study_detail}. As shown in Fig.~\ref{fig:user_study}, the results demonstrate the superiority of our method over existing baselines in terms of user preference.

\subsection{Results for HPSv2}
\label{appendix-hpsv2}
Table~\ref{tab:main_score_HPSv2} presents a quantitative comparison of WaDi with other SOTA methods on the HPSv2 benchmark. With an average score of 26.20, WaDi outperforms several competitive methods, including SiD-LSG~\cite{zhou2024long} (26.11) and YOSO~\cite{luo2024you} (26.05). Notably, WaDi excels in the photo category, achieving a score of 26.80, dindicating strong human-preference scores on photo-style prompts. It is worth noting that Hyper-SD~\cite{ren2024hyper} achieves SOTA performance across all metrics, thanks to its use of the aesthetic predictor of LAION dataset, the ImageReward~\cite{xu2023imagereward} aesthetic preference reward model, and the SOLO~\cite{wang2020solo} visual perception model, which guide the optimization process through multiple supervision signals.
\begin{table}[t]
\centering
\caption{Quantitative comparison of WaDi and other methods on HPSv2 results. $^\ast$ indicates our reproduced results, and $^\wr$ indicates results using the official pre-trained models. ‘-’ denotes unknown. Best and second-best scores are in \textbf{bold} and \underline{underline}, respectively.}
\resizebox{\linewidth}{!}{
\begin{tabular}{cccccc}
\toprule
\textbf{Method} & \textbf{Anime} & \textbf{Photo} & \textbf{Concept Art} & \textbf{Paintings} & \textbf{Average} \\
\midrule
\rowcolor{gray!20} \multicolumn{6}{c}{Stable Diffusion 1.5-based backbone} \\
SD 1.5~\cite{rombach2022high} & 26.51 & 27.19 & 26.06 & 26.12 & 26.47 \\
\cdashline{1-6}
InstaFlow~\cite{liu2023instaflow} & 26.10 & 26.62 & \underline{25.92} & \underline{25.95} & 26.15 \\
DMD2~\cite{yin2024improved}$^\ast$ & 25.65 & 26.13 & 24.98 & 25.22 & 25.49 \\
SiD-LSG~\cite{zhou2024long}$^\ast$ & 26.24 & 26.46 & 25.88 & 25.86 & 26.11 \\
Hyper-SD~\cite{ren2024hyper}$^\wr$ & \textbf{27.37} & \textbf{27.59} & \textbf{27.13} & \textbf{27.15} & \textbf{27.31} \\
YOSO~\cite{luo2024you}$^\wr$ & 26.24 & 26.26 & \underline{25.92} & 25.79 & 26.05 \\
\rowcolor{blue!10} WaDi & \underline{26.39} & \underline{26.80} & 25.79 & 25.81 & \underline{26.20} \\
\bottomrule
\end{tabular}
}
\label{tab:main_score_HPSv2}
\end{table}

\subsection{Additional Ablation Studies}
\label{sec:appendix-ablation}

In our main experiments, we apply LoRaD only to linear layers to achieve a better trade-off between performance and parameter efficiency. As shown in Table~\ref{tab:linear-conv}, extending LoRaD to convolutional layers doubles the trainable parameters and degrades FID (10.79 vs. 16.42), possibly due to overfitting.

\begin{table}[t]
\centering
\caption{Ablation experiments on the impact of LoRaD application layer types.}
\begin{tabular}{cccc}
\toprule
Type & \#Trainable Params & FID & CLIP \\
\midrule
Linear          & 83.8M   & \textbf{10.79} & \textbf{0.31} \\
Linear + Conv   & 174.89M & 16.42          & 0.30 \\
\bottomrule
\end{tabular}

\label{tab:linear-conv}
\end{table}

To ensure the student initially matches the teacher, we initialize the student network with teacher weights. Specifically, in LoRaD, we set the low-rank matrix $A=0$ and initialize $B$ with Xavier, resulting in $AB=0$ at the start of training—thus applying no rotation and preserving the teacher's parameter directions. As shown in Table~\ref{tab:init-ablation}, we also experimented with Xavier initialization for both $A$ and $B$, which led to a significantly worse FID (10.79 $\rightarrow$ 18.41), indicating degraded convergence. This may be because non-zero initialization perturbs the pretrained model and causes optimization to converge to a suboptimal region, thereby affecting final performance.

Our zero initialization follows recent work. For example, both LoRA~\cite{hu2022lora} and DoRA~\cite{liu2024dora} set $\Delta W=0$ 
 at the beginning of training, making the model initially equivalent to the pretrained weights $W_0$
, thus avoiding disruption of the original model behavior. Similarly, ControlNet~\cite{zhang2023adding} initializes the image-conditional branch to output zero, ensuring that the initial behavior remains consistent with the base model and allowing conditional control signals to be gradually introduced through training. This prevents training instability or performance degradation caused by the premature influence of untrained control branches. We believe that pretrained weights provide a strong anchor for distillation models, making optimization more stable and convergence easier. In addition, recent work PiSSA~\cite{meng2024pissa} is the first to apply SVD to the original model, leveraging principal singular values and vectors to initialize the adapter for fine-tuning. This approach further accelerates LoRA’s convergence and improves its performance. These observations collectively highlight the crucial role of good initialization in achieving both fast convergence and strong final performance. Motivated by this, we plan to further investigate initialization strategies for LoRaD in future work.

\begin{figure}[t]
  \centering
  \includegraphics[width=\linewidth]{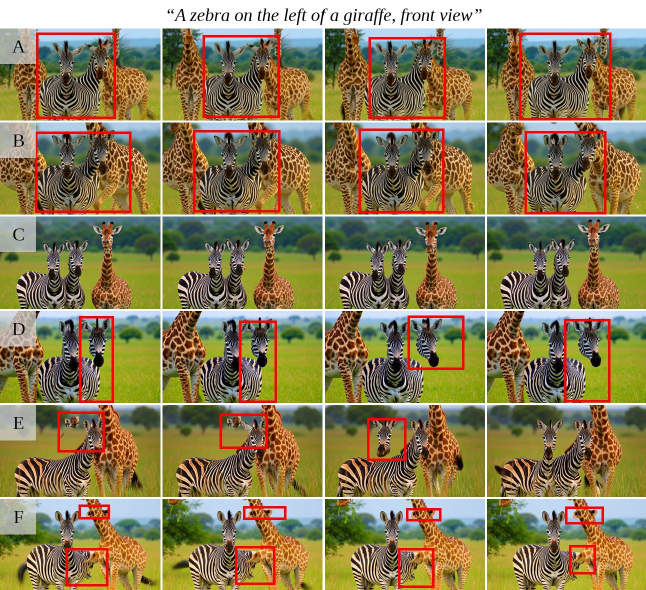}
  \caption{Few-step video generation with different LoRaD rank configurations.}
  \label{fig:rank-abla-video-top-sup}
\end{figure}

\begin{figure}[t]
  \centering
  \includegraphics[width=0.95\linewidth]{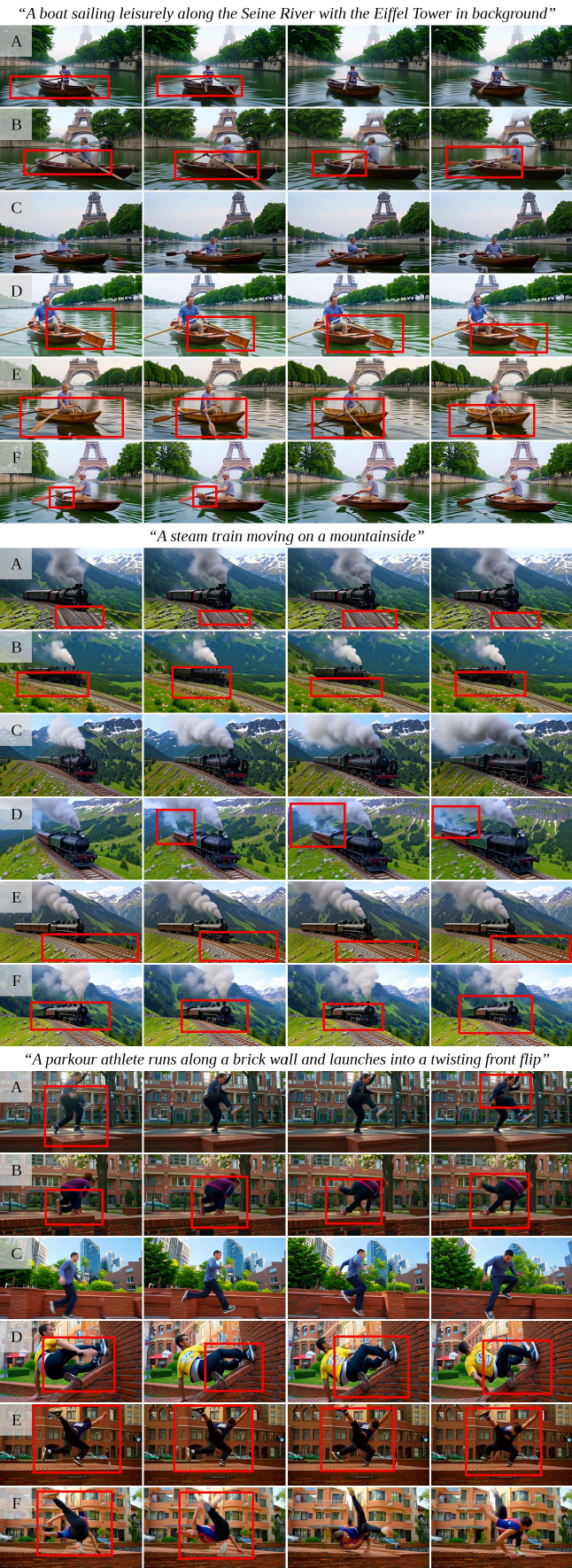}
  \caption{Few-step video generation with different LoRaD rank configurations.}
  \label{fig:rank-abla-video-bottom}
\end{figure}

Tables.~\ref{tab:ablation-rank-supp} and~\ref{tab:ablation-vbench} supplement the rank ablation study in the main text by additionally reporting the number of trainable parameters for the student and fake models under each rank configuration. Figs.~\ref{fig:rank-abla-video-top-sup} and~\ref{fig:rank-abla-video-bottom} present additional qualitative comparisons of WaDi under different rank configurations for video generation.

\begin{table}[t]
\centering
\caption{Ablation experiments on LoRaD initialization strategy.}
\begin{tabular}{ccc}
\toprule
Initialization & FID & CLIP \\
\midrule
$A=0,\ B=\text{Xavier}$            & \textbf{10.79} & \textbf{0.31} \\
$A=\text{Xavier},\ B=\text{Xavier}$ & 18.41          & 0.31 \\
\bottomrule
\end{tabular}

\label{tab:init-ablation}
\end{table}

\begin{table}[t]
\centering
\caption{Ablation study on the impact of the rank on WaDi (SD 1.5, \textbf{VSD loss}) on COCO 2014 dataset.}
\setlength{\tabcolsep}{3.5pt}{
        \begin{tabular}{ccccccc}
    \toprule
    \multirow{2}[4]{*}{Setting} & \multicolumn{4}{c}{Rank}     & \multirow{2}[4]{*}{FID} & \multirow{2}[4]{*}{CLIP} \\
\cmidrule{2-5}          & Student & \#Params & \makecell{Fake\\model} & \#Params &       &  \\
    \midrule
    A     & 64    & 20.95M & 32    & 9.38M & 13.64  & \underline{0.30}  \\
    B     & 128   & 41.90M & 32    & 9.38M & 13.16  & 0.29  \\
    C     & 256   & 83.80M & 32    & 9.38M & \textbf{10.79}  & \textbf{0.31}  \\
    D     & 512   & 167.59M & 32    & 9.38M & \underline{12.75}  & \underline{0.30}  \\
    E     & 256   & 83.80M & 16    & 4.69M & 17.53  & 0.29  \\
    F     & 256   & 83.80M & 64    & 18.76M & 16.98  & \textbf{0.31}  \\
    \bottomrule
    \end{tabular}
    }
\label{tab:ablation-rank-supp}
\end{table}

\begin{table}[t]
\centering
\caption{Ablation study on the impact of the rank on WaDi (Wan2.1-T2V-1.3B, \textbf{VSD loss}) on VBench.}
\setlength{\tabcolsep}{1.2pt}{
        \begin{tabular}{cccccccc}
    \toprule
    \multirow{2}[4]{*}{Setting} & \multicolumn{4}{c}{Rank}     & \multirow{2}[4]{*}{Total} & \multirow{2}[4]{*}{Quality} & \multirow{2}[4]{*}{Semantic} \\
\cmidrule{2-5}          & Student & \#Params & \makecell{Fake\\model} & \#Params &       &  \\
    \midrule
    A     & 64    & 65.6M & 128    & 131.2M & 84.06 &85.45 & 78.50  \\
    B     & 128    & 131.2M & 128    & 131.2M & \underline{84.42} & \textbf{85.89} & 78.58  \\ 
    C     & 256    & 262.5M & 128    & 131.2M & \textbf{84.62} & \underline{85.80} & 79.87  \\
    D     & 512    & 524.9M & 128    & 131.2M & 83.91 & 85.14& 78.96  \\
    E     & 256    & 262.5M & 64    & 65.6M & 84.30 &85.34 & \textbf{80.16}  \\
    F
    & 256    & 262.5M & 256    & 262.5M & 84.08 &85.11 & \underline{79.94}  \\
    \bottomrule
    \end{tabular}
    }
\label{tab:ablation-vbench}
\end{table}

\subsection{More Quantitative Results}
\label{appendix-quantit}
\begin{table*}[t]
\centering
\caption{Quantitative comparison of WaDi and other methods on zero-shot COCO 2017 results. $^\ast$ indicates our reproduced results, and $^\wr$ indicates results using the official pre-trained models. ‘-’ denotes unknown. Best and second-best scores are in \textbf{bold} and \underline{underline}, respectively.}
\resizebox{\textwidth}{!}{
\begin{tabular}{ccccccccccc}
\toprule
\textbf{Method} & \textbf{\#Params} & \textbf{NFEs} & \textbf{Type} & \textbf{Trainable params} & \textbf{FID} $\downarrow$ & \textbf{CLIP} $\uparrow$ & \textbf{Precision} $\uparrow$ & \textbf{Recall} $\uparrow$ & \textbf{Image-free?} & \textbf{Training Data} \\
\midrule
\rowcolor{gray!20} \multicolumn{11}{c}{Stable Diffusion 1.5-based backbone} \\
SD 1.5 ($\textit{cfg}=3.0$)~\cite{rombach2022high} & 860M & 25 & U-Net & 860M & 19.80 & 0.31 & 0.64 & 0.60 & \xmark  & 5B \\
\cdashline{1-11}
LCM-LoRA~\cite{luo2023lcm}$^\wr$ & 860M & 1 & LoRA & 67.50M & 89.65 & 0.24 & 0.22 & 0.24 & \xmark  & 12M \\
InstaFlow~\cite{liu2023instaflow} & 860M & 1 & U-Net & 860M & 23.49 & \textbf{0.31} & 0.53 & 0.46 & \xmark  & 3.2M \\
UFOGen~\cite{xu2024ufogen} & 860M & 1 & U-Net & 860M & \underline{22.50} & \textbf{0.31} & - & - & \xmark & 12M  \\
DMD2~\cite{yin2024improved}$^\ast$ & 860M & 1 & U-Net & 860M & 23.30 & \underline{0.30}& \underline{0.60} & 0.49 & \cmark  & 1.4M \\
SiD-LSG~\cite{zhou2024long}$^\ast$ & 860M & 1 & U-Net & 860M & 24.22 & \underline{0.30}& \underline{0.60} & \underline{0.52} & \cmark  & 1.4M \\
Hyper-SD~\cite{ren2024hyper}$^\wr$ & 860M & 1 & LoRA & 67.25M & 32.49 & \textbf{0.31} & 0.52 & 0.33 & \xmark  & - \\
YOSO~\cite{luo2024you}$^\wr$ & 860M & 1 & LoRA & 67.25M & 33.54 & 0.29 & 0.50 & 0.44 & \xmark  & 4M \\
\rowcolor{blue!10} WaDi & 860M & 1 & LoRaD & 83.80M & \textbf{20.86} & \textbf{0.31} & \textbf{0.63} & \textbf{0.54} & \cmark  & 1.4M \\
\midrule
\rowcolor{gray!20} \multicolumn{11}{c}{Stable Diffusion 2.1-based backbone} \\
SD 2.1 ($\textit{cfg}=3.0$)~\cite{rombach2022high} & 865M & 25 & U-Net & 865M & 19.66 & 0.32 & 0.66 & 0.57 & \xmark  & 5B \\
\cdashline{1-11}
SD-Turbo~\cite{sauer2024adversarial}$^\wr$ & 865M & 1 & U-Net & 865M & 26.36 & \textbf{0.34} & \textbf{0.69} & 0.47 & \xmark  & - \\
SwiftBrush~\cite{nguyen2024swiftbrush} & 865M & 1 & U-Net & 865M & 26.87 & 0.32 & 0.61 & 0.44 & \cmark  & 1.4M \\
SwiftBrushv2~\cite{dao2024swiftbrush}$^\ast$ & 865M & 1 & U-Net+LoRA & 884.14M & 25.96 & \underline{0.33} & \underline{0.65} & 0.45 & \cmark  & 3.3M \\
SiD-LSG~\cite{zhou2024long}$^\ast$ & 865M & 1 & U-Net & 865M & \underline{25.02} & 0.30 & 0.62 & \underline{0.51} & \cmark  & 1.4M \\
\rowcolor{blue!10} WaDi & 865M & 1 & LoRaD & 94.43M & \textbf{22.62} & 0.31 & \underline{0.65} & \textbf{0.53} & \cmark  & 1.4M \\
\midrule 
\rowcolor{gray!20} \multicolumn{11}{c}{PixArt-$\alpha$-based backbone} \\
PixArt-$\alpha$ ($\textit{cfg}=4.5$) \cite{chen2023pixart}$^\wr$ & 0.6B & 20 & DiT & 0.6B & 20.85 & 0.27 & 0.65 & 0.59 & \xmark  & 25M \\
\cdashline{1-11}
SwiftBrush~\cite{nguyen2024swiftbrush}$^\ast$ & 0.6B & 1 & DiT & 0.6B & 41.07 & \underline{0.28} & 0.53 & 0.35 & \cmark  & 1.4M \\
PG-SB~\cite{nguyen2024snoopi}$^\ast$ & 0.6B & 1 & DiT & 0.6B & \underline{35.84} & \underline{0.28} & \underline{0.57} & \underline{0.36} & \cmark  & 1.4M \\
\rowcolor{blue!10} WaDi & 0.6B & 1 & LoRaD & 81.22M & \textbf{28.91} & \textbf{0.30} & \textbf{0.62} & \textbf{0.37} & \cmark  & 1.4M \\
\bottomrule
\end{tabular}}
\label{tab:main_score_COCO2017}
\end{table*}

We compare WaDi with representative distillation methods on COCO2014~\cite{lin2014microsoft}, and further evaluate its generalization on COCO2017~\cite{lin2014microsoft}. As shown in Table~\ref{tab:main_score_COCO2017}, WaDi consistently achieves strong performance across three backbone models: SD 1.5, SD 2.1, and PixArt-$\alpha$. Specifically, WaDi achieves the best FID on all three backbones and competitive CLIP scores, and strikes a favorable balance between precision and recall, demonstrating strong capability in image quality and semantic alignment. Notably, WaDi is distilled using only 1.4M text prompts, yet outperforms or matches methods that rely on over 3M prompts, such as LCM-LoRA~\cite{luo2023lcm} (12M) and YOSO~\cite{luo2024you} (4M). This highlights both the efficiency of WaDi under low-resource settings and the effectiveness of its distillation mechanism. In contrast to methods like Hyper-SD~\cite{ren2024hyper}, YOSO~\cite{luo2024you}, and SD-Turbo~\cite{sauer2024adversarial}, WaDi requires no real images and is trained via prompt-only distillation, enhancing its practicality and scalability.

\subsection{More Visualization Results}
\label{appendix-more-vis}

\begin{figure}
    \centering
    \includegraphics[width=\linewidth]{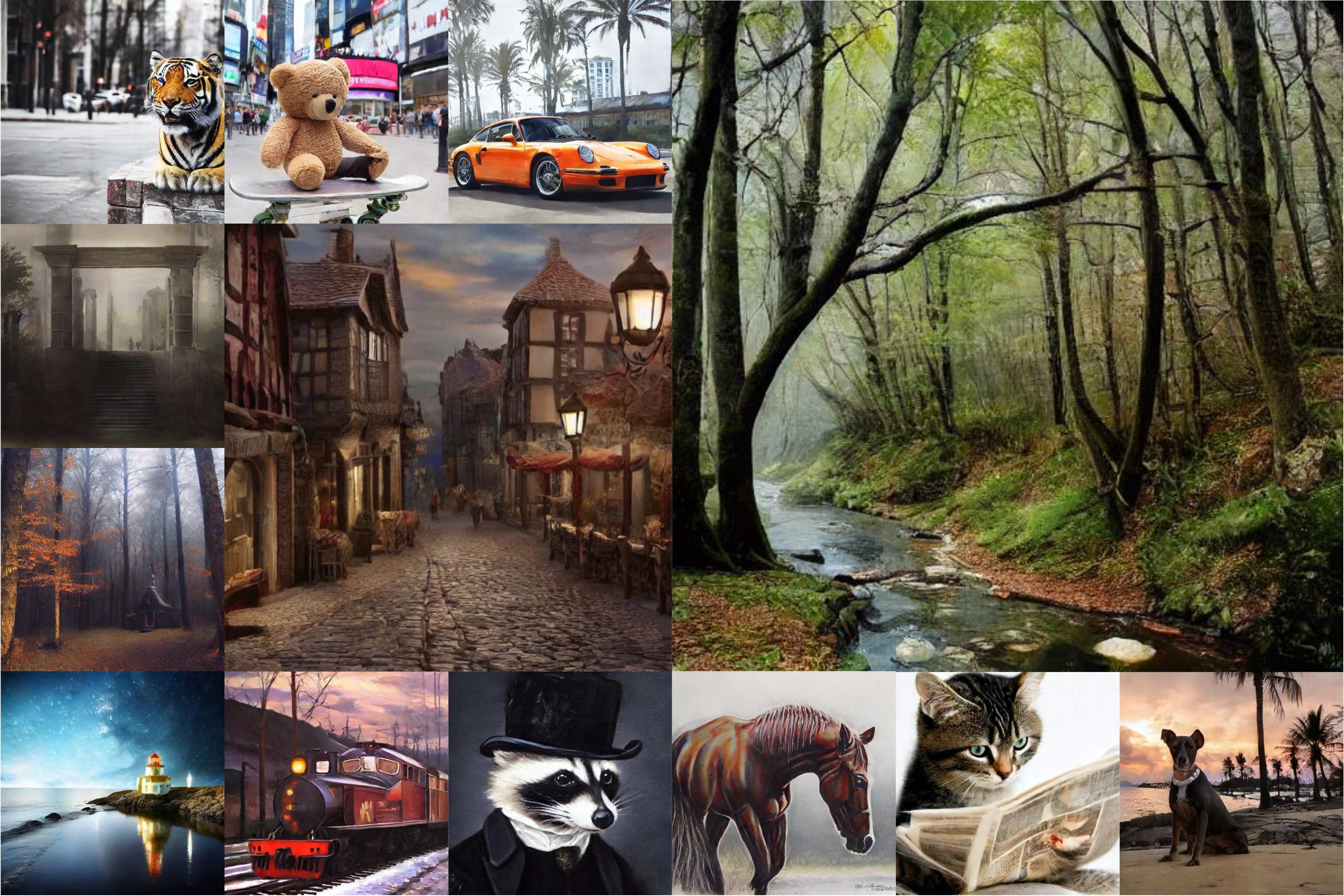}
    \caption{One-step generated images using our proposed method WaDi (SD 1.5).}\label{fig:abstract-fig2}
\end{figure}

\begin{figure}
    \centering
    \includegraphics[width=\linewidth]{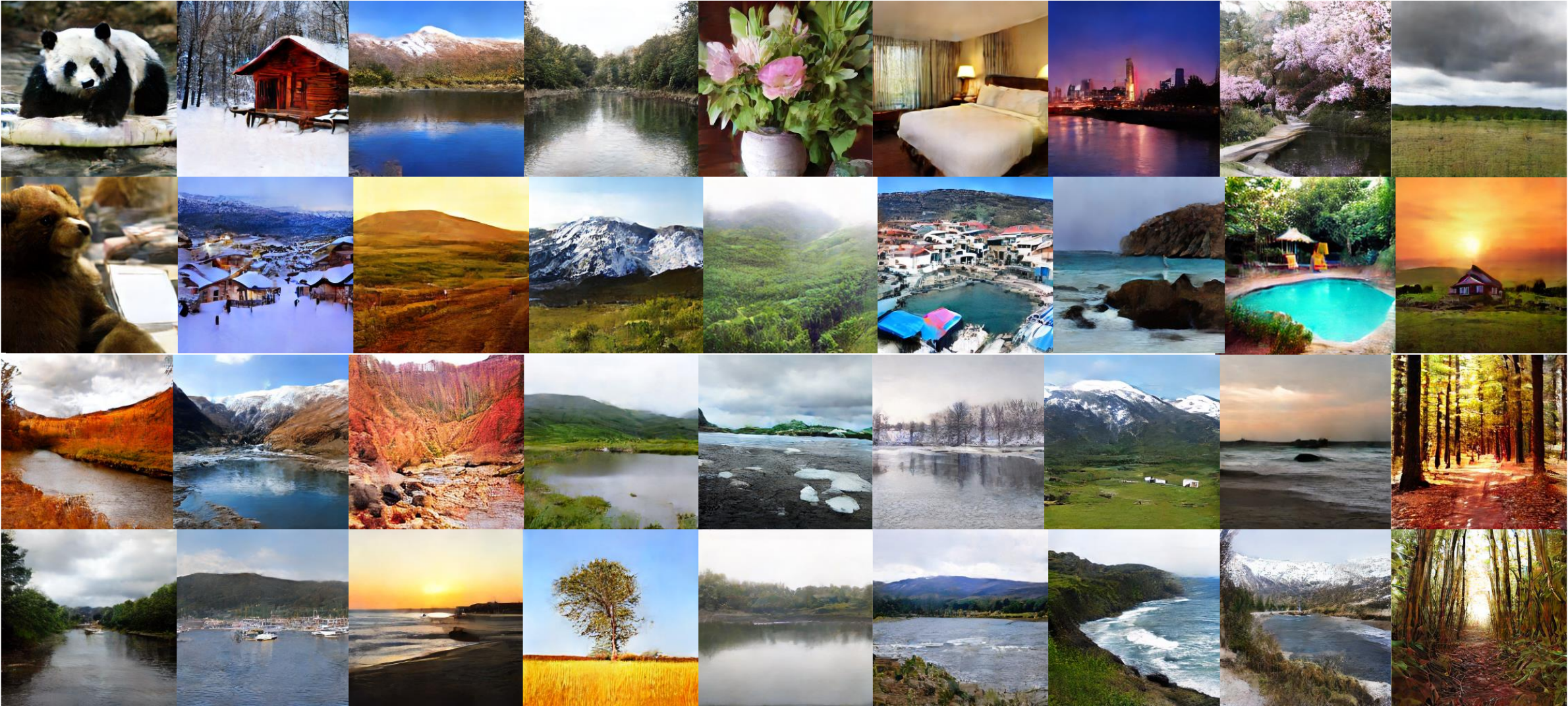}
    \caption{One-step generated images using our proposed method WaDi (PixArt-$\alpha$ $256 \times 256$).}\label{fig:pixart-dkd}
\end{figure}

\begin{figure}[t]
  \centering

    \includegraphics[width=\linewidth]{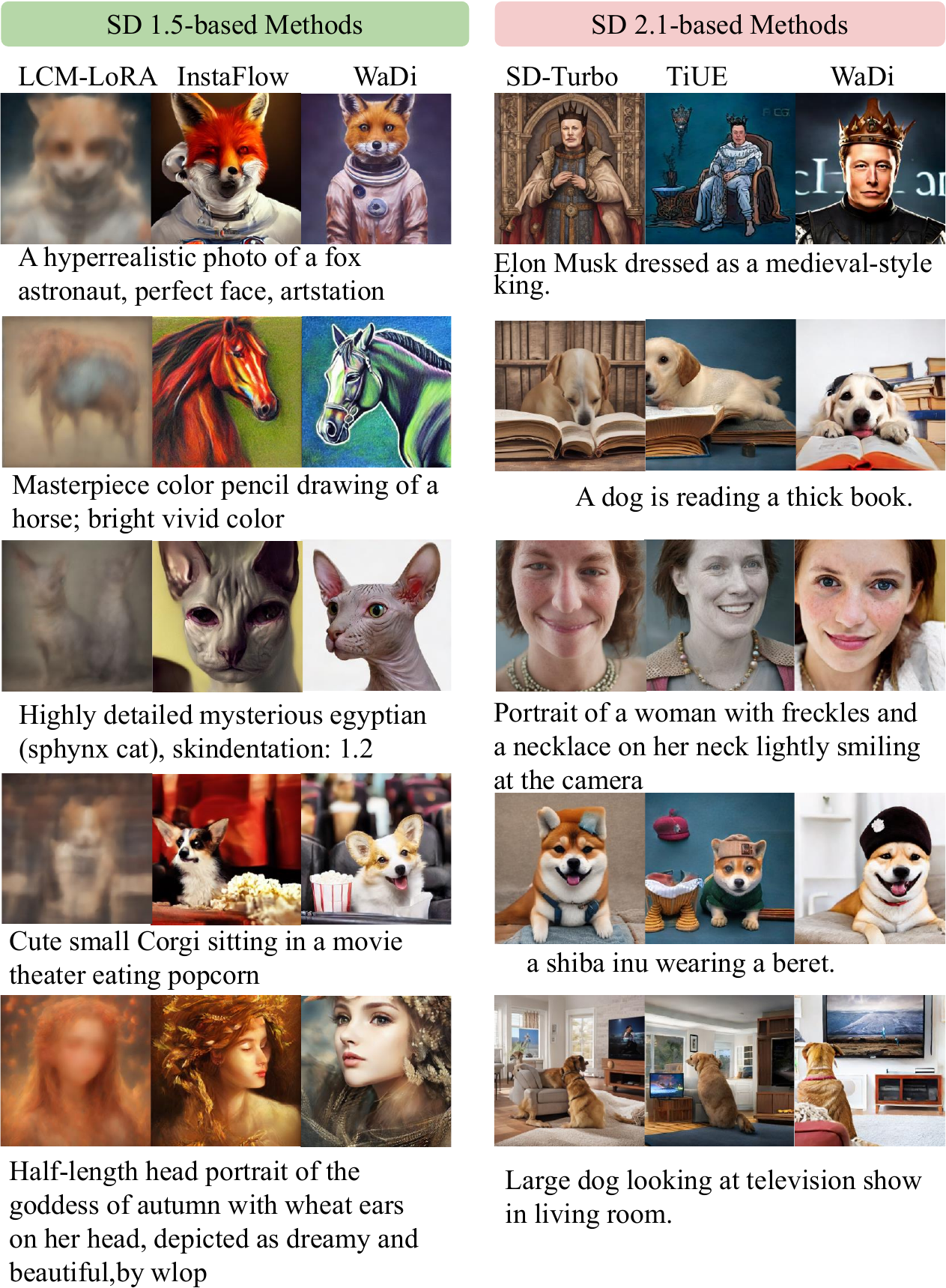}
  \caption{Qualitative comparison with other methods.}
  \label{fig:compared_methods-appendix}
\end{figure}

\begin{figure*}[t]
  \centering

    \includegraphics[width=0.88\linewidth]{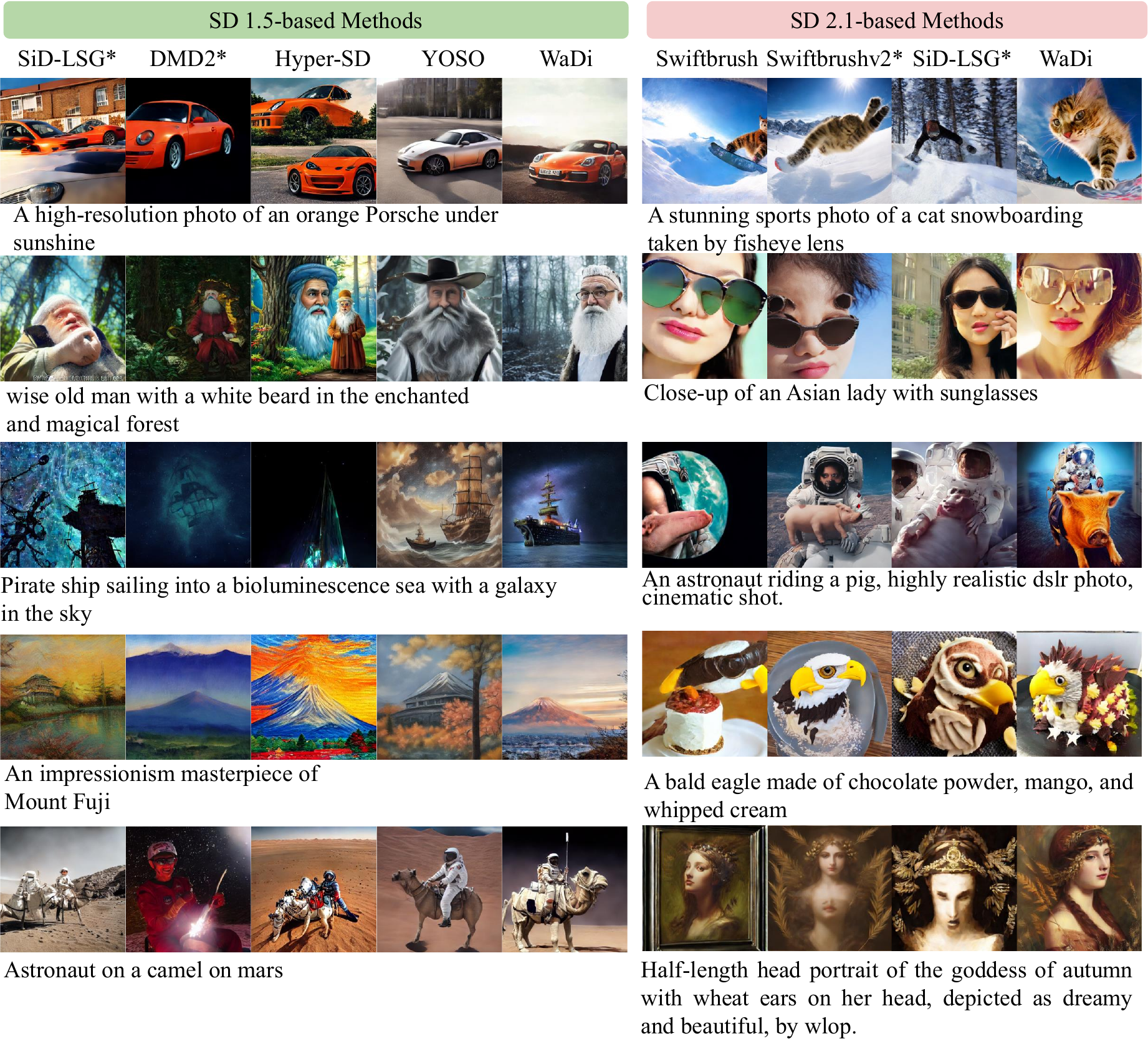}
  \caption{Qualitative comparison to state-of-the-art one-step distillation models. $^\ast$ indicates our reproduced results.}
  \label{fig:compare-supp}
\end{figure*}

\begin{figure*}[t]
  \centering
  \includegraphics[width=0.88\linewidth]{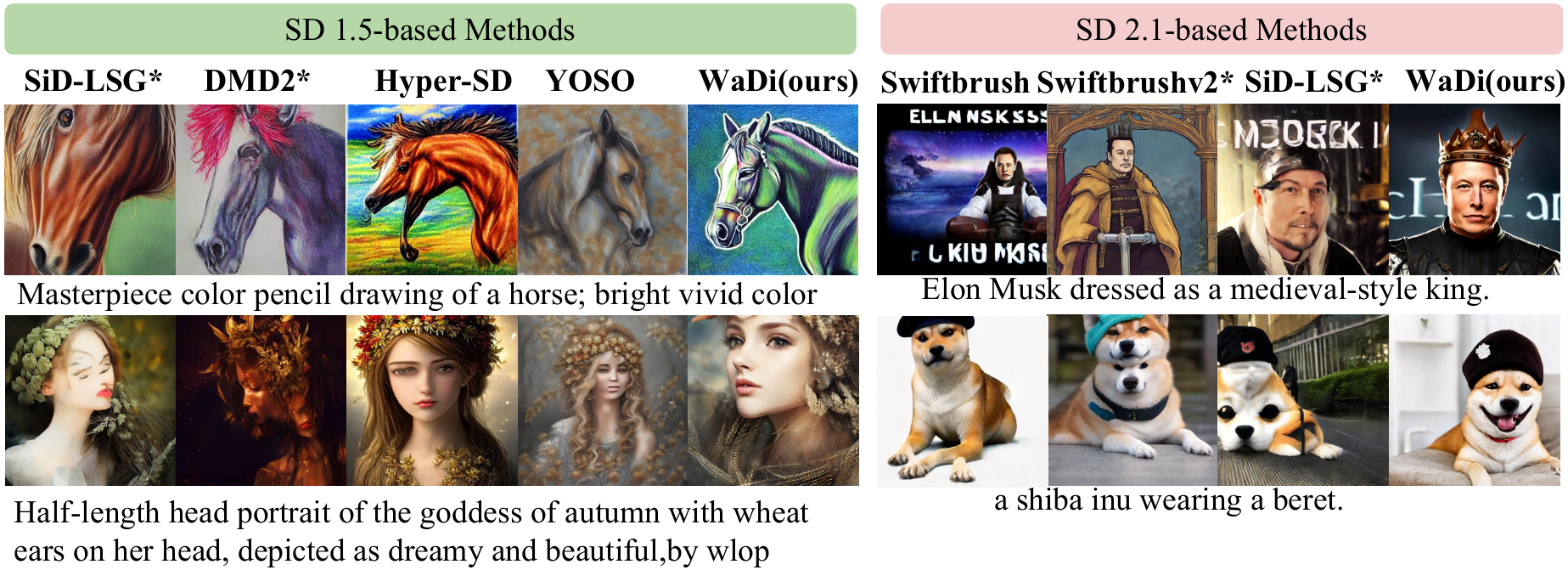}
  \caption{Qualitative comparison to state-of-the-art one-step distillation models. $^\ast$ indicates our reproduced results.}
  \label{fig:compared_method-cropped-supp}
\end{figure*}

\begin{figure*}[t]
  \centering
  \subfloat[]{\includegraphics[width=0.6\linewidth]{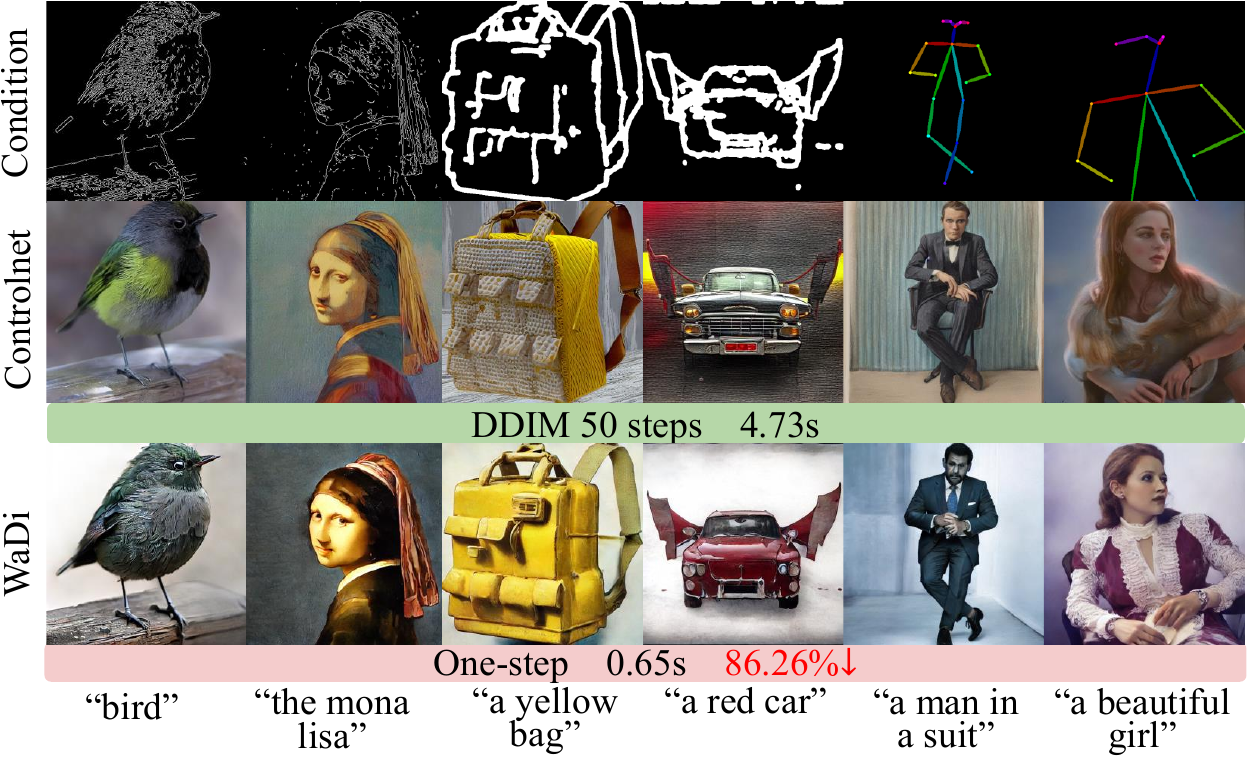}
  \label{fig:controlnet-supp}}\\
  \subfloat[]{\includegraphics[width=0.6\linewidth]{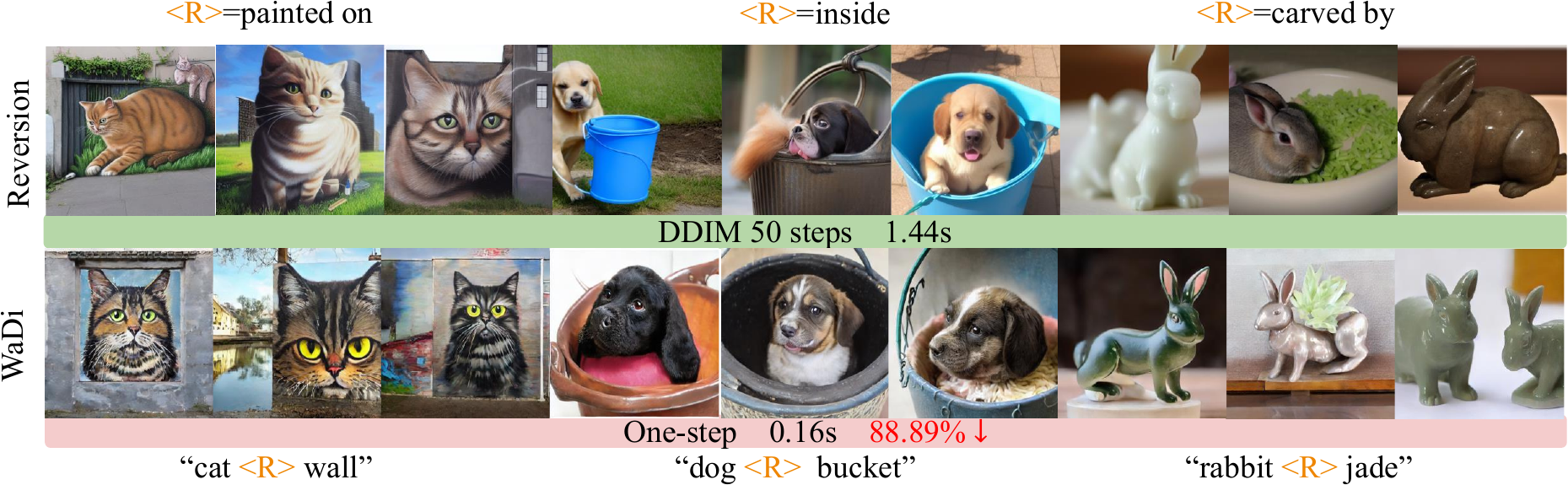}
  \label{fig:reversion-supp}}
  \caption{(a) Quality results by ControlNet~\cite{zhang2023adding} with or without WaDi.
           (b) Quality results by Reversion~\cite{huang2024reversion} with or without WaDi.}
\end{figure*}

\begin{figure*}[t]
  \centering
  \includegraphics[width=0.6\linewidth]{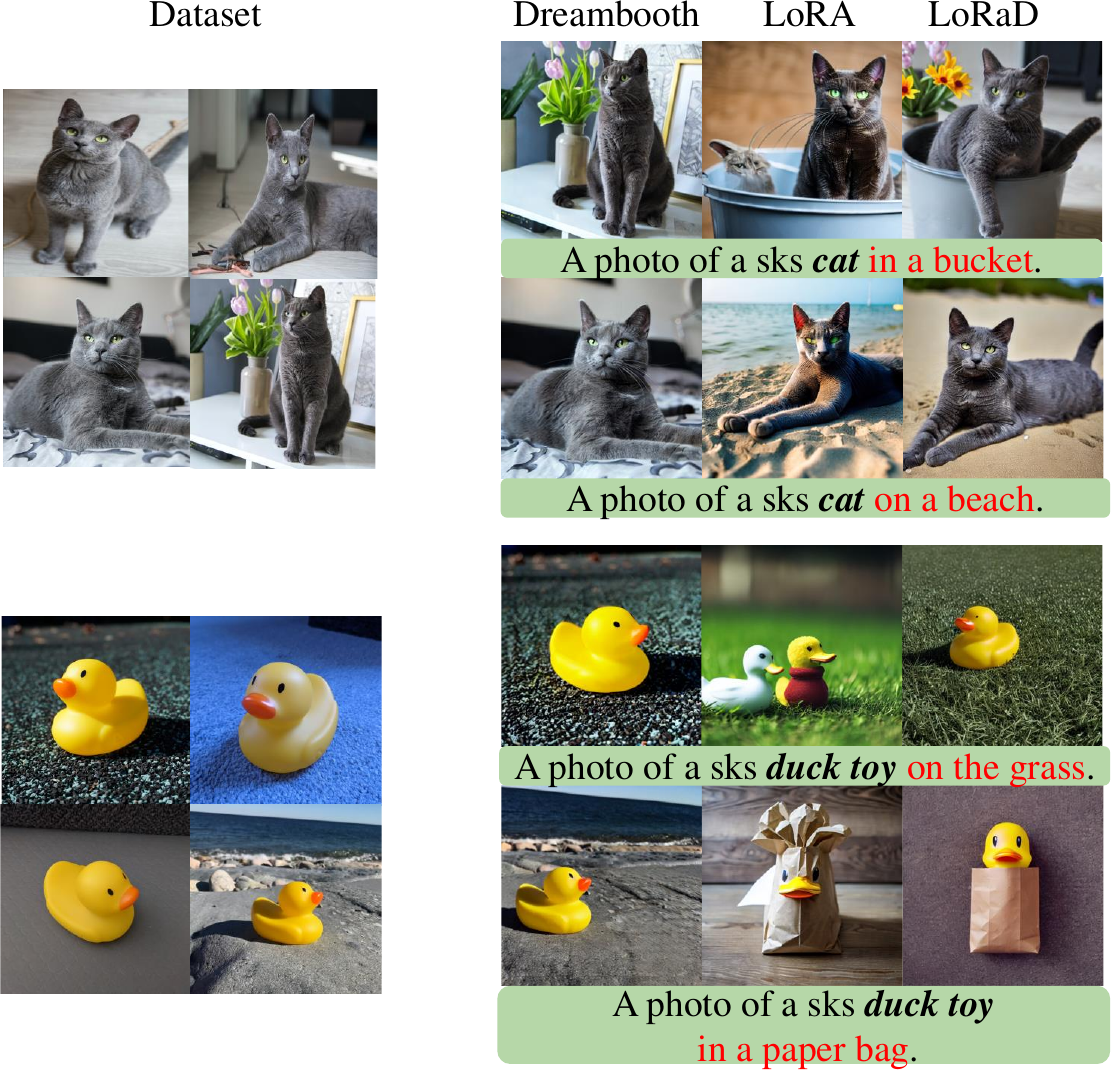}
  \caption{Quality results by DreamBooth~\cite{ruiz2023dreambooth} with or without LoRaD.}
  \label{fig:dreambooth-supp}
\end{figure*}

\begin{figure*}[t]
  \centering

    \includegraphics[width=0.88\linewidth]{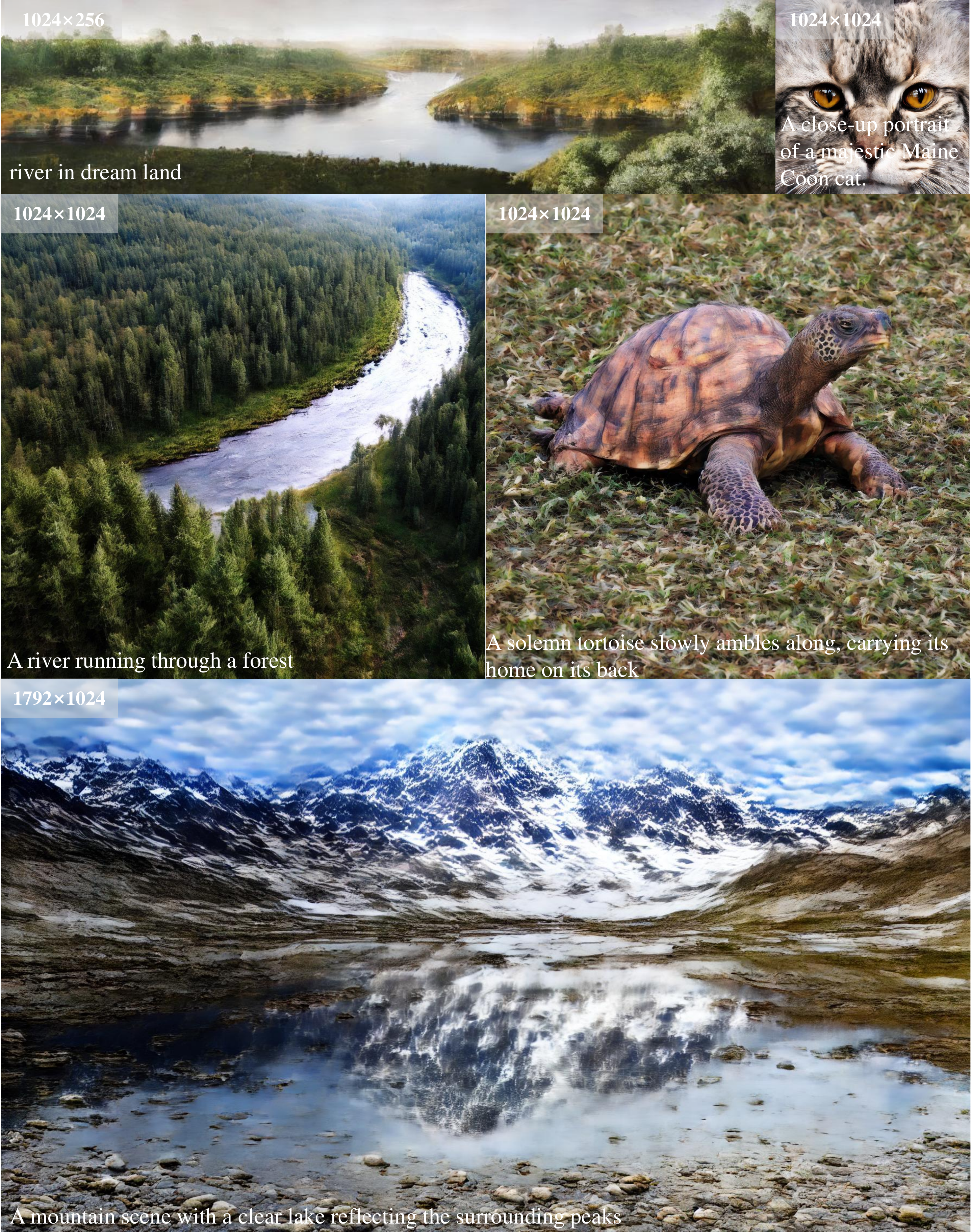}
  \caption{Quality results by ScaleCrafter~\cite{he2023scalecrafter} with WaDi.}
  \label{fig:hr-supp}
\end{figure*}

Fig.~\ref{fig:abstract-fig2} to Fig.~\ref{fig:hr-supp} present the sampling results of WaDi (based on SD 1.5), the sampling results of WaDi (based on PixArt-$\alpha$), additional qualitative comparisons, visualizations of ControlNet-WaDi and Reversion-WaDi, qualitative results of DreamBooth-LoRaD, and extended visualizations of ScaleCrafter-WaDi, further demonstrating the generality and adaptability of our approach across diverse tasks.

\begin{figure*}[!tp]
  \centering
  \includegraphics[width=0.95\linewidth,height=0.82\textheight,keepaspectratio]{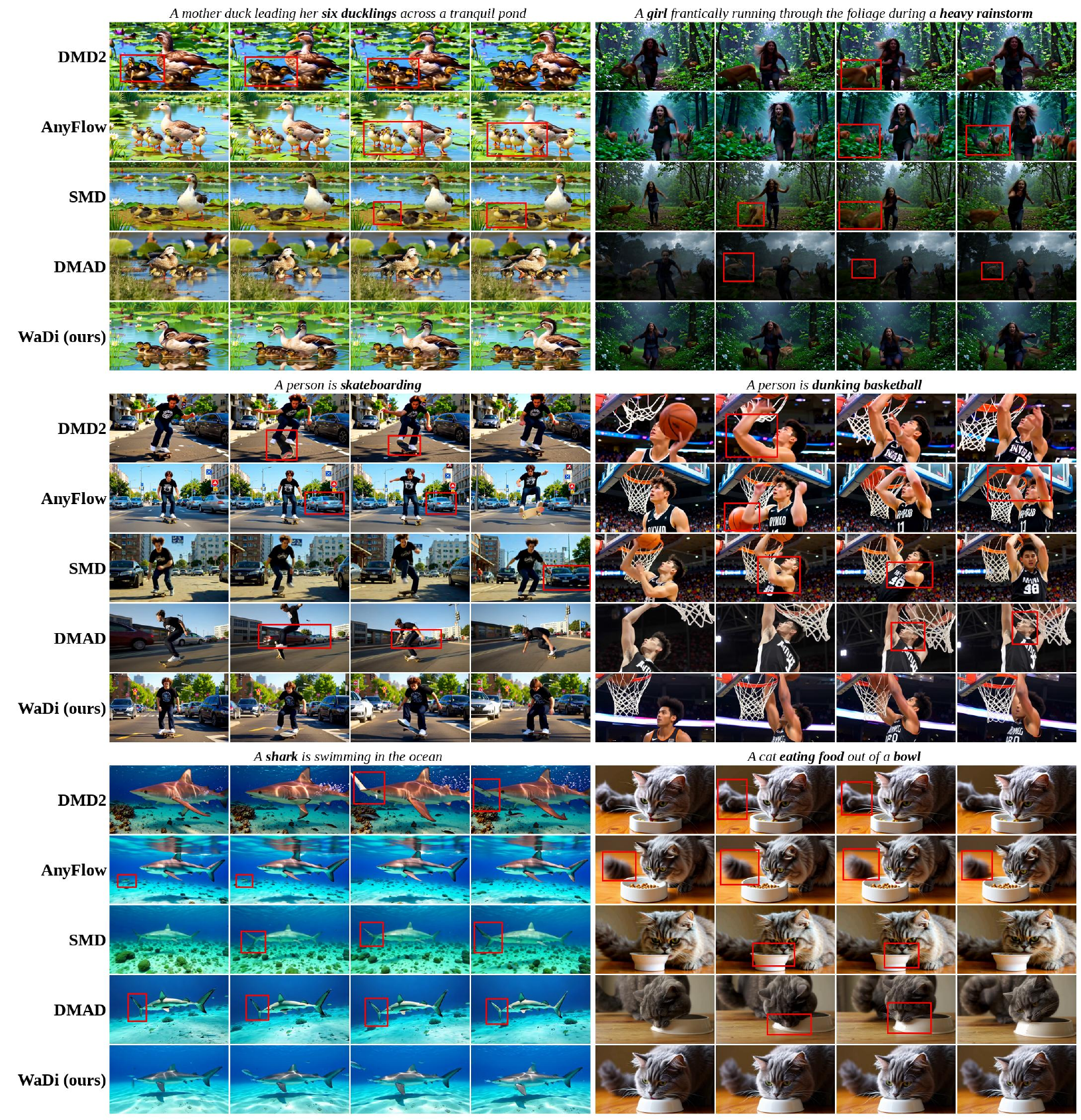}
  \caption{Qualitative comparison with other methods (Wan2.1, bidirectional student).}
  \label{fig:compare-video-wan-bidir}
\end{figure*}

\begin{figure*}[!tp]
  \centering
  \includegraphics[width=0.95\linewidth,height=0.82\textheight,keepaspectratio]{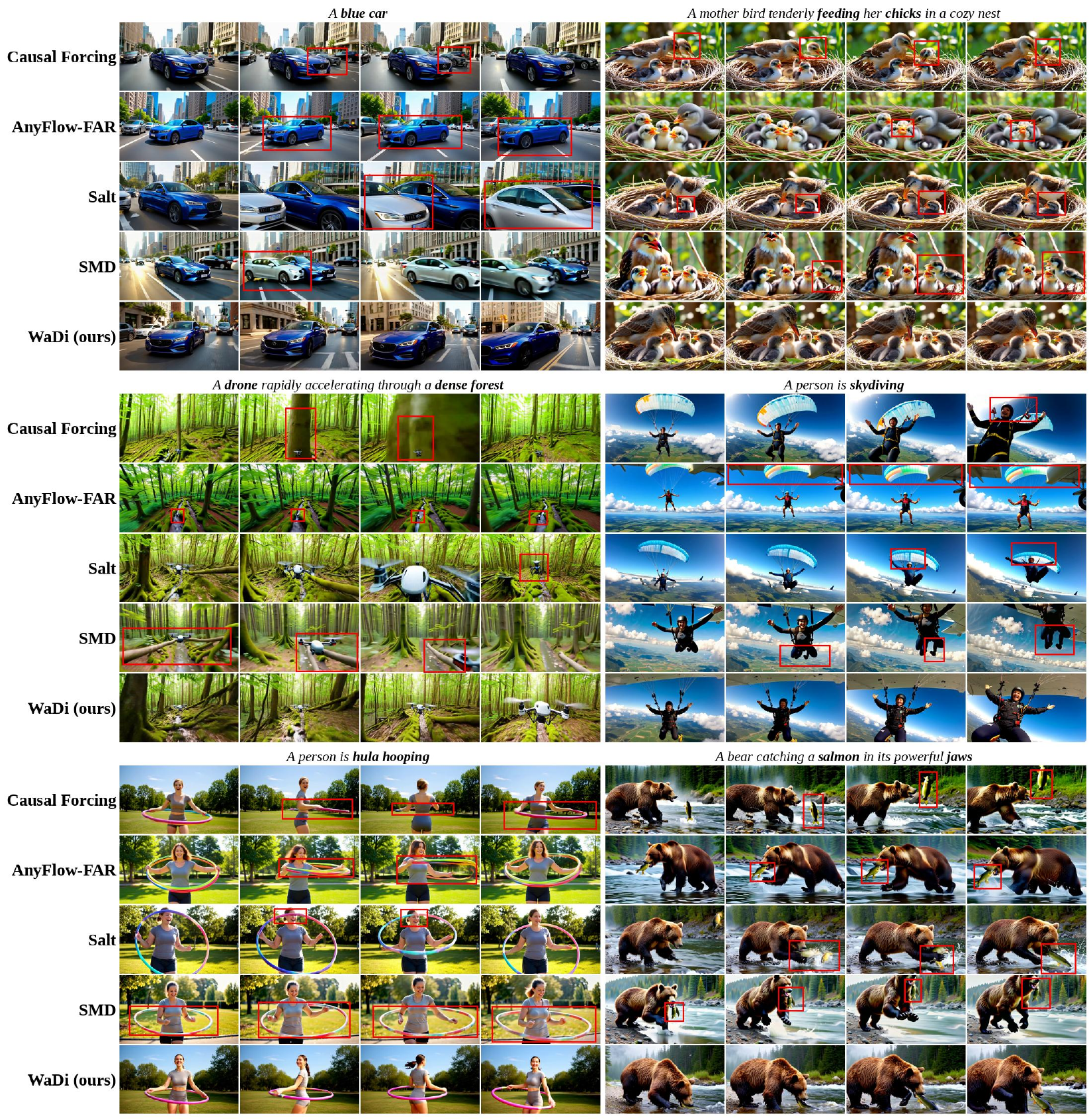}
  \caption{Qualitative comparison with other methods (Wan2.1, causal student).}
  \label{fig:compare-video-wan-causal}
\end{figure*}

\begin{figure*}[t]
  \centering
  \includegraphics[width=0.9\linewidth]{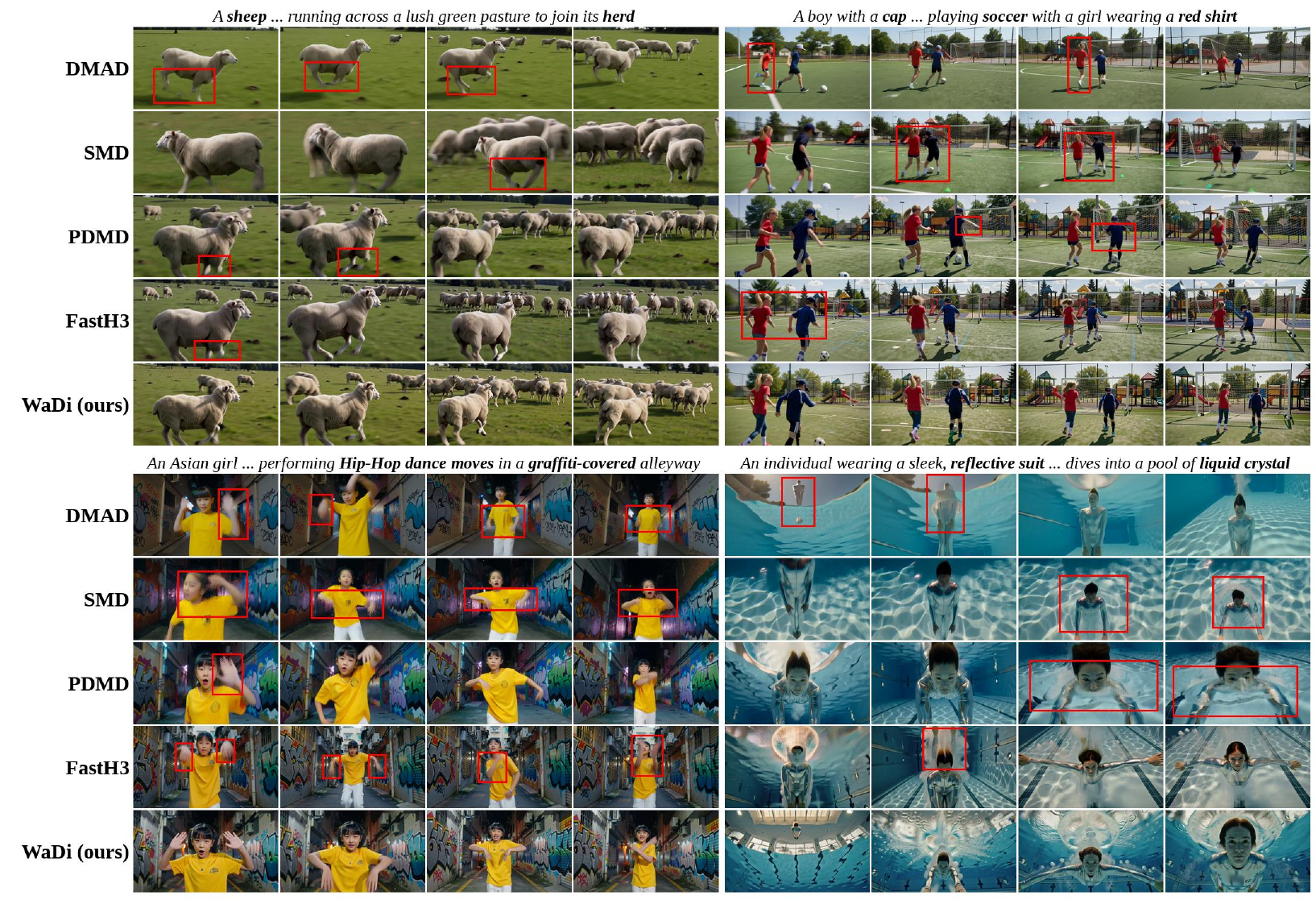}
  \caption{Qualitative comparison with other methods (MiniMax-H3).}
  \label{fig:compare-video-h3-extra}
\end{figure*}

\begin{figure*}[t]
  \centering
  \includegraphics[width=0.5\linewidth]{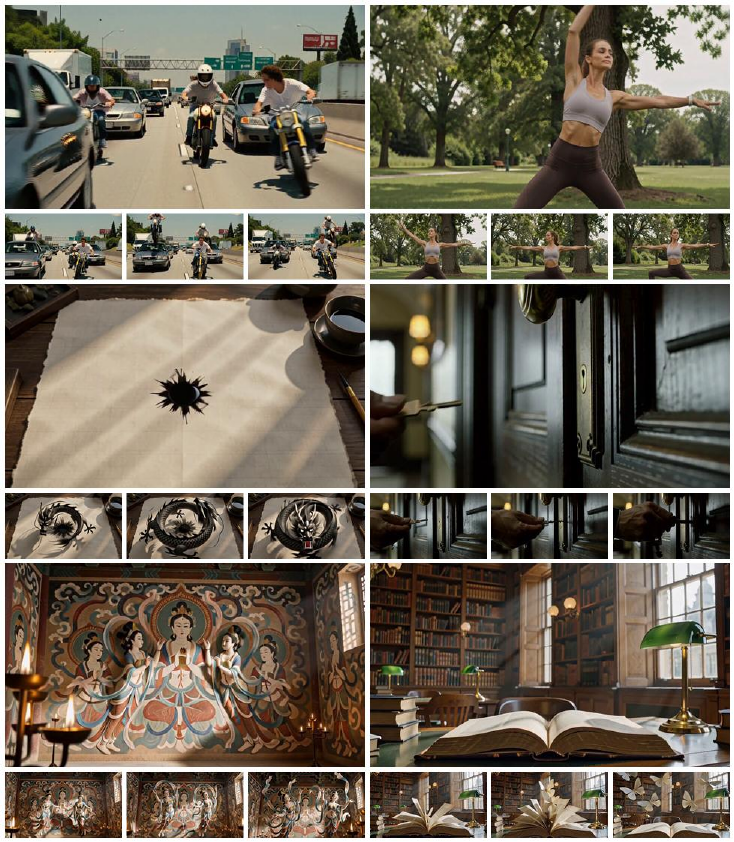}
  \caption{Four-step videos generated by WaDi (MiniMax-H3).}
  \label{fig:teaser-video-h3-supp}
\end{figure*}

Figs.~\ref{fig:compare-video-wan-bidir} and~\ref{fig:compare-video-wan-causal} present qualitative comparisons of WaDi with existing bidirectional and causal video distillation methods on Wan2.1, respectively. Figs.~\ref{fig:compare-video-h3-extra} and~\ref{fig:teaser-video-h3-supp} present additional qualitative comparisons and sampling results of WaDi based on MiniMax-H3, respectively, further demonstrating the effectiveness and generality of our approach across diverse video generation scenarios.

\clearpage
\putbib[main]
\end{bibunit}

\end{document}